\documentclass{article}

\usepackage{PRIMEarxiv}
\usepackage[T1]{fontenc}
\usepackage{natbib}
\setcitestyle{authoryear,round,citesep={;},aysep={,},yysep={;}}
\usepackage[hyperfootnotes=false]{hyperref}
\usepackage{url}
\usepackage{booktabs}
\usepackage{amsmath,amsthm,amsfonts,amssymb}
\usepackage{mathtools}
\usepackage{nicefrac}
\usepackage[nopatch=footnote]{microtype}
\usepackage{xcolor}
\usepackage{graphicx}
\usepackage{tikz}
\usepackage{pgfplots}
\pgfplotsset{compat=1.18}
\usepackage{subcaption}
\usepackage{multirow}
\usepackage{tabularx}
\usepackage{wrapfig}
\usepackage{caption}
\usepackage{float}
\usepackage{stfloats}
\usepackage{placeins}
\usepackage{needspace}
\usepackage{algorithm}
\usepackage[noend]{algpseudocode}

\DeclareMathOperator*{\argmin}{argmin}
\newcommand{\E}{\mathbb E}
\newcommand{\Prob}{\mathbb P}
\newcommand{\Sph}{\mathbb S}
\newcommand{\Tor}{\mathbb T}
\newcommand{\dc}{d_{\Sph^1}}

\DeclareMathOperator*{\essinf}{ess\,inf}
\DeclareMathOperator{\diam}{diam}
\newcommand{\Cost}[1]{\mathop{\mathbb E}\displaylimits_{(x,y)\sim#1} \bigl[c(x,y)\bigr]}
\newcommand{\Clift}[1]{\Cost{\pi_{#1}}}
\newcommand{\Cemp}[1]{\Cost{\widehat\pi_{#1}}}

\newcommand{\Cbest}{\essinf_{\omega}\Clift{\omega}}

\theoremstyle{plain}
\newtheorem{theorem}{Theorem}[section]
\newtheorem{lemma}[theorem]{Lemma}
\newtheorem{proposition}[theorem]{Proposition}
\newtheorem{corollary}[theorem]{Corollary}

\theoremstyle{definition}

\newtheorem{example}{Example}
\newtheorem{assumption}{Assumption}

\theoremstyle{remark}
\newtheorem{remark}{Remark}

\usepackage{color}

\newcommand{\papertitle}{Circularly Sliced Transport Couplings for Riemannian Flow Matching}
\hypersetup{
  hidelinks,
  pdftitle={\papertitle},
  pdfcreator={LuaLaTeX}}

\title{\papertitle}

\author{
  Kento Kaetsu$^{1}$\quad Noboru Isobe$^{2}$\quad Masaaki Imaizumi$^{1,2,3}$\\[1em]
  $^{1}$The University of Tokyo \quad $^{2}$RIKEN \quad $^{3}$Kyoto University\\[1em]
  \texttt{kaetsu@g.ecc.u-tokyo.ac.jp, noboru.isobe@riken.jp, imaizumi@g.ecc.u-tokyo.ac.jp}
}
\date{}

\begin{document}

\maketitle

\begin{abstract}
Riemannian conditional flow matching (RCFM) regresses velocities along geodesics determined by endpoint couplings. Within this framework, the choice of endpoint coupling has been key to improving RCFM performance, but finding an endpoint coupling with low squared geodesic cost can be computationally expensive. In this study, we introduce Geodesic-Cost-Selected Circular Slicing on Manifolds (\texttt{GeoSliM}), an efficient coupling-search method for manifold-valued data. \texttt{GeoSliM} utilizes slice maps for manifold-valued data to circles, constructs a coupling on each slice by circular optimal transport, and selects the candidate with the lowest squared geodesic cost on the original manifold. For a batch of size $N$ and $L$ slices in fixed dimension, \texttt{GeoSliM} takes $O(LN\log N)$ time to construct the candidate couplings and evaluate their squared geodesic costs. We also prove that, under some conditions, \texttt{GeoSliM} can realize any permutation coupling, and we show that the cost on a finite batch converges to its population counterpart at a rate independent of the dimension. In large-batch experiments, \texttt{GeoSliM} constructed couplings faster than the Sinkhorn algorithm, and those couplings had lower squared geodesic cost than the independent coupling. On both protein-torsion and text-embedding tasks, replacing Sinkhorn with \texttt{GeoSliM} allowed RCFM to match the target distribution more closely in less training time.
\end{abstract}

\section{Introduction}\label{introduction}

Generative modeling aims to learn an unknown data-generating distribution from observed samples and to generate new samples from it. Among modern continuous-time generative approaches, \textit{flow matching} has emerged as a flexible and scalable framework: it trains a continuous normalizing flow by regressing a time-dependent vector field along prescribed probability paths, thereby avoiding simulation of the generative dynamics during training \citep{lipman2023fm}. Many scientifically important data types, however, are intrinsically non-Euclidean, including unit-normalized vectors, directional observations on spheres, periodic variables on tori, and configurations involving rotations and rigid motions. \textit{Riemannian flow matching}, typically trained through the \textit{Riemannian conditional flow matching} (RCFM) objective, extends flow matching to such manifold-valued data by constructing probability paths and target vector fields in accordance with the underlying geometry \citep{chen2024fmogg}. This geometric extension has recently found applications in protein-backbone and peptide generation, crystalline-material generation, and robot-motion learning \citep{bose2024foldflow,lin2024ppflow,miller2024flowmm,braun2024rfmp}.

A central choice in RCFM is the \textit{endpoint coupling} between the source and target distributions. The coupling specifies which endpoint pairs are connected and thereby determines the geodesic conditional paths and their associated velocity targets in the regression objective \citep{chen2024fmogg}. Consequently, different couplings can induce different learning problems and affect the complexity of the resulting flow. This observation has motivated a growing line of research on coupling design in flow matching. Examples include Multisample Flow Matching and optimal-transport conditional flow matching 
\citep{pooladian2023msfm,tong2024otcfm},  
Riemannian applications such as FoldFlow-OT
\citep{bose2024foldflow} and spherical flow matching with an angular-cost minibatch OT coupling \citep{lee2026geometry}, semidiscrete couplings fitted to the whole training set \citep{mousavihosseini2026semidiscrete}, and recent sliced-transport methods 
\citep{chapel2025differentiable}.
Selecting an effective endpoint coupling is therefore a fundamental component of RCFM rather than merely an implementation detail.

Identifying an effective endpoint coupling is nevertheless nontrivial. First, it is difficult to define a criterion for choosing a coupling: short geodesic displacements, simple velocity targets, and downstream generative performance need not favor the same coupling \citep{lin2026modelaligned}. Second, even with a specific criterion such as squared geodesic transport cost \citep{tong2024otcfm}, finding a minimizing coupling can be expensive.
For size-$N$ batches in fixed dimension, a standard implementation requires $O(N^2)$ time to construct the pairwise cost matrix and $O(N^2)$ memory, followed by $O(N^3)$ time for exact assignment or $O(N^2)$ work per Sinkhorn iteration \citep{chewi2019matching,cuturi2013sinkhorn,altschuler2019nystrom}. Practical RCFM therefore requires an efficient way to search for couplings under an explicitly chosen criterion.

In this study, we develop Geodesic-Cost-Selected Circular Slicing on Manifolds
(\texttt{GeoSliM}) to search for endpoint couplings at low computational cost. The method can be applied to general Riemannian manifolds; here we focus on spheres and tori.
For each of \(L\) sampled slice maps, \texttt{GeoSliM} constructs an endpoint coupling by solving optimal transport on the circle. It selects the candidate with the lowest squared geodesic cost on the original manifold.
Related work in Euclidean space includes Sliced Wasserstein Generalized Geodesics (SWGG) \citep{mahey2023swgg} and Generalized Sliced Wasserstein Plans (GSWP) \citep{chapel2025differentiable}. Their respective variants, min-SWGG and min-GSWP, select slice parameters by minimizing the cost of the induced coupling in the original space. 

Our contributions are fourfold:
\begin{itemize}
\item \textbf{Efficient manifold coupling construction.}
We introduce \texttt{GeoSliM}, a method for constructing endpoint couplings on manifolds, with a particular focus on spheres and tori. For size-$N$ batches in fixed dimension, \texttt{GeoSliM} constructs and evaluates $L$ candidate couplings in $O(LN\log N)$ time without forming the full pairwise cost matrix, which takes $O(N^2)$ time to construct.

\item \textbf{Realizability guarantees.}
For general Riemannian manifolds, we prove the existence of a fixed family of smooth circle-valued slices that realizes every permutation coupling for any pair of finite batches whose $2N$ source and target points are all distinct. Likewise, we prove that the specific slice families that \texttt{GeoSliM} uses on the sphere and the torus realize every permutation coupling under their respective geometric and sampling assumptions, and hence can realize an empirical optimal-transport coupling for the squared geodesic cost on the original manifold.

\item \textbf{Sampling error and sample complexity.}
Under regularity assumptions, we bound the absolute difference between the empirical and population minimum costs over the same \(L\) slices, both in expectation and with high probability. For specified distribution families, the sufficient sample size for a prescribed absolute error is independent of dimension.

\item \textbf{Empirical validation.}
On natural protein-torsion data, \texttt{GeoSliM} attains lower endpoint cost than linear slicing controls using the same number of slices. In large-batch comparisons on high-dimensional spheres and tori, it lies between independent pairing and hardened Sinkhorn (Section~\ref{synthetic-1024-dimensional-comparison}) in both endpoint cost and coupling-construction time. When the couplings are used to train RCFM, however, \texttt{GeoSliM-RCFM} can surpass hardened Sinkhorn RCFM: on two real-data tasks, it reaches its selected checkpoint sooner and attains lower test $W_2$.

\end{itemize}

\paragraph{Basic notation.}
Let $(\mathcal M,g)$ be a complete, connected Riemannian manifold with metric tensor $g$ and geodesic
distance $d_{\mathcal M}$. 
For endpoints \(x,y\in\mathcal M\), we call \(d_{\mathcal M}(x,y)^2\) their endpoint cost.
We use the tangent space $T_x\mathcal M$,
the exponential map $\operatorname{Exp}_x:T_x\mathcal M\to\mathcal M$, and
a logarithm $\operatorname{Log}_x(y)\in T_x\mathcal M$.
Let $D$ denote the dimension parameter.
We use the unit hypersphere
$\mathbb S^{D-1}=\{x\in\mathbb R^D:\|x\|_2=1\}$, $D\ge2$. For $D=2$, we write $\mathbb S^1=\mathbb R/(2\pi\mathbb Z)$ with geodesic distance $d_{\mathbb S^1}(\theta,\phi)=\min_{k\in\mathbb Z}|\theta-\phi+2\pi k|$ for $\theta$, $\phi\in\mathbb S^1$.
We define the flat torus
$\mathbb T^D=\mathbb R^D/(2\pi\mathbb Z)^D$ for $D\ge1$.
Thus $D$ is the ambient dimension of the sphere and the intrinsic dimension of the torus.
For a Borel map \(f\), write \(f_\#\mu\) for the pushforward of \(\mu\) by
\(f\).
For Borel probability measures $\mu$ and $\nu$ on $\mathcal M$, a coupling of
$\mu$ and $\nu$ is a Borel probability measure $\pi$ on
$\mathcal M\times\mathcal M$ whose first and second marginals are $\mu$ and
$\nu$, respectively. We write $\Pi(\mu,\nu)$ for the set of their couplings.
When $\mu$ and $\nu$ have finite second moments, define their $2$-Wasserstein distance $W_{2,\mathcal M}(\mu,\nu)$ by
\(W_{2,\mathcal M}^2(\mu,\nu):=\inf_{\pi\in\Pi(\mu,\nu)}\int_{\mathcal M\times\mathcal M}d_{\mathcal M}(x,y)^2 d\pi(x,y)\).
We write $W_2$ when the underlying space is clear and $\mathcal U[0,1]$ for
the uniform probability distribution on $[0,1]$.

\section{Preliminaries and Setup}\label{preliminaries}
Let the source and target distributions \(q_0\) and \(q_1\) be Borel probability laws on \(\mathcal M\) with
finite second moments. We vary the endpoint coupling in \(\Pi(q_0,q_1)\)
while keeping \(q_0\) and \(q_1\) fixed.

\paragraph{Riemannian conditional flow matching.}
\label{flow-matching-on-manifolds}
We review RCFM
\citep{chen2024fmogg}, which is designed to generate samples from a distribution on $\mathcal{M}$.
With a coupling $\pi\in\Pi(q_0,q_1)$, we sample \((x_0,x_1)\sim\pi\).
For each $(x_0,x_1)$ and $t \in [0,1]$, we
define
$
x_t=\operatorname{Exp}_{x_1}((1-t)
\operatorname{Log}_{x_1}(x_0)).
$
Let $\dot x_t$ denote the derivative of this selected geodesic. For $0<t<1$,
\(\dot x_t=\nicefrac{\operatorname{Log}_{x_t}(x_1)}{1-t}\).
Thus, \(x_t\) follows the geodesic from \(x_0\) to \(x_1\).
Let \(\theta\) denote the model parameters. RCFM samples the training time \(t\) independently of the endpoints and trains the tangent vector field
\(v_t(x;\theta)\in T_x\mathcal M\) by minimizing the loss
\[
\mathcal L_{\mathrm{RCFM}}(\theta)
=\mathbb E_{(x_0,x_1)\sim\pi, t\sim\mathcal U[0,1]}
\bigl[\|v_t(x_t;\theta)-\dot x_t\|_g^2\bigr].
\]
In RCFM, the coupling $\pi$ determines the geodesic paths and their velocity
targets, so its choice affects the regression problem.
Several methods have been proposed for choosing $\pi$ 
\citep{pooladian2023msfm,tong2024otcfm}.

\paragraph{Problem setup: selecting endpoint couplings.}
We consider the problem of choosing a coupling $\pi\in\Pi(q_0,q_1)$.
Its endpoint cost is
\begin{align}
    C(\pi):=\mathbb E_{(x_0,x_1)\sim\pi}[ d_{\mathcal M}(x_0,x_1)^2]. \label{def:cost}
\end{align}
We seek to minimize \eqref{def:cost} efficiently over couplings $\pi$.

A common baseline uses the independent
product coupling \(\pi=q_0\otimes q_1\).
Since directly minimizing the cost \eqref{def:cost} requires substantial computation time, several approximation methods have been proposed. For example, \citet{pooladian2023msfm} and \citet{tong2024otcfm} construct $\pi$ using optimal transport, and \citet{mahey2023swgg}, \citet{liu2025est}, and \citet{chapel2025differentiable} develop methods based on sliced optimal transport.

\section{GeoSliM: Geodesic-Cost-Selected Circular Slicing on Manifolds}
\label{method}

\subsection{Slicing to the circle}
\label{prelim-spherical-sliced-ot}

\texttt{GeoSliM} (i) maps the endpoints to the circle on each slice, (ii) constructs one candidate coupling per slice by circular optimal transport, and (iii) selects the candidate coupling with the lowest squared geodesic endpoint cost on the original manifold.
We first define the slice maps and the circular optimal transport problem.

\paragraph{Slice map for reduction to the circle.}
Assume that the manifold $\mathcal{M}$ is known. Let \(\Omega_{\mathcal M}\) be a standard Borel slice parameter space, and let \(s_\omega:\mathcal M\to\mathbb S^1\) be a circle-valued slice map for each \(\omega\in\Omega_{\mathcal M}\) such that \((\omega,x)\mapsto s_\omega(x)\) is jointly Borel measurable.
We call \((s_\omega)_{\omega\in\Omega_{\mathcal M}}\) a \emph{slice family}.
Slice families are circle-valued counterparts of the nonlinear real-valued slices used in generalized sliced-Wasserstein distances \citep{kolouri2019generalized}.
Sampling \(\omega\) from a probability measure \(\rho_{\mathcal M}\) on \(\Omega_{\mathcal M}\) selects the map \(s_\omega\); we call \(\rho_{\mathcal M}\) a \emph{slice parameter law} for this family. The family specifies the maps, while the law assigns probabilities to sets of their parameters.
Examples follow.

\begin{example}[Sphere]\label{eg:sphere}
For \(\mathcal M=\mathbb S^{D-1}\), set
\((\Omega_{\mathcal M},\rho_{\mathcal M})=(V_{D,2},\sigma)\), where
\(V_{D,2}=\{U\in\mathbb R^{D\times2}:U^\top U=I_2\}\) and \(\sigma\) is the
rotation-invariant slice parameter law on \(V_{D,2}\). For
\(U\in V_{D,2}\), we use the
great-circle slice of \citet{bonet2023ssw}, identifying \(\mathbb S^1\) with
the unit circle in \(\mathbb R^2\):
$
 s_U(x)=U^\top x/\|U^\top x\|_2$,
$ U^\top x\ne0.
$
At \(U^\top x=0\), we set \(s_U(x)=(1,0)\in\mathbb S^1\). 
\end{example}

\begin{example}[Torus]\label{eg:torus}
For \(\mathcal M=\mathbb T^D\), set
\((\Omega_{\mathcal M},\rho_{\mathcal M})=(\mathcal P_D,\rho)\), where \(\mathcal P_D\) consists of the nonzero integer vectors
\(\mathbf m=(m_1,\ldots,m_D)\in\mathbb Z^D\) whose coordinates are jointly coprime
and whose first nonzero entry is positive.
For \(\mathbf m\in\mathcal P_D\), define
\(s_{\mathbf m}:\mathbb T^D\to\mathbb S^1\) by
\(s_{\mathbf m}(x)=\mathbf m\cdot x\bmod 2\pi\).
Let \(\rho\) be any slice parameter law on \(\mathcal P_D\). We choose \(\mathcal P_D\) in this way to ensure realizability: if \(D\ge2\) and \(\rho\)
assigns positive mass to every \(\mathbf m\in\mathcal P_D\), then
every finite-batch permutation coupling is realizable under the batch conditions
of Theorem~\ref{thm:idealized-reachability}. Appendix~\ref{app:torus-proposal-details} gives
the slice parameter law used in the experiments.
\end{example}

These sphere and torus slice families induce sliced-Wasserstein metrics under the conditions of Section~\ref{subsec:population-metricity}.

\vspace{\baselineskip}

\begin{remark}[Beyond spheres and tori]
For general Riemannian manifolds \(\mathcal{M}\), it is always possible to construct slice maps for reduction to \(\mathbb S^1\). 
Appendix~\ref{app:general-slice-expressivity-proof} provides
constructions of \(\mathbb S^1\)-valued slice maps for  \(\mathcal{M}\), and for special cases such as closed Riemannian manifolds and compact homogeneous spaces.
\end{remark}

\paragraph{Circular optimal transport (OT).}\label{prelim-circle-ot}
We recall circular OT following \citet{delon2010circle}. 
For a fixed $\omega \in \Omega_{\mathcal{M}}$, we measure the difference between $q_0$ and $q_1$ using the transport cost between their sliced measures $(s_\omega)_\# q_0$ and $(s_\omega)_\# q_1$ on \(\mathbb S^1\).
Choose an arbitrary point on
\(\mathbb S^1\) as the cut point \(0\). For \(i=0,1\), let \(F=F_{(s_\omega)_\#q_i}\) denote the cumulative distribution function of \((s_\omega)_\#q_i\), extended to \(\mathbb R\) by \(F(z+2\pi)=F(z)+1\). Its quantile function satisfies \(F^{-1}(t+1)=F^{-1}(t)+2\pi\). The circular OT cost is
\begin{equation}
\label{eq:circular-ot-quantile-shift}
\inf_{\pi\in\Pi(q_0,q_1)}
\mathbb E_{(x,y)\sim\pi}\left[
d_{\mathbb S^1}\left(s_\omega(x),s_\omega(y)\right)^2
\right]
=
\inf_{\alpha\in\mathbb R}
\int_0^1
\left|
F_{(s_\omega )_\# q_0}^{-1}(t)
-F_{(s_\omega )_\# q_1}^{-1}(t+\alpha)
\right|^2 dt.
\end{equation}
The right-hand side simplifies computing the left-hand side and reduces computational cost by replacing coupling optimization with a scalar search over \(\alpha\).

Circular OT also yields a coupling.
Let \(\alpha_\omega^\star\) be any minimizer of the
right-hand side of \eqref{eq:circular-ot-quantile-shift}. Then the pair
\((F_{(s_\omega )_\# q_0}^{-1}(t)\bmod 2\pi,
F_{(s_\omega )_\# q_1}^{-1}(t+\alpha_\omega^\star)\bmod 2\pi)\) with \(t\sim\mathcal U[0,1]\) defines an optimal coupling of the projected source and target laws on \(\mathbb S^1\).

\citet{delon2010circle} provide a binary-search algorithm for the scalar
shift $\alpha$ in \eqref{eq:circular-ot-quantile-shift}. For empirical measures formed
from \(N\) samples each, their algorithm computes exact circular OT
in \(O(N\log N)\) time.
By contrast, standard exact assignment for multidimensional samples takes $O(N^3)$ time given the cost matrix \citep{chewi2019matching,cuturi2013sinkhorn}.

\begin{figure*}[t]
\centering
\includegraphics[width=0.98\textwidth]{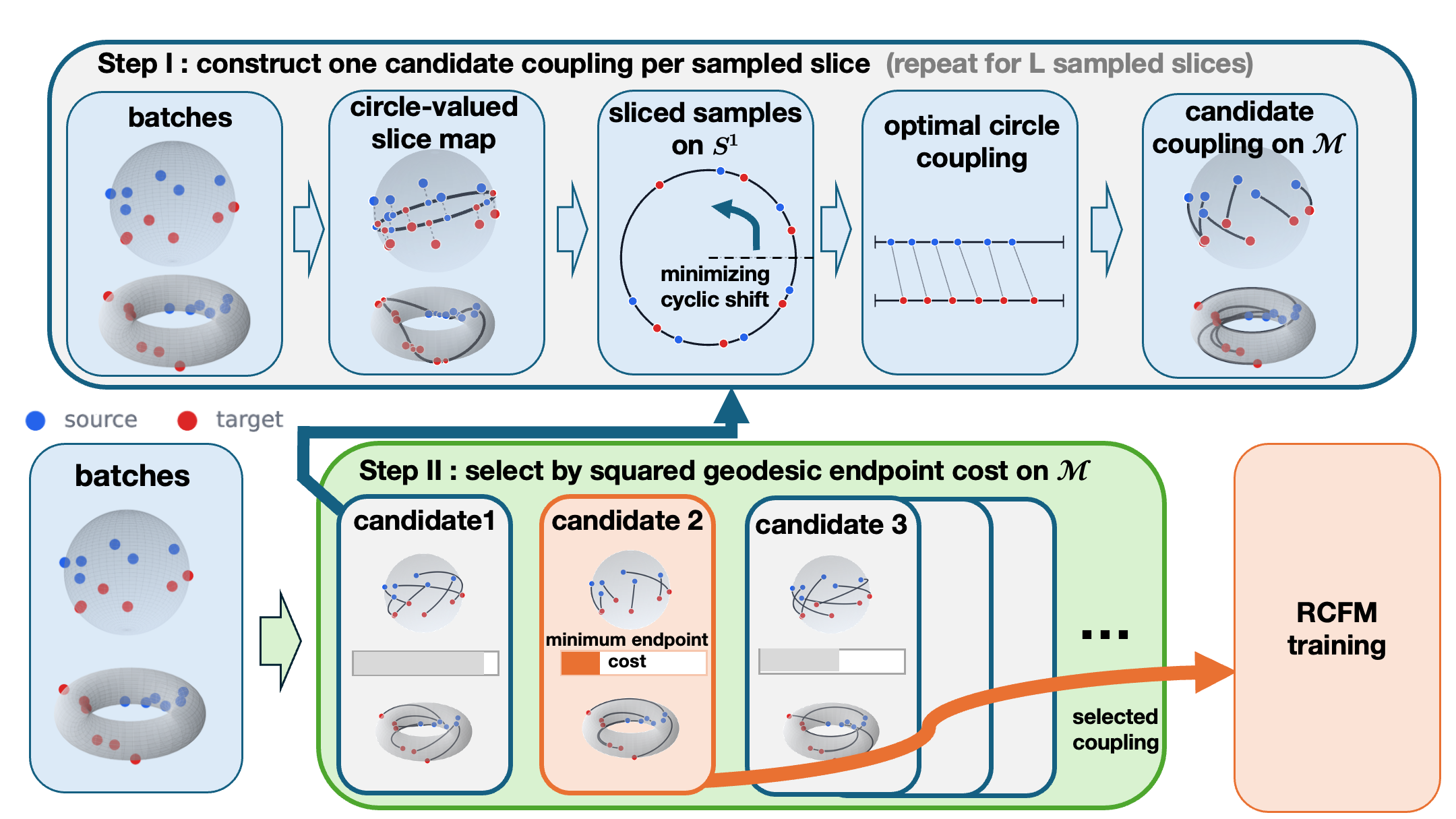}
\caption{Schematic of Geodesic-Cost-Selected Circular Slicing on
Manifolds (\texttt{GeoSliM}) for source and target batches of size \(N\).
For each parameter \(\omega\) sampled from the slice parameter law
\(\rho_{\mathcal M}\), the corresponding circle-valued slice map
\(s_\omega:\mathcal M\to\mathbb S^1\) maps both batches to
\(\mathbb S^1\). Circular optimal transport matches the sliced sample
indices, and the same matching defines a candidate coupling on
\(\mathcal M\). Repeating this construction for \(L\) independent
slices, \texttt{GeoSliM} selects the candidate with the smallest squared
geodesic endpoint cost on \(\mathcal M\).
}
\label{fig:method-overview}
\end{figure*}

\subsection{Proposed method}
\label{transport-plan-construction}

\paragraph{Step I: Generate candidate couplings.}
For each \(\omega \in \Omega_{\mathcal{M}}\), \texttt{GeoSliM} uses the
candidate coupling \(\pi_\omega\) obtained by lifting an optimal coupling on \(\mathbb S^1\) to \(\mathcal M\), drawing the two endpoints independently from the fibers of their slice values.
This extends the Monge--Independent plan of \citet{muzellec2019subspace}, defined from a transport map between linear subspace projections in Euclidean space, to optimal circle couplings of circle-valued slices; \citet{tanguy2025stp} use the same lift for sliced plans.
Its pushforward \((s_\omega,s_\omega)_\#\pi_\omega\) is an optimal coupling on \(\mathbb S^1\), so
\begin{equation}
    \pi_\omega\in\argmin_{\pi\in\Pi(q_0,q_1)}
\mathbb E_{(x,y)\sim\pi}[
d_{\mathbb S^1} \left(s_\omega(x),s_\omega(y)\right)^2].\label{eq:pi_argmin}
\end{equation}

\paragraph{Step II: Select the candidate coupling.}
For a finite number \(L\) of slices, \texttt{GeoSliM} draws \(\omega_1,\ldots,\omega_L\overset{\mathrm{i.i.d.}}{\sim}\rho_{\mathcal M}\). It then selects the coupling with the smallest endpoint cost on the original manifold:
\[
\pi_L\in
\argmin_{\pi\in\{\pi_{\omega_1},\ldots,\pi_{\omega_L}\}}
\mathbb E_{(x,y)\sim\pi}[d_{\mathcal M}(x,y)^2].
\]
Ties are resolved by taking the first minimizer in sampled order.

\paragraph{Finite-batch procedure.}
For a sampled batch \(B=((x_i)_{i=1}^N,(y_j)_{j=1}^N)\), each sampled slice
\(\omega_\ell\) induces a candidate coupling \(\widehat\pi_{B,\omega_\ell}\) on \(\mathcal M\) via an optimal matching of the sliced samples.
\texttt{GeoSliM} returns \(\widehat\pi_L\), the candidate attaining the minimum squared geodesic endpoint cost on \(\mathcal M\).
After slicing, constructing one candidate takes \(O(N\log N)\) time.
On the sphere and torus, computing its endpoint cost takes \(O(N)\) time at fixed dimension $D$.
Thus constructing and scoring all \(L\) candidates takes \(O(LN\log N)\) time in total.
Figure~\ref{fig:method-overview} illustrates this finite-batch procedure.

\section{Coupling Realizability and Sliced-Wasserstein Metricity}
\label{sec:finite-budget-theory}

We investigate theoretical properties of the slice-induced coupling used by \texttt{GeoSliM}.
Under the conditions below, any given permutation coupling on a finite batch is the unique circular OT solution with positive probability over the choice of slice.
Consequently, a suitable slice can realize an empirical optimal-transport coupling on the
original manifold. The sphere and torus slice families also distinguish population distributions and define sliced-Wasserstein metrics (Theorem~\ref{thm:concrete-population-metricity}).
In this section, for finite batches with distinct points, we restrict attention to \emph{permutation couplings}, those induced by permutations of the batch indices.

We say that \emph{a permutation coupling $\pi$ is realizable by the slice family $(s_\omega)_{\omega\in\Omega_{\mathcal M}}$ with slice parameter law $\rho_{\mathcal M}$} if $\pi$ is the unique minimizer in the empirical-measure version of \eqref{eq:pi_argmin} with positive probability over $\omega\sim\rho_{\mathcal M}$.

\subsection{Realizability on general Riemannian manifolds}

We first establish realizability on general Riemannian manifolds.

\begin{theorem}[General realizability of all permutation couplings]
\label{thm:general-finite-batch-realization}
On every Riemannian manifold \(\mathcal M\), a slice family of smooth circle-valued maps and a slice parameter law can be fixed independently of the batch size and the batches.
With this family and law, every permutation coupling is realizable
on every pair of size-\(N\) batches whose \(2N\) points are all distinct.
 \end{theorem}

The proof constructs a slice that sends the two points of each matched pair to
the same point on the circle and sends different pairs to different points. The
target permutation is then the unique optimal coupling on the circle, and it remains so
for every slice in an open neighborhood of positive probability.
Theorem~\ref{general-finite-batch-realization-proof} in
Appendix~\ref{app:general-slice-expressivity-proof} gives the complete
construction and proof.

\paragraph{Role of circles on unbounded manifolds.}
This construction does not require the manifold \(\mathcal M\) to be compact; it
can be applied, for example, to Euclidean and hyperbolic manifolds. The circle is the codomain of a smooth slice map;
no closed geodesic in \(\mathcal M\) is required. The circle provides a common
one-dimensional OT problem, and the slice family with its slice parameter law can realize every
empirical permutation coupling under the theorem's conditions.
Consequently, the family can realize an empirical optimal-transport coupling
on the original manifold. Distinct measures have different slice pushforwards with positive probability, so the resulting sliced-Wasserstein distance is a metric on the Borel probability measures on \(\mathcal M\) (Corollary~\ref{cor:general-sw-metric}).

\subsection{Realizability on spheres and tori}

We next establish the corresponding result for the fixed sphere and torus slice
families from Section~\ref{prelim-spherical-sliced-ot}, with slice parameter law
\(\rho_{\mathcal M}\).
For a linear subspace \(E\subset\mathbb R^D\), \(\operatorname{proj}_E\) denotes the orthogonal projection of \(\mathbb R^D\) onto \(E\).

\begin{theorem}[Realizability of all permutation couplings]
\label{thm:idealized-reachability}
Fix batches \((x_i)_{i=1}^N\) and \((y_i)_{i=1}^N\) with \(N\ge2\); the case \(N=1\) is trivial.
\mbox{}
\begin{enumerate}
\item For $\mathcal{M} = \mathbb{S}^{D-1}$, suppose \(D\ge N+2\).
For every permutation \(P\) of \(\{1,\ldots,N\}\), set
\(E_P=\operatorname{span}\{x_i-y_{P(i)}:1\le i\le N\}^{\perp}\).
Assume that the vectors \(\operatorname{proj}_{E_P}x_i\), \(1\le i\le N\),
are nonzero and pairwise linearly independent for every \(P\).
Then every permutation coupling is realizable by the great-circle slice family with the rotation-invariant slice parameter law \(\sigma\) of Example~\ref{eg:sphere} in Section~\ref{method}.
\item For $\mathcal{M} = \mathbb{T}^D$ with \(D\ge2\), let \(x_{ir},y_{ir}\in[0,2\pi)\) denote the \(r\)-th
coordinates of \(x_i\) and \(y_i\), respectively. Suppose there is a coordinate index
\(r\in\{1,\ldots,D\}\) for which the numbers
\(2\pi,x_{1r},\ldots,x_{Nr},y_{1r},\ldots,y_{Nr}\) are rationally independent.
Assume that the slice parameter law \(\rho\) on \(\mathcal P_D\) satisfies
\(\rho(\mathbf m)>0\) for every \(\mathbf m\in\mathcal P_D\).
Then every permutation coupling is realizable by the torus slice family
with this slice parameter law \(\rho\) of Example~\ref{eg:torus} in Section~\ref{method}.
\end{enumerate}
\end{theorem}
It follows immediately that a slice can realize an empirical optimal-transport
coupling on the original manifold.

Appendix~\ref{app:idealized-reachability-proof} gives the proofs. On the sphere, a suitable slice maps the two points of each matched pair to the same point on the circle. On the torus, Kronecker's approximation theorem gives slices mapping each matched pair arbitrarily close to its own point on the circle.

\citet{tanguy2025stp} proved the Euclidean counterpart of this theorem for linear projections: if the \(2N\) points of the two batches are in general position (no \(k+2\) of them lie in a common \(k\)-dimensional affine subspace) in \(\mathbb R^D\) and \(D\ge 2N-1\), then any prescribed pairing of source and target points can be realized by a single linear projection (their Definition~7 and Proposition~11).
Our Theorem~\ref{thm:idealized-reachability} is its counterpart on the sphere and the torus, with a lower sufficient dimension except for very small \(N\).
On the sphere \(\mathbb S^{D-1}\), under the theorem's condition, \(D\ge N+2\) suffices for great-circle slices to realize every permutation, and \(N+2<2N-1\) (Tanguy et al.'s bound) for \(N\ge4\).
For the torus \(\mathbb T^D\) embedded in \(\mathbb R^{2D}\), Tanguy et al.'s bound gives \(D\ge N\).
Under the assumptions of Theorem~\ref{thm:idealized-reachability}, the torus slices \(s_{\mathbf m}\) realize every permutation for \(D\ge2\), regardless of the finite batch size \(N\).

\subsection{Sliced-Wasserstein metricity}\label{subsec:population-metricity}
Under the conditions below, the spherical and torus slice families define metrics on the respective spaces of probability measures.
We define these distances as follows.
Let \(W_{2,\mathbb S^1}\) denote the \(2\)-Wasserstein distance induced by
the geodesic distance \(d_{\mathbb S^1}\) defined in Section~\ref{introduction}.
Using the slice parameter laws \(\sigma\) and \(\rho\) from Section~\ref{method}, define the spherical sliced-Wasserstein (SSW) and
torus sliced-Wasserstein (TSW) distances by
\begin{align*}    
&\mathrm{SSW}_{2}^2(\mu,\nu)
=\int_{V_{D,2}}W_{2,\mathbb S^1}^2
 \bigl((s_U)_\#\mu,(s_U)_\#\nu\bigr) d\sigma(U),\\
&\mathrm{TSW}_{2,\rho}^2(\mu,\nu)
=\sum_{\mathbf m\in\mathcal P_D}\rho(\mathbf m)
 W_{2,\mathbb S^1}^2
 \bigl((s_{\mathbf m})_\#\mu,(s_{\mathbf m})_\#\nu\bigr).
\end{align*}

Then, we obtain the following result on the metricity of the distances:

\begin{theorem}[Metrics induced by the sphere and torus slice families]
\label{thm:concrete-population-metricity}
\mbox{}
\begin{enumerate}
\item If \(D\ge3\), then \(\mathrm{SSW}_{2}\) is a metric on
the Borel probability measures on \(\mathbb S^{D-1}\).
\item Let \(D\ge1\), and let \(\rho\) be any slice parameter law on
\(\mathcal P_D\), as defined in Example~\ref{eg:torus}. Then
\(\mathrm{TSW}_{2,\rho}\) is a metric on the Borel probability measures on
\(\mathbb T^D\) if and only if \(\rho(\mathbf m)>0\) for every
\(\mathbf m\in\mathcal P_D\); equivalently,
\(\operatorname{supp}(\rho)=\mathcal P_D\).
\end{enumerate}
\end{theorem}

Appendix~\ref{app:auxiliary-metricity} proves the theorem for every Wasserstein exponent \(p\) with \(1\le p<\infty\). The extension to general manifolds is given in Appendix~\ref{app:general-slice-expressivity-proof}.
As a related result, \citet{bonet2023ssw} proved that SSW is a pseudometric on absolutely continuous probability measures and left open whether \(\mathrm{SSW}(\mu,\nu)=0\) implies \(\mu=\nu\).
This question has since been answered in two special cases.
\citet[Theorem~5.1]{quellmalz2023sliced} proved metricity on $\Sph^2$ for all probability measures, and \citet[Theorem~D.3]{liu2025lssot} proved it in general dimension for probability measures with continuous densities.
Theorem~\ref{thm:concrete-population-metricity} extends these results to all probability measures on $\Sph^{D-1}$ for every $D\ge3$ (Appendix~\ref{app:auxiliary-metricity}).

\subsection{Sample complexity of the GeoSliM endpoint cost}\label{sec:theory-additions}
\label{subsec:theory-rate}\label{subsec:theory-setup}\label{subsec:theory-ot-search}
\texttt{GeoSliM} uses a finite batch to find the lowest endpoint cost among \(L\) sampled slices.
We bound the expected absolute difference between this empirical minimum cost and the population minimum cost over the same slices.
Under the density assumptions below, a sample size independent of dimension suffices to achieve a given accuracy.

On the unit sphere, we use the pointwise cost \(c(x,y)=d_{\mathcal M}(x,y)^2\).
On the flat torus, we use the normalized pointwise cost \(c(x,y)=d_{\Tor^D}(x,y)^2/D\).
In both cases, the maximum endpoint cost is \(M_c=\pi^2\) in every dimension.
We draw \(N\) i.i.d.\ samples from each endpoint distribution and \(L\) i.i.d.\ slice parameters from \(\rho_{\mathcal M}\).
The two batches and the sampled slices are mutually independent.
Let \(\widehat\pi_L\) be the empirical candidate with the lowest empirical endpoint cost, and let \(\pi_L\) be the population candidate with the lowest population endpoint cost over the same slices.

We additionally introduce an assumption on probability densities of the endpoint distributions.
\begin{assumption}[Probability  densities]\label{asmp:smooth_density}
Let \(\mathcal M\) be \(\Sph^{D-1}\) or \(\Tor^D\).
Suppose that the endpoint distributions \(q_0,q_1\) have strictly positive \(C^1\) densities \(p_0,p_1\) with respect to Riemannian volume, and that, for \(j=0,1\), the following bounds hold with a common constant \(\Lambda\) independent of \(D\):
\[
\sup_{x\in\Sph^{D-1}}\|\nabla_{\Sph}\log p_j(x)\|\le\Lambda\quad(\mathcal M=\Sph^{D-1}),
\qquad
\max_{1\le c\le D}\sup_{x\in\Tor^D}|\partial_{x_c}\log p_j(x)|\le\Lambda\quad(\mathcal M=\Tor^D),
\]
where \(\nabla_{\Sph}\) denotes the Riemannian gradient on \(\Sph^{D-1}\).
The norm \(\|\nabla_{\Sph}\log p_j(x)\|\) is the largest absolute rate of change of \(\log p_j\) over all unit tangent directions at \(x\).
On the torus, \(x_c\) denotes the \(c\)-th angular coordinate.
\end{assumption}

Under this assumption, we obtain the following upper bound on the sample complexity.

\begin{theorem}[Error bound for the minimum endpoint cost]\label{thm:rate}
Let \(\mathcal M\) be the unit sphere \(\Sph^{D-1}\) with the great-circle slices of Example~\ref{eg:sphere}, or the flat torus \(\Tor^D\) with the slices of Example~\ref{eg:torus}.
Suppose Assumption \ref{asmp:smooth_density} holds with $\Lambda$.
Then, there is a constant \(K\) depending only on \(\Lambda\) 
such that, for all \(N,L\geq1\),
\begin{equation}
 \E \left[ \left\lvert \Cemp{L}-\Clift{L}\right\rvert \right]
 \leq \pi^2K\sqrt{\frac{\log(6L)+1}{2N}}.
 \label{eq:selected-population-mean}
\end{equation}
The outer expectation is over the two batches and the sampled slices.
\end{theorem}

Importantly, the order of the upper bound is \(O(N^{-1/2})\) with fixed $L$, which does not depend on the dimension under the condition above.
This result implies that the sample complexity is free from the dimensionality of the data, while the original Wasserstein distance suffers from the curse of dimensionality \citep{weedbach}.

Appendix~\ref{app2:rate} gives the full proof of Theorem~\ref{thm:rate} and a corresponding sampling-error bound for compact Riemannian manifolds under the regularity conditions of Theorem~\ref{thm:population-rate}.

\section{Experiments}\label{experiment}
\raggedbottom

We compare \texttt{GeoSliM} with baseline methods in several settings to verify its performance and advantages.
In all experiments on tori, \texttt{GeoSliM} samples its slice directions from the random-walk distribution described in Appendix~\ref{app:torus-proposal-details}.

\subsection{Endpoint cost by GeoSliM on real-world data}
\label{subsec:main-endpoint-tradeoff}

We test whether \texttt{GeoSliM} yields a lower endpoint cost than each of three linear slicing baselines.
To construct one candidate coupling per slice, \texttt{GeoSliM} matches the projected samples on the circle, whereas the baselines match them on the real line, as in \citet{mahey2023swgg}.
For each method, we select the candidate with the lowest endpoint cost on the original torus (Section~\ref{transport-plan-construction}), so we can compare the effects of circular and linear slicing on endpoint cost.

We use two groups of residues from the SidechainNet dataset \citep{king2021sidechainnet}, \textit{General residues}, which are not followed by a proline, and \textit{Pre-Pro residues},  which are; both exclude glycine and proline (Appendix~\ref{app:natural-protein-setup}).
We use General residues as the source and Pre-Pro residues as the target. For each batch size \(N\in\{256,512\}\), we draw \(N\) points from each group.
Each point \(z=(z_1,z_2)\in\mathbb T^2\) represents a pair of protein backbone torsion angles.

The three baselines use different linear slices.
For a point \(z=(z_1,z_2)\in\mathbb T^2\), the periodic-linear baseline uses
\(a^\top(\cos z_1,\sin z_1,\cos z_2,\sin z_2)\) with \(a\in\mathbb S^3\),
and the raw-angle linear baseline uses \(b^\top z\) with \(b\in\mathbb S^1\).
The third baseline uses the same directions \(\mathbf m\) as \texttt{GeoSliM} and computes \(\mathbf m^\top z\) without reduction modulo \(2\pi\).
The first two baselines draw their directions independently and uniformly.
All four methods use \(L=128\) slices per batch.
Appendix~\ref{app:natural-protein-setup} describes the data and the evaluation protocol.

For each batch \(B\), the set of couplings of its two empirical measures is
\(
\Pi_B:=\Pi\bigl(N^{-1}\sum_{i=1}^N\delta_{x_i},\,N^{-1}\sum_{j=1}^N\delta_{y_j}\bigr).
\)
Let \(C^\star(B) := \min_{\pi_B\in\Pi_B} C(\pi_B)\), and let
\(C^{\mathrm{unif}}(B) := N^{-2}\sum_{i,j=1}^N
d_{\mathcal M}(x_i,y_j)^2\) be the expected cost of a uniformly
random one-to-one coupling on this batch.
When \(C^{\mathrm{unif}}(B)>C^\star(B)\), we report the normalized
empirical-OT excess cost
\(
R_B(\widehat\pi_B)
:= \frac{C(\widehat\pi_B)-C^\star(B)}
        {C^{\mathrm{unif}}(B)-C^\star(B)}.
\)
We report \(R_B\) as a percentage: \(0\%\) denotes exact empirical OT and
\(100\%\) denotes the expected cost of a uniformly random one-to-one coupling;
lower is better.

\begin{table}[htbp]
\centering
\begin{tabular}{lcc}
\toprule
Method & \(N=256\) & \(N=512\) \\
\midrule
\texttt{GeoSliM} & \(\mathbf{27.81\pm1.71\%}\) & \(\mathbf{27.40\pm1.86\%}\) \\
Periodic-linear & \(37.75\pm1.83\%\) & \(37.77\pm2.46\%\) \\
Raw-angle linear & \(45.68\pm3.47\%\) & \(47.83\pm2.80\%\) \\
Same-slice-direction linear & \(51.22\pm5.20\%\) & \(52.93\pm2.90\%\) \\
\bottomrule
\end{tabular}
\caption{
Normalized empirical-OT excess cost \(R_B\) of the coupling returned by each method.
Values are means \(\pm\) one sample standard deviation across five seeds at each batch size.
Lower is better. \label{tab:natural-protein-circular-controls}}
\end{table}

At both batch sizes, \texttt{GeoSliM} achieves a lower \(R_B\) than all three linear slicing baselines on each of the five batches (Table~\ref{tab:natural-protein-circular-controls}).

\subsection{Coupling construction time}
\label{synthetic-1024-dimensional-comparison}

We empirically study the computing time of \texttt{GeoSliM} by comparing it with the following baselines:
(i) \textit{independent pairing}: it follows the RCFM formulation of \citet{chen2024fmogg}, who draw source and target endpoints independently.
(ii) \textit{hardened Sinkhorn}: we compute a minibatch entropic OT coupling with the Sinkhorn algorithm \citep{cuturi2013sinkhorn}, as in \citet{pooladian2023msfm} and \citet{tong2024otcfm}, and convert it into a one-to-one coupling by greedy matching.
We use entropic regularization $\varepsilon=0.05$ and $T=200$ Sinkhorn iterations.

For data, we use manifold analogues of Gaussian mixtures:
On the sphere, we use four-component von Mises--Fisher (vMF) mixtures, and on the torus, we use four-component low-rank wrapped-Gaussian (LRWG) mixtures.
For each family, we generate the source and target distributions independently, then compute a coupling between them.
We evaluate endpoint cost using the normalized empirical-OT excess cost \(R_B\) defined in Section~\ref{subsec:main-endpoint-tradeoff} and measure the computing time required to construct each coupling. Appendix~\ref{app:a100-coupling-remeasurement} describes the timing protocol and solver settings, and Appendix~\ref{app:synthetic-data-generation-constants} gives the data generation procedure.

\begin{figure}[htbp]
\centering
\includegraphics[width=0.78\linewidth]{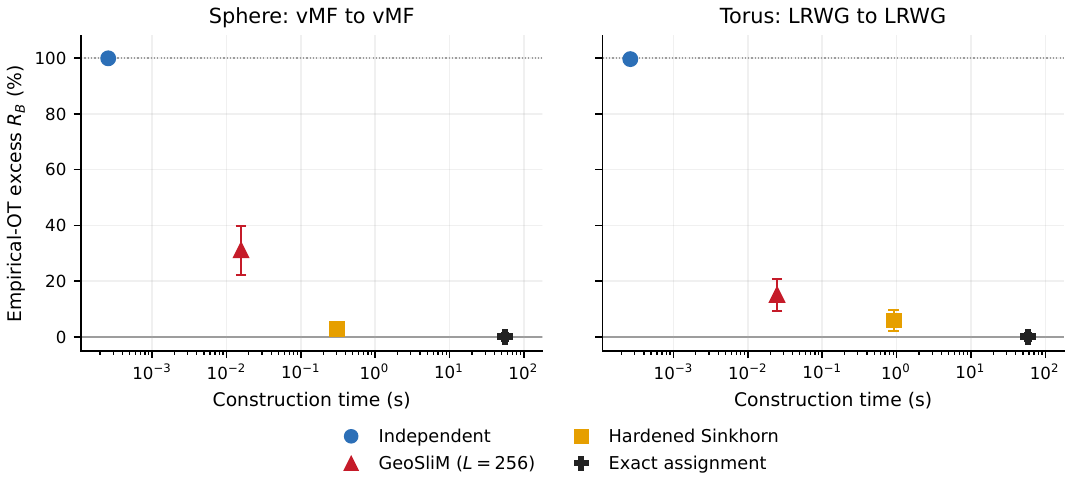}
\caption{Normalized empirical-OT excess cost \(R_B\) (\%) versus coupling construction time on the sphere and torus at \(D=1024\) and \(N=8192\).
Points show means over six endpoint batches per distribution pair, and error bars indicate \(\pm 1\) sample standard deviation.
Lower values on both axes are better.}
\label{fig:main-coupling-cost}
\end{figure}

Figure~\ref{fig:main-coupling-cost} plots \(R_B\) against construction time at \(D=1024\) and \(N=8192\).
On both the sphere and the torus, the independent pairing is the fastest of the three methods, and hardened Sinkhorn attains the lowest \(R_B\).
\texttt{GeoSliM} achieves a lower endpoint cost than independent pairing while constructing couplings faster than hardened Sinkhorn.

\subsection{Quality of flows learned with GeoSliM}\label{subsec:learned-flow-comparison}
We test whether training RCFM with \texttt{GeoSliM} couplings yields a closer fit to the target distribution.
We train RCFM with three couplings: \texttt{GeoSliM}, independent pairing, and hardened Sinkhorn (Section~\ref{synthetic-1024-dimensional-comparison}).
We refer to the resulting models as \texttt{GeoSliM-RCFM}, independent RCFM, and hardened Sinkhorn RCFM.

As a setup, on \(\mathbb T^{1024}\), we generate two LRWG mixture distributions, as in Section \ref{synthetic-1024-dimensional-comparison}, and train each model to transport samples from one to another.
All three methods use a batch size of \(N=1024\), and \texttt{GeoSliM} samples \(L=1024\) slice directions per batch.
Following \citet{chen2024fmogg}, we represent the velocity field with a six-layer multilayer perceptron of width \(512\).
We train each model at a fixed learning rate of \(10^{-4}\) for at most \(500{,}000\) updates.
We repeat data generation and training using the same five random seeds for all three methods.

\begin{figure}[htbp]
\centering
\centering
\begin{tabular}{lcc}
\toprule
RCFM variant & Test coord-sNLL & Test \(W_2\) \\
\midrule
Independent RCFM & \(7729.8\pm551.5\) & \(13.321\pm1.337\) \\
Hardened Sinkhorn RCFM & \(6124.5\pm374.5\) &
\(12.310\pm0.650\) \\
\texttt{GeoSliM-RCFM}, \(L=1024\) & \(\mathbf{5275.8\pm161.7}\) &
\(12.012\pm1.082\) \\
\bottomrule
\end{tabular}\captionof{table}{Test coord-sNLL and empirical \(W_2\) for three RCFM variants trained on the LRWG-to-LRWG task (\(\mathbb T^{1024}\), batch size \(N=1024\)).
Values are means \(\pm\) one sample standard deviation across five seeds.
Lower is better for both metrics.\label{tab:samebatch-torus-main}}
\end{figure}

We measure the distance between generated and target samples using empirical \(W_2\), computed by exact assignment with squared geodesic costs on the torus.
For each run, we select the checkpoint with the lowest recorded validation \(W_2\).
On the test set, we evaluate the selected model using both \(W_2\) and a coordinate surrogate negative-log score (coord-sNLL).
We use an approximation to the wrapped source density to compute this score, which assesses the model's fit to held-out target samples.
Lower values are better for both metrics.
Appendix~\ref{app:reproducibility-summary} describes the stopping rule, and Appendix~\ref{app:evaluation-metrics} gives the evaluation formulas.

Table~\ref{tab:samebatch-torus-main} summarizes both test metrics across seeds.
\texttt{GeoSliM-RCFM} achieved the lowest test coord-sNLL for each of the five seeds, and also had the lowest mean test \(W_2\).

\subsection{RCFM with GeoSliM on real-world data}

We extend the comparison in Section~\ref{subsec:learned-flow-comparison} to two real-data tasks and ask whether flows trained with \texttt{GeoSliM} couplings reproduce the target distributions more closely than those trained with hardened Sinkhorn couplings.
We select \textit{hardened Sinkhorn} as the baseline, since it attained a lower endpoint cost than \texttt{GeoSliM} on both synthetic tasks in Section~\ref{synthetic-1024-dimensional-comparison}.

On \textit{SidechainNet} \citep{king2021sidechainnet}, we learn a flow from the uniform distribution to the distribution of protein backbone angles on \(\mathbb T^{512}\).
On \textit{AG News} \citep{zhang2015charcnn}, we learn a flow from the distribution of Business article embeddings to that of Sports article embeddings.
We encode each article with BGE-large-en-v1.5 \citep{xiao2024cpack,baai2023bgelargeenv15} and normalize its embedding to unit length, yielding a point on \(\mathbb S^{1023}\).
Appendix~\ref{app:real-data-preprocessing} describes the data splits and preprocessing.

For each task, we train both models for 500,000 updates with a batch size of \(N=1024\), using the same five seeds.
\texttt{GeoSliM} samples \(L=512\) slices per batch.
For each run, we select the checkpoint with the lowest recorded validation \(W_2\).
We then compute the empirical \(W_2\) between samples generated by the selected model and target samples from the test set.

\begin{figure}[htbp]
\centering
\begin{subfigure}[t]{0.49\textwidth}
\centering
\includegraphics[width=0.96\linewidth]{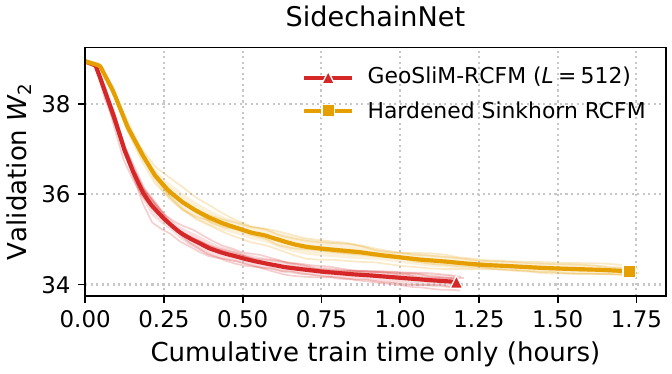}
\caption{SidechainNet backbone angles (\(\mathbb T^{512}\)).}
\label{fig:main-sidechainnet-w2}
\end{subfigure}
\hfill
\begin{subfigure}[t]{0.49\textwidth}
\centering
\includegraphics[width=\linewidth]{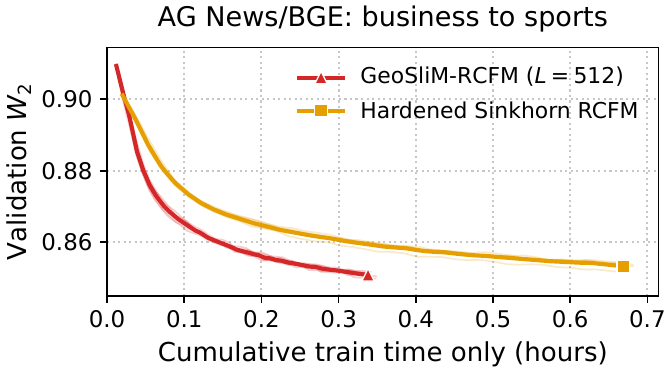}
\caption{AG News/BGE embeddings (\(\mathbb S^{1023}\), Business to Sports).}
\label{fig:main-agnews-w2}
\end{subfigure}
\caption{Validation \(W_2\) versus cumulative training time (hours) for \texttt{GeoSliM-RCFM} and hardened Sinkhorn RCFM.
Thin curves show individual runs, and thick curves show the mean across five seeds for each method.
Lower \(W_2\) is better.}
\label{fig:main-real-data}
\end{figure}

Figure~\ref{fig:main-real-data} plots validation \(W_2\) against cumulative time spent in the training loop without compilation and periodic evaluation.
For all five seeds on each task, \texttt{GeoSliM-RCFM} achieved a lower test \(W_2\) than hardened Sinkhorn RCFM and reached its best validation \(W_2\) in less wall-clock time: $1.21$ versus $1.76$ hours on SidechainNet and $0.38$ versus $0.71$ hours on AG News (Table~\ref{tab:realdata-torus-results}).

\flushbottom
\section{Related Work}\label{sec:related-work}

\paragraph{Sliced transport plans and endpoint coupling.}
Min-SWGG selects projection-induced transport maps by original-space cost \citep{mahey2023swgg}. Differentiable Generalized Sliced Wasserstein Plans (DGSWP) use a differentiable approximation of min-GSWP and provide optimized slice-induced plans as endpoint couplings in Euclidean conditional flow matching (CFM) \citep{chapel2025differentiable}.
\texttt{GeoSliM} applies this principle to circle-valued manifold slices, scoring candidates by squared geodesic endpoint cost.

\paragraph{Manifold slice constructions.}
SSW compares great-circle pushforwards, and Non-Euclidean Sliced Optimal Transport Sampling (NESOTS) uses the same projections with circular assignments in iterative particle updates \citep{bonet2023ssw,genest2024nesots}. On the sphere, \texttt{GeoSliM} uses the same great-circle projections and selects the circular OT assignment with the lowest squared geodesic cost on the sphere as its endpoint coupling.
Torus two-sample testing uses rational-slope closed-geodesic projections on $\mathbb T^2$ \citep{gonzalez2023torus}; \texttt{GeoSliM} instead uses the circle-valued torus slices \(s_{\mathbf m}\) in arbitrary dimension to construct endpoint couplings.

\paragraph{Large-scale coupling methods.}
When the full dense cost matrix (\(N^2\) entries) exceeds the memory available to standard Sinkhorn, minibatch OT constructs flow-matching endpoint couplings within each minibatch \citep{pooladian2023msfm,tong2024otcfm}.
\citet{boite2026expected} study the population coupling induced by repeated minibatch OT, the expected batch OT plan, and show that it converges to the OT plan as the batch size grows.
Large Sinkhorn constructs entropically regularized couplings on larger batches by computing costs on demand at each iteration \citep{zhang2026largesinkhorn}.
\citet{mousavihosseini2026semidiscrete} avoid minibatch OT by first fitting the dual potential of a semidiscrete OT problem between the source distribution and the training set, and then assigning each source sample to a data point through this potential.
On the hypersphere, \citet{lee2026geometry} construct flow-matching couplings by minibatch OT with an angular cost, which still requires the $N\times N$ cost matrix.
\texttt{GeoSliM} avoids the \(O(N^2)\) cost matrix by constructing \(L\) one-dimensional transport plans on the circle, each in \(O(N\log N)\) time, and requires no precomputation over the training set.

\paragraph{Sampling and convergence for sliced methods.}
The sliced-Wasserstein (SW) distance and SSW differ from our method in where they measure transport costs. Sampling-error bounds for SW and SSW concern costs measured in the projected space \citep{nadjahi2020statistical,bonet2023ssw}. We lift circular OT plans and, under regularity assumptions, bound the absolute difference between the empirical and population minima of original-manifold cost over the same slices.

\section{Conclusion and Limitations}\label{sec:conclusion-limitations}
\texttt{GeoSliM} selects slice-induced permutation couplings by original-manifold endpoint cost while retaining the RCFM objective.
Its theory treats finite-batch realizability, sampling error, and candidate search separately. We bound the sampling error after selection in expectation and with high probability, and give dimension-independent sufficient sample sizes for specified distribution families.
The experiments show benefits over linear slicing controls with the same number of slices and a cost--time trade-off against hardened Sinkhorn, while endpoint cost alone does not determine model rankings by coord-sNLL or $W_2$. On SidechainNet and AG News, \texttt{GeoSliM-RCFM}achieved lower test \(W_2\) than hardened Sinkhorn RCFM and reached its best validation \(W_2\) in 31--47\% less wall-clock time.

Three limitations remain. First, realizability guarantees only that a slice realizing a given coupling is drawn with positive probability. How large this probability is depends on the slice parameter law, and we have no complete analysis of it. For example, low-cost candidates can be exponentially rare in $N$ when the source and target laws are uniform on the torus (Proposition~\ref{sp:prop-torus-uniform}). Second, the sampling-error analysis compares the selected cost with the minimum population cost over the same slices, not with the true OT cost, and a positive gap to the true OT cost can remain (Appendix~\ref{app2:gap-overview}, Proposition~\ref{prop:unif-torus-source}). Third, hardened Sinkhorn attains a lower endpoint cost than \texttt{GeoSliM} in the large-batch synthetic comparison (Figure~\ref{fig:main-coupling-cost}), yet \texttt{GeoSliM-RCFM} attains lower test $W_2$ on SidechainNet and AG News. We do not know why \texttt{GeoSliM-RCFM} surpasses hardened Sinkhorn RCFM on these tasks.

\FloatBarrier

\section*{Acknowledgments}
This work was supported by JST ACT-X (JPMJAX25C2), JSPS KAKENHI (24K02904), (25K24910), JST FOREST (JPMJFR216I), ERATO (JPMJER2601), ARiSE (JPMJAR2633), and BOOST (JPMJBY24A9).

\clearpage
\appendix
\raggedbottom

\section{Extended Related Work and Attribution}
\label{app:extended-related-work}
Minimum selection by original-space cost and lifting by products of conditional distributions have precedents. We inherit both and claim no novelty for them. Our results are realizability of permutation couplings and metricity for circle-valued slices (Section~\ref{sec:finite-budget-theory}), together with cost guarantees after candidate construction and selection on the same samples and the dimension dependence of sufficient sample sizes for specified distribution families (Section~\ref{sec:theory-additions}).
For each prior work, we state the part related to this paper, the difference in construction and setting, and the difference in claims, in this order. 

\paragraph{Metricity of spherical sliced Wasserstein.}
\citet[Proposition~5]{bonet2023ssw} established that SSW is a pseudometric on absolutely continuous probability measures and left open whether \(\mathrm{SSW}_p(\mu,\nu)=0\) implies \(\mu=\nu\). For the two-dimensional sphere, \citet[Theorem~5.1]{quellmalz2023sliced} proved metricity of the semicircular sliced Wasserstein distance on all probability measures. Their semicircular slice records azimuth about the normal to the great-circle plane. Changing the frame in that plane applies the same circle isometry to both projected measures and preserves the circular transport cost. In general dimension, \citet[Theorem~D.3]{liu2025lssot} proved metricity of Bonet et al.'s $\mathrm{SSW}_p$ for probability measures with continuous densities. Appendix~\ref{app:auxiliary-metricity} gives a proof for all Borel probability measures on $\mathbb S^{D-1}$ for $D\ge3$. For almost every frame, both measures assign zero mass to the zero-projection set. Away from that set the slice agrees, up to a circle isometry, with the unweighted spherical projection. Injectivity of the mean lifted projection then applies \citep[Definition~4.1 and Corollary~8.2]{goodey2011spherical}.
\paragraph{Endpoint-coupling methods.}
Minibatch OT constructs endpoint couplings by exact assignment or entropically regularized OT within each minibatch \citep{pooladian2023msfm,tong2024otcfm}.
Large Sinkhorn constructs entropically regularized couplings on larger batches by recomputing cost blocks at each iteration, without storing the dense cost matrix \citep{zhang2026largesinkhorn}.
These methods evaluate a prescribed ground cost on endpoint pairs. A batch of size \(N\) has \(N^2\) such pairs, so each pass over them takes \(O(N^2)\) cost computations. With the squared geodesic ground cost used here on spheres and tori, they require pairwise evaluations of that cost, and each pass takes \(O(N^2D)\) time. \texttt{GeoSliM} evaluates only the endpoint costs of \(L\) permutation couplings, and constructing and scoring the \(L\) candidates takes \(O(LN(D+\log N))\) time (Appendix~\ref{complexity}).

\paragraph{Population comparators for sampling error.}\label{app:population-comparator}
Comparing sampling-error results requires aligning both the statistic computed from samples and its population target.
The SW analysis transfers one-dimensional expected-error bounds to slice averages \citep{nadjahi2020statistical}; SSW uses the same argument assuming an error bound on the circle \citep{bonet2023ssw}. Both concern averages of projected OT costs.
Here, we obtain a correspondence by circular OT and evaluate its cost on the original manifold.
Different couplings within a fiber---the set of points mapped to the same phase---can lift the same projected plan with different original-space costs, so the population lift must be specified.

\paragraph{Distinction from the SWGG population value.}

For SWGG, \citet[Corollary~3.6.2]{mahey2024thesis} states an expected-error rate of order $N^{-1/2}$ for a fixed direction. Corollary~3.6.7 concerns minimization over directions.
The population value in \citet[Section~3.6]{mahey2024thesis} minimizes original-space cost over gluings consistent with the projection. Our comparator couples the two conditional distributions independently within each pair of fibers \citep{muzellec2019subspace,tanguy2025stp}.
In the following example, Mahey's population value is $0$ and our comparator is $1/6$, so the two values indeed differ.
Consider two independent batches of $N$ uniform points on $[0,1]^2$, paired by first-coordinate rank. The identity coupling gives population cost zero among admissible gluings. In the rank matching, the second coordinates in each pair remain independent uniforms, so their expected squared difference is $1/6$. The two first coordinates at rank $i$ are independent order statistics, each with variance $i(N+1-i)/[(N+1)^2(N+2)]$. Thus the expected mean squared Euclidean cost is
\(
 \frac16+\frac{2}{N}\sum_{i=1}^{N}\frac{i(N+1-i)}{(N+1)^2(N+2)}
 =\frac16+\frac{1}{3(N+1)}\).
Its limit is the conditional-product cost $1/6$. The fixed-direction rate therefore cannot be applied to the error of this rank statistic relative to the minimum gluing cost. This calculation keeps the direction fixed throughout.

\FloatBarrier

\section{General Smooth Slice Families}\label{app:slice-expressivity-metricity}
\label{app:general-slice-expressivity-proof}

We construct one family of smooth circle-valued slices with two properties. Linear functions of an embedding, reduced modulo $2\pi$, suffice to separate Borel probability measures by their characteristic functions. Polynomial interpolation on the $2N$ distinct batch points realizes any prescribed matching on an open set of positive probability (Theorems~\ref{thm:general-slice-expressivity} and~\ref{thm:general-finite-batch-realization}). For the concrete sphere and torus families,
Appendix~\ref{app:idealized-reachability-proof} proves the realizability of all permutation couplings and
Appendix~\ref{app:auxiliary-metricity} proves population metricity.

\begin{theorem}[General measure separation]
\label{thm:general-slice-expressivity}
Let \(\mathcal M\) be a Riemannian manifold. There exists
a probability space \((\Omega_{\mathcal M},\rho_{\mathcal M})\) and smooth
maps \(s_\omega:\mathcal M\to\mathbb S^1\) such that, for all Borel
probability measures \(\mu,\nu\) on \(\mathcal M\), if
\((s_\omega)_\#\mu=(s_\omega)_\#\nu\) for
\(\rho_{\mathcal M}\)-almost every \(\omega\), then \(\mu=\nu\).
\end{theorem}

Write \(\mathfrak S_N\) for the permutation group of \(\{1,\ldots,N\}\). The next theorem states the main-text Theorem~\ref{thm:general-finite-batch-realization} using the slice family and slice parameter law from Theorem~\ref{thm:general-slice-expressivity}.
\begin{theorem}[General realizability of all permutation couplings]
\label{general-finite-batch-realization-proof}
Let \(\mathcal M\) be a Riemannian manifold. The probability space and slice
family in Theorem~\ref{thm:general-slice-expressivity} can be chosen so that,
for every batch \(B=((x_i)_{i=1}^N,(y_j)_{j=1}^N)\) whose pooled
points \(x_1,\ldots,x_N,y_1,\ldots,y_N\) are pairwise distinct, and every
\(P\in\mathfrak S_N\), the permutation coupling
\(N^{-1}\sum_i\delta_{(x_i,y_{P(i)})}\) is the unique circular OT optimizer
on a set of slice parameters with positive \(\rho_{\mathcal M}\)-probability.
\end{theorem}

For \(1\le p<\infty\), this slice family and its slice parameter law define
\[
 \mathrm{SW}_{p,\rho_{\mathcal M}}^p(\mu,\nu)
 =\int W_{p,\mathbb S^1}^p\bigl((s_\omega)_\#\mu,(s_\omega)_\#\nu\bigr) d\rho_{\mathcal M}(\omega).
\]
\begin{corollary}[Sliced-Wasserstein distance on a general manifold]\label{cor:general-sw-metric}
\(\mathrm{SW}_{p,\rho_{\mathcal M}}\) is a metric on all Borel probability measures on \(\mathcal M\). The same family also realizes every permutation coupling as stated above.
\end{corollary}
Since the circle is bounded, neither compactness of \(\mathcal M\) nor moment conditions on the measures are required. The proof below establishes this corollary after measure separation.

\paragraph{Proof of Theorem~\ref{thm:general-slice-expressivity}.}
By the Whitney embedding theorem, a \(d\)-dimensional Hausdorff
second-countable smooth manifold admits a smooth embedding
\(\Phi:\mathcal M\hookrightarrow\mathbb R^{2d+1}\)
\citep{whitney1936differentiable}. Let \(V_r\) be the finite-dimensional
space of functions \(p\circ\Phi\), where \(p\) ranges over real polynomials
on \(\mathbb R^{2d+1}\) of degree at most \(r\). Equip \(V_r\) with its
finite-dimensional topology and choose a full-support Borel probability measure
\(\rho_r\) on the function space \(V_r\). That is, \(\rho_r\) is a law for
drawing a random function \(f\in V_r\), not a law of points of \(\mathcal M\).
For example, fix a basis of \(V_r\) and draw the coefficients in that basis
from a nondegenerate Gaussian law. Equip the
countable disjoint union with its disjoint-union Borel \(\sigma\)-algebra and
define the parameter space and the slice parameter law by
\[
\Omega_{\mathcal M}=\bigsqcup_{r\ge1}\{r\}\times V_r,
\qquad
\rho_{\mathcal M}=\sum_{r\ge1}2^{-r}(\delta_r\otimes\rho_r).
\]
An element of \(\Omega_{\mathcal M}\) is a pair \((r,f)\) of a degree bound
\(r\ge1\) and a function \(f\in V_r\). The set \(\{r\}\) consists of the single
integer \(r\); it records the space \(V_r\) from which \(f\) is drawn, because
\(V_r\subset V_{r+1}\) and the same function therefore belongs to several of
these spaces. The measure \(\delta_r\) is the point mass (Dirac measure) at
\(r\), and \(\delta_r\otimes\rho_r\) is the copy of \(\rho_r\) on
\(\{r\}\times V_r\). Since \(\sum_{r\ge1}2^{-r}=1\), \(\rho_{\mathcal M}\) is a
probability measure, and sampling from it takes two steps: draw \(r\) with
probability \(2^{-r}\), then draw \(f\) from \(\rho_r\).
For \((r,f)\in\Omega_{\mathcal M}\), set
\(s_{(r,f)}(x)=e^{\mathrm i f(x)}\). Each slice is smooth and circle-valued.

\paragraph{Measure separation.}
For fixed Borel probability measures \(\mu,\nu\) and \(r\ge1\), the subset of
\(V_r\) on which \((e^{\mathrm i f})_\#\mu=(e^{\mathrm i f})_\#\nu\) is
closed: convergence in \(V_r\) gives pointwise convergence of the slices,
and dominated convergence gives weak convergence of both pushforwards.
Suppose now that the equality holds for \(\rho_{\mathcal M}\)-almost every
\((r,f)\). Because every mixture weight \(2^{-r}\) is positive, the closed
set has full \(\rho_r\)-measure for every \(r\). Full support therefore forces
the closed set to equal \(V_r\), so the pushforwards agree for every
\(f\in\bigcup_r V_r\).

For every \(a\in\mathbb R^{2d+1}\), the function
\(x\mapsto\langle a,\Phi(x)\rangle\) lies in \(V_1\). Equality of the first
Fourier moments of the corresponding circle pushforwards gives
\[
\int e^{\mathrm i\langle a,\Phi(x)\rangle} d\mu(x)
=
\int e^{\mathrm i\langle a,\Phi(x)\rangle} d\nu(x)
\qquad\text{for every }a\in\mathbb R^{2d+1}.
\]
These are the characteristic functions of \(\Phi_\#\mu\) and
\(\Phi_\#\nu\), so uniqueness gives
\(\Phi_\#\mu=\Phi_\#\nu\) \citep{bogachev2007measure}. A Hausdorff
second-countable smooth manifold is Polish; the Lusin--Souslin theorem
therefore makes the continuous injection \(\Phi\) a Borel isomorphism onto
its image \citep{kechris1995classical}. Equality of the pushforwards then
implies \(\mu=\nu\).

This proves Theorem~\ref{thm:general-slice-expressivity}.

\paragraph{Proof of Corollary~\ref{cor:general-sw-metric}.}
Each slice is continuous in $(r,f,x)$, so the integrand is measurable; it is bounded by $\pi^p$, hence finite for all Borel probability measures. Nonnegativity, symmetry, and the triangle inequality follow from circular $W_p$ and Minkowski's inequality. If $\mathrm{SW}_{p,\rho_{\mathcal M}}(\mu,\nu)=0$, circular $W_p$ vanishes for almost every slice, so the pushforwards agree and the theorem gives $\mu=\nu$. This is a consequence of the established principle that a measure-separating slice transform induces a metric \citep[cf.][]{kolouri2019generalized}.
Realization of permutation couplings by the same family is Theorem~\ref{general-finite-batch-realization-proof}, proved next.

\paragraph{Proof of Theorems~\ref{thm:general-finite-batch-realization} and~\ref{general-finite-batch-realization-proof}.}
Let \(m\ge2\) be the number of points to interpolate (it is applied below to
the \(2N\) points of the two batches), let \(z_1,\ldots,z_m\) be distinct
points of \(\mathcal M\), and write \(u_i=\Phi(z_i)\in\mathbb R^{2d+1}\) for
their coordinates after the embedding. Injectivity of \(\Phi\) makes the \(u_i\)
distinct, so the polynomials
\[
L_i(u)=\prod_{j\ne i}
\frac{\langle u-u_j,u_i-u_j\rangle}{\|u_i-u_j\|_2^2}
\]
are well defined and satisfy \(L_i(u_k)=\mathbf1\{i=k\}\). Consequently,
arbitrary real values \(a_1,\ldots,a_m\) are interpolated by
\(f=\sum_i a_i(L_i\circ\Phi)\in V_{m-1}\).

For \(N=1\), there is only one feasible coupling, so it is the
unique circular OT minimizer for every slice and the set of slices realizing
it has probability one. Let \(N\ge2\), and apply the interpolation to the \(2N\)
pairwise-distinct batch points. Fix any one-to-one coupling and
relabel the target points so that \(x_i\) is paired with \(y_i\).
Choose distinct phases \(\alpha_1,\ldots,\alpha_N\in[0,2\pi)\) and set
\(f(x_i)=f(y_i)=\alpha_i\) for \(i=1,\ldots,N\). The resulting
\(f\in V_{2N-1}\) maps each matched pair to the same circle value.
Every unmatched source--target pair has positive
circular cost because these values are distinct. Hence any zero-cost feasible
coupling is supported on the matched pairs, and the marginal constraints
force it to be the chosen coupling.

For each competing one-to-one coupling, the difference between its cost and
that of the chosen coupling is continuous in \(f\) and positive at the
constructed \(f\). Since there are finitely many competitors, these
inequalities remain strict on a nonempty open neighborhood in \(V_{2N-1}\).
By the Birkhoff--von Neumann theorem, the chosen coupling remains the
unique minimizer over all feasible couplings throughout this
neighborhood. Full support of \(\rho_{2N-1}\) and the mixture weight
\(2^{-(2N-1)}\) give the neighborhood positive
\(\rho_{\mathcal M}\)-probability. This proves
Theorems~\ref{thm:general-finite-batch-realization} and~\ref{general-finite-batch-realization-proof}.

\paragraph{A compact dense-subspace criterion.}
The preceding construction has geometry-adapted specializations on compact
manifolds. Let \(V_1\subset V_2\subset\cdots\subset
C(\mathcal M;\mathbb R)\) be finite-dimensional spaces with uniformly
dense union. Choose weights \(w_k>0\) summing to one and a full-support Borel
probability measure \(\gamma_k\) on each \(V_k\). Use the circle-valued
slices \(s_{(k,f)}=e^{\mathrm i f}\) with slice parameter law
\(\sum_k w_k(\delta_k\otimes\gamma_k)\). These slices satisfy both
conclusions proved above.

For measure separation, closedness and full support extend
almost-everywhere equality of the circle pushforwards to every
\(f\in\bigcup_kV_k\). Since \(tf\in V_k\) for every \(t\in\mathbb R\),
comparison of the first Fourier moments of \(e^{\mathrm i tf}\) identifies
the real pushforwards; uniform density then identifies the measures.

For finite-batch realizability, take any distinct
\(z_1,\ldots,z_m\). The image of
\(f\mapsto(f(z_1),\ldots,f(z_m))\) on \(C(\mathcal M;\mathbb R)\) is all of
\(\mathbb R^m\), because continuous functions can interpolate arbitrary
values on a finite set of distinct points. Uniform density therefore makes
the image of \(\bigcup_kV_k\) a dense linear subspace of \(\mathbb R^m\),
hence all of \(\mathbb R^m\). The required preimages lie in a common finite
level, so the finite-interpolation and positive-probability argument above
applies unchanged.

\paragraph{Closed Riemannian manifolds.}
Let \((\mathcal M,g)\) be closed, and let
\(E_\lambda=\ker(-\Delta_g-\lambda I)\) be the real Laplace--Beltrami eigenspace for eigenvalue $\lambda$. For spectral cutoffs
\(\Lambda_k\uparrow\infty\), define the nested spectral subspaces
\[
V_k=\bigoplus_{\lambda\le\Lambda_k}E_\lambda,
\]
including every repeated-eigenvalue block in full. Each \(V_k\) is finite
dimensional and consists of smooth functions, and standard elliptic spectral
theory makes \(\bigcup_kV_k\) uniformly dense in
\(C(\mathcal M;\mathbb R)\). Thus the compact dense-subspace criterion
gives measure separation and realizability of all permutation couplings.
The full-support law \(\gamma_k\) on each \(V_k\) can be taken, for example,
to be the following Gaussian law. In each eigenspace \(E_\lambda\), choose a
basis \(\{\varphi_{\lambda,j}\}_j\) that is orthonormal for the \(L^2\) inner
product of the Riemannian volume measure, take independent coefficients
\(\xi_{\lambda,j}\sim\mathcal N(0,c_{k,\lambda})\) with \(c_{k,\lambda}>0\),
and set
\[
f=\sum_{\lambda\le\Lambda_k}\sum_j\xi_{\lambda,j}\varphi_{\lambda,j}.
\]
The law of \(f\) is a centered Gaussian on \(V_k\) with covariance operator
\(\bigoplus_{\lambda\le\Lambda_k}c_{k,\lambda}I_{E_\lambda}\). Here the
covariance operator is the linear operator \(\Sigma\) on \(V_k\) with
\(\mathbb E[\langle f,g\rangle\langle f,h\rangle]=\langle\Sigma g,h\rangle\)
for \(g,h\in V_k\), where the inner product is the \(L^2\) inner product above.
Because every \(c_{k,\lambda}\) is positive, the coefficient vector
\((\xi_{\lambda,j})\) has a density that is positive on the whole coordinate
space, so every nonempty open subset of \(V_k\) has positive probability; that
is, the law has full support. The law is also invariant under the pullback
\(f\mapsto f\circ\phi\) by every isometry \(\phi\).
Laplace--Beltrami eigenfunctions have also been used as intrinsic real-valued
slices on manifolds \citep{rustamov2023intrinsic}.
Compared with the construction in the proof of
Theorem~\ref{thm:general-slice-expressivity}, the spectral subspaces \(V_k\)
replace the embedding \(\Phi\) and the polynomial spaces \(V_r\), the weights
\(w_k\) replace \(2^{-r}\), and the Gaussian law \(\gamma_k\) above replaces
the full-support measure \(\rho_r\). A slice is obtained as follows. First draw
the level \(k\) with probability \(w_k\). Next multiply the eigenfunctions with
eigenvalues at most \(\Lambda_k\) by independent Gaussian coefficients and sum
them to form the real-valued function \(f\) in the display above. Finally
exponentiate to obtain the circle-valued slice
\(s_{(k,f)}(x)=e^{\mathrm i f(x)}\). The eigenfunctions are real-valued, so
this exponentiation supplies the circle-valued family needed by circular OT.

\paragraph{Compact homogeneous spaces.}
Let \(\mathcal M=G/H\), where \(G\) is a compact Lie group and \(H\) is a
closed subgroup. For an irreducible unitary representation
\(\tau:G\to U(\mathcal H_\tau)\), let
\(\mathcal H_\tau^H=\{v:\tau(h)v=v\ \text{ for all }h\in H\}\),
and define the real coefficient block
\[
\mathcal A_\tau=\operatorname{span}_{\mathbb R}
\left\{
\operatorname{Re}\langle u,\tau(g)v\rangle,
\operatorname{Im}\langle u,\tau(g)v\rangle:
u\in\mathcal H_\tau,\ v\in\mathcal H_\tau^H
\right\}\subset C^\infty(G/H;\mathbb R).
\]
The \(H\)-fixed right vector makes each coefficient independent of the
representative of \(gH\). Enumerate the irreducible representations with
\(\mathcal H_\tau^H\ne\{0\}\) and let \(V_k\) be cumulative finite sums
of their complete coefficient blocks. Uniform density of \(\bigcup_kV_k\) in
\(C(G/H;\mathbb R)\) follows from the Peter--Weyl theorem
\citep{folland1995course}. By this theorem, finite linear combinations of the
matrix coefficients \(g\mapsto\langle u,\tau(g)v\rangle\) of irreducible
unitary representations approximate every continuous function on \(G\)
uniformly. Regard a real-valued continuous function \(F\) on \(G/H\) as the
function \(g\mapsto F(gH)\) on \(G\), approximate it uniformly by such a
linear combination \(\psi\), and take the right average
\(\psi^H(g)=\int_H \psi(gh) dh\), where \(dh\) is the
normalized Haar probability measure on \(H\). Because \(F(gH)\) is unchanged
when \(g\) is multiplied on the right by an element of \(H\), right averaging
does not increase the approximation error. Right averaging replaces the vector
\(v\) in each matrix coefficient by
\(\int_H\tau(h)v dh\in\mathcal H_\tau^H\), so the real part of
\(\psi^H\) lies in \(\bigcup_kV_k\); since \(F\) is real-valued, this real part
approximates \(F\) with the same accuracy. Hence, as for closed Riemannian
manifolds, the compact dense-subspace criterion applies: a nested sequence of
finite-dimensional spaces \(V_k\) with uniformly dense union, equipped with
positive weights \(w_k\) summing to one and full-support laws \(\gamma_k\), again gives
measure separation and finite-batch interpolation for the slices
\(s_{(k,f)}=e^{\mathrm i f}\). Each \(V_k\) is \(G\)-invariant;
an invariant inner product and its isotropic Gaussian therefore give a
full-support slice parameter law compatible with the homogeneous-space symmetry.
For example, on the sphere
\(\mathbb S^{D-1}=\mathrm{SO}(D)/\mathrm{SO}(D-1)\) with \(D\ge3\), the
irreducible representations with \(\mathcal H_\tau^H\ne\{0\}\) are the spaces
of spherical harmonics of degree \(\ell=0,1,2,\ldots\), and the coefficient
block \(\mathcal A_\tau\) is the space \(\mathcal Y_\ell\) of real spherical
harmonics of degree \(\ell\). Enumerate them by degree, take
\(V_k=\bigoplus_{\ell\le k}\mathcal Y_\ell\), and let \(\{Y_{\ell,j}\}_j\) be a
basis of \(\mathcal Y_\ell\) that is orthonormal for the \(L^2\) inner product
of the normalized rotation-invariant measure. With independent standard
Gaussian coefficients \(\xi_{\ell,j}\sim\mathcal N(0,1)\), set
\[
f=\sum_{\ell\le k}\sum_j\xi_{\ell,j}Y_{\ell,j},
\qquad
s_{(k,f)}(x)=e^{\mathrm i f(x)}.
\]
Then the law of \(f\) has full support on \(V_k\), and \(f\circ R\) has the
same law as \(f\) for every rotation \(R\in\mathrm{SO}(D)\). For \(k=1\),
\(f(x)=\xi_0+\sqrt D \langle\boldsymbol\xi,x\rangle\) with independent
\(\xi_0\sim\mathcal N(0,1)\) and \(\boldsymbol\xi\sim\mathcal N(0,I_D)\).

These two specializations establish qualitative existence. They do not provide
a uniform bound on the required cutoff or on the probability of sampling a
slice that realizes a prescribed coupling.

\section{Realizability of Permutation Couplings on Spheres and Tori}
\label{app:idealized-reachability-proof}

Recall that \(\mathfrak S_N\) is the permutation group of \(\{1,\ldots,N\}\).
Fix a batch \(B\). For any \(\widehat\pi_B\in\Pi_B\), its squared geodesic endpoint cost is \(C(\widehat\pi_B)\), and the minimum over \(\Pi_B\) is \(C^\star(B)\).
Circular OT here uses squared circular ground cost with \(p=2\).
For \(N=1\), there is only one feasible coupling, and it is the
unique circular OT optimizer for every slice. Thus the realizability and
empirical-OT conclusions hold trivially. We henceforth assume \(N\ge2\).

For the sphere arguments, let
\(V_{D,2}=\{U\in\mathbb R^{D\times2}:U^\top U=I_2\}\). For \(U\in V_{D,2}\),
the completed great-circle slice is
\(s_U(x)=U^\top x/\|U^\top x\|_2\) when \(U^\top x\ne0\), and
\(s_U(x)=z_0\in\mathbb S^1\) otherwise, for a fixed \(z_0\).
Set \(\rho_{\mathcal M}=\sigma\), where \(\sigma\) is the rotation-invariant
slice parameter law on \(V_{D,2}\); thus
\(\operatorname{supp}(\sigma)=V_{D,2}\) in the usual Stiefel-manifold topology.

For the torus, use the direction set \(\mathcal P_D\) defined in
Example~\ref{eg:torus}, and let \(\rho\) be a slice parameter law on this discrete set.
For the realizability statement in Theorem~\ref{thm:idealized-reachability}
and its empirical-OT consequence, assume \(\operatorname{supp}(\rho)=\mathcal P_D\).
Equivalently, \(\rho(\mathbf m)>0\) for every \(\mathbf m\in\mathcal P_D\).
Appendices~\ref{app2:rate}--\ref{app:energy-metricity-limit} specify support conditions in each statement; this full-support assumption is not imposed throughout those appendices.
This section proves Theorem~\ref{thm:idealized-reachability}. The sphere proof constructs a
frame orthogonal to the chosen pair differences. The torus proof instead uses
Kronecker's approximation theorem to reach a stable configuration of matched phases.

In both cases, a permutation \(P\) encodes the chosen one-to-one coupling,
whereas each circular OT problem ranges over all feasible couplings.
Because transport cost is linear, the Birkhoff--von Neumann theorem reduces
uniqueness over the full coupling polytope to strict optimality among its
permutation vertices. Every feasible coupling is a convex combination of
these vertices, so any mixture with positive weight on a competing vertex is
strictly more costly.

\subsection{Sphere case}

For each \(P\in\mathfrak S_N\), define the matching subspace and projected
vectors by
\[
E_P=\operatorname{span}\{x_i-y_{P(i)}:1\le i\le N\}^{\perp},
\qquad
w_i=\operatorname{proj}_{E_P}x_i
=\operatorname{proj}_{E_P}y_{P(i)}.
\]
We call \((w_i)_{i=1}^N\) the projected source--target matching configuration
associated with \(P\), and call it \emph{nondegenerate} if the \(w_i\) are
nonzero and pairwise linearly independent; that is, if
\[
w_i\neq 0\quad(1\le i\le N),
\qquad
w_i\neq c w_j\quad(1\le i<j\le N,\ c\in\mathbb R).
\]
Part~(1) of Theorem~\ref{thm:idealized-reachability} assumes \(D\ge N+2\) and that this configuration is nondegenerate for every \(P\in\mathfrak S_N\).

\begin{proof}[Proof of the sphere part of
Theorem~\ref{thm:idealized-reachability}]
Fix any one-to-one coupling and encode its matched pairs by
\(P\in\mathfrak S_N\). Let \(A_P\in\mathbb R^{N\times D}\) have \(i\)-th row
\((x_i-y_{P(i)})^\top\). Since \(D\ge N+2\),
\[
E_P=\ker A_P,
\qquad
\dim E_P=D-\operatorname{rank}(A_P)\ge D-N\ge2.
\]
The theorem's assumption also makes this configuration nondegenerate.

\paragraph{Matching subspace and a nondegenerate frame.}
The ordered orthonormal two-frames contained in \(E_P\) form
\[
V_{E_P,2}=\{U\in\mathbb R^{D\times2}:U^\top U=I_2,\
\operatorname{range}(U)\subseteq E_P\},
\]
which is nonempty. For every \(U\in V_{E_P,2}\), orthogonal projection and
the definition of \(E_P\) give
\(U^\top x_i=U^\top w_i=U^\top y_{P(i)}\).

Choose a unit vector \(u_1\in E_P\) that is not orthogonal to any \(w_i\).
This is possible for the following reason. Since \(w_i\) is a nonzero vector of
\(E_P\), the set \(w_i^\perp\cap E_P=\{u\in E_P:\langle u,w_i\rangle=0\}\) of
vectors of \(E_P\) orthogonal to \(w_i\) is a linear subspace of dimension
\(\dim E_P-1\). We call such a linear subspace, which is not the whole space
and has dimension one less, a proper hyperplane. A proper hyperplane has zero
volume (Lebesgue measure) in \(E_P\), so a finite union of them cannot
cover \(E_P\). For each \(i<j\), the vector
\(\langle u_1,w_i\rangle w_j-\langle u_1,w_j\rangle w_i\) is nonzero:
otherwise \(w_i\) and \(w_j\) would be proportional. It lies in
\(E_P\cap u_1^\perp\), whose dimension is at least one, and there are only
finitely many such vectors.
Choose a unit \(u_2\in E_P\cap u_1^\perp\) that is not orthogonal to any of
them; this is again possible because finitely many proper hyperplanes cannot
cover \(E_P\cap u_1^\perp\). When \(\dim E_P=2\), this space is
one-dimensional and each forbidden hyperplane is \(\{0\}\), so the same
argument applies. Set \(U_0=[u_1\ u_2]\). Then every
\(U_0^\top w_i\) is nonzero and
\[
\det[ U_0^\top w_i\ \ U_0^\top w_j ]
=\left\langle u_2,
\langle u_1,w_i\rangle w_j-\langle u_1,w_j\rangle w_i
\right\rangle\ne0
\qquad(i<j).
\]
Thus the normalized source projections are pairwise distinct, while each
matched source--target pair has the same slice value.

\paragraph{Open-set uniqueness.}
The chosen coupling has zero circular cost at \(U_0\). If \(Q\ne P\),
choose \(i\) with \(Q(i)\ne P(i)\). The target \(y_{Q(i)}\) shares its slice
value with \(x_{P^{-1}(Q(i))}\), which differs from the slice value of
\(x_i\); hence every competing permutation has positive cost. In a
neighborhood of \(U_0\) in the full Stiefel manifold, all batch projections
remain nonzero and every permutation cost is continuous. The finitely many
strict inequalities therefore persist on a nonempty open neighborhood. By
the Birkhoff--von Neumann consequence stated above, the chosen coupling
encoded by \(P\) is the unique minimizer over all feasible couplings in
the circular OT problem throughout this neighborhood.

The rotation-invariant slice parameter law on frames assigns positive probability to every
nonempty open subset of the Stiefel manifold. Hence the coupling encoded by
\(P\) is realizable. Since \(P\) was arbitrary, every permutation coupling is
realizable, proving the sphere part.
\end{proof}

The same matching configuration also yields a real-valued linear slice for the prescribed $P$. Since the $w_i$ are distinct, choose a unit $u\in E_P$ outside the finitely many hyperplanes $(w_i-w_j)^\perp\cap E_P$, $i<j$. Then $u^\top x_i=u^\top y_{P(i)}$ and these values are distinct across pairs, so rank matching along $u$ uniquely realizes $P$. Thus $D\ge N+2$ suffices here when only the matching is prescribed. Prescribing both within-batch rank orders, as in \citet[Proposition~11]{tanguy2025stp}, imposes an additional requirement.

\begin{proposition}[A sufficient distributional condition for nondegeneracy]
\label{prop:sphere-projection-nondegeneracy}
Let \(D\ge N+2\), let \(\sigma_{D-1}\) denote the normalized Riemannian
surface measure on \(\mathbb S^{D-1}\), and let \(\mathbb P_B\) denote the
joint law of \((x_1,\ldots,x_N,y_1,\ldots,y_N)\). If \(\mathbb P_B\) is
absolutely continuous with respect to the product measure
\(\sigma_{D-1}^{\otimes 2N}\), that is,
\[
\mathbb P_B\ll\sigma_{D-1}^{\otimes 2N},
\]
then, \(\mathbb P_B\)-almost surely, the projected source--target matching
configuration is nondegenerate for every \(P\in\mathfrak S_N\).
\end{proposition}

Here \(\sigma_{D-1}^{\otimes 2N}\) is the \(2N\)-fold product of
\(\sigma_{D-1}\), the law of \(2N\) points drawn independently from the uniform
distribution on the sphere. The symbol \(\ll\) denotes absolute continuity:
every set of \(\sigma_{D-1}^{\otimes 2N}\)-measure zero has
\(\mathbb P_B\)-probability zero. Equivalently, \(\mathbb P_B\) has a density
with respect to \(\sigma_{D-1}^{\otimes 2N}\).
No independence among the batch points is required in
Proposition~\ref{prop:sphere-projection-nondegeneracy}; absolute continuity is
used only to ensure that the degenerate configurations below have probability
zero.

\begin{proof}
Fix \(P\in\mathfrak S_N\), and let \(A_P\in\mathbb R^{N\times D}\) have
\(i\)-th row \((x_i-y_{P(i)})^\top\).
Set \(H_P=A_PA_P^\top\) and define the polynomial matrix
\[
\widetilde Q_P
=\det(H_P)I_D-A_P^\top\operatorname{adj}(H_P)A_P,
\]
which equals \(\det(H_P)\) times the orthogonal projector onto \(E_P\)
whenever \(H_P\) is invertible. It suffices to exclude the following
algebraic superset of the bad event: rank-deficient batches and, on the
full-row-rank set, zero or pairwise-dependent projected vectors. These cases
are covered, respectively, by
\[
\det(H_P)=0,
\qquad
\|\widetilde Q_Px_i\|_2^2=0,
\qquad
\|\widetilde Q_Px_i\|_2^2\|\widetilde Q_Px_j\|_2^2
-\langle\widetilde Q_Px_i,\widetilde Q_Px_j\rangle^2=0
\quad(i<j).
\]

These polynomial restrictions are nontrivial. Indeed, choose pairwise
linearly independent unit vectors
\(z_1,\ldots,z_N\in\operatorname{span}\{e_{N+1},e_{N+2}\}\), fix
\(c\in(0,1)\), set \(s=\sqrt{1-c^2}\), and take
\[
x_i=ce_i+sz_i,
\qquad
y_{P(i)}=-ce_i+sz_i.
\]
Then the batch lies on \(\mathbb S^{D-1}\) and
\[
x_i-y_{P(i)}=2ce_i,
\qquad
E_P=\operatorname{span}\{e_{N+1},\ldots,e_D\},
\qquad
\operatorname{proj}_{E_P}x_i=sz_i,
\]
so all required conditions hold. Because \(D\ge N+2\ge4\), the product of
sphere factors is a connected real-analytic manifold. The zero set of each
nontrivial real-analytic function above has
\(\sigma_{D-1}^{\otimes 2N}\)-measure zero. Taking the finite union over
\(i,j\) and \(P\in\mathfrak S_N\), and using
\(\mathbb P_B\ll\sigma_{D-1}^{\otimes 2N}\), shows that the deterministic
nondegeneracy conditions hold simultaneously for every \(P\),
\(\mathbb P_B\)-almost surely.
\end{proof}

\subsection{Torus case and the empirical-OT consequence}

For each torus point, we use coordinate representatives in \([0,2\pi)\); in
particular, \(x_{ir},y_{ir}\in[0,2\pi)\). Part~(2) of Theorem~\ref{thm:idealized-reachability} assumes \(D\ge2\), linear independence over the rationals of \(2\pi,x_{1r},\ldots,x_{Nr},y_{1r},\ldots,y_{Nr}\) for some coordinate \(r\), and that \(\rho\) assigns positive probability to every element of \(\mathcal P_D\). This rational-independence condition is unchanged if a representative is
shifted by an integer multiple of \(2\pi\).

\begin{proof}[Proof of the torus part of
Theorem~\ref{thm:idealized-reachability}]
Identify the output circle with \(\mathbb R/\mathbb Z\) by dividing angles by
\(2\pi\); this rescales all circular costs by the same positive constant. On
this representation, write
\(d_{\mathbb R/\mathbb Z}(a,b):=\min_{k\in\mathbb Z}|a-b+k|\).

\paragraph{Stable matched phases.}
Fix any one-to-one coupling \(P\in\mathfrak S_N\) and pairwise distinct
phases \(\tau_1,\ldots,\tau_N\in\mathbb R/\mathbb Z\). In source--target
order, set
\[
z_P=(\tau_1,\ldots,\tau_N,
\tau_{P^{-1}(1)},\ldots,\tau_{P^{-1}(N)})
\in(\mathbb R/\mathbb Z)^{2N}.
\]
For \(z=(a,b)\in(\mathbb R/\mathbb Z)^N\times
(\mathbb R/\mathbb Z)^N\), let
\[
F_Q(z)=\frac1N\sum_{i=1}^N
d_{\mathbb R/\mathbb Z}(a_i,b_{Q(i)})^2,
\qquad Q\in\mathfrak S_N.
\]
At \(z_P\), \(F_P(z_P)=0\), while \(F_Q(z_P)>0\) for every \(Q\ne P\): an
index with \(Q(i)\ne P(i)\) couples two distinct matched phases.
Continuity and finiteness therefore give a nonempty open neighborhood
\(\mathcal O_P\) of \(z_P\) on which
\[
F_P(z)<F_Q(z)
\qquad(z\in\mathcal O_P,\ Q\ne P).
\]
The Birkhoff--von Neumann consequence stated above makes the chosen
coupling encoded by \(P\) the unique minimizer over all feasible couplings
in the circular OT problem throughout \(\mathcal O_P\).

\paragraph{A primitive direction reaching the stable region.}
Use the representatives specified above. Choose \(t\ne r\), which is possible
because \(D\ge2\). Write
\[
\begin{aligned}
\alpha=\frac{1}{2\pi}
(x_{1r},\ldots,x_{Nr},y_{1r},\ldots,y_{Nr})\in\mathbb R^{2N},&&
\beta=\frac{1}{2\pi}
(x_{1t},\ldots,x_{Nt},y_{1t},\ldots,y_{Nt})\in\mathbb R^{2N}.
\end{aligned}
\]
For \(q\in\mathbb Z\), the primitive vector
\(\mathbf m_q=qe_r+e_t\) produces the joint phase vector
\(q\alpha+\beta\pmod1\). The theorem's condition is
equivalent to \(h\cdot\alpha\notin\mathbb Z\) for every nonzero
\(h\in\mathbb Z^{2N}\). Kronecker's approximation theorem makes
\(\{q\alpha+\beta\pmod1:q\in\mathbb Z\}\) dense in
\((\mathbb R/\mathbb Z)^{2N}\), so some \(q\) sends the joint phase vector
into \(\mathcal O_P\). The \(t\)-th coefficient of \(\mathbf m_q\) is one,
so its coordinates are jointly coprime. Let \(\widetilde{\mathbf m}_q\) be the
unique member of \(\{\mathbf m_q,-\mathbf m_q\}\) that belongs to
\(\mathcal P_D\). Both orientations preserve every circle-distance cost.
Full support gives \(\rho(\widetilde{\mathbf m}_q)>0\).
Consequently, the chosen coupling is the
unique minimizer of the circular OT problem. Since \(P\) was arbitrary, every
one-to-one coupling is realizable by the torus slice family.
\end{proof}

\paragraph{Empirical-OT consequence.}
The Birkhoff--von Neumann argument above shows that the exact empirical OT
optimum is attained by at least one one-to-one coupling. Since every
one-to-one coupling is realizable, slices in the support of the slice parameter law can generate an exact empirical-OT optimizer. This proves the
empirical-OT consequence of Theorem~\ref{thm:idealized-reachability}.

Under the respective batch conditions of the theorem, the rotation-invariant
slice parameter law on the sphere has full support and assigns positive probability to the open frame
set realizing the coupling, while every full-support slice parameter law on the discrete
direction set \(\mathcal P_D\) assigns positive mass to a direction
realizing it.

Every slice-induced coupling is feasible, so its cost is at least
\(C^\star(B)\). Equality holds with positive probability under the slice parameter law.
Equivalently, the full-support slice parameter law described above and exact Circular
OT solver satisfy
\(
\operatorname*{ess\,inf}_{\omega\sim\rho_{\mathcal M}}
C(\widehat\pi_{B,\omega})=C^\star(B).
\)

\paragraph{Relation to the experimental settings.}
The learned-flow experiments and endpoint cost comparisons on the sphere for which we report results (Section~\ref{experiment} and Appendix~\ref{app:additional-experimental-results}) use \(D=1024\) and \(N\ge1024\). These settings do not satisfy \(D\ge N+2\), so we do not claim the conclusion of part~(1) of Theorem~\ref{thm:idealized-reachability} for the experimental settings. For torus data the rational-independence assumption concerns angles before rounding. Finite binary floating-point angles are rational, so two or more recorded angles in a coordinate are linearly dependent over $\mathbb Q$. Individual matchings may still be realized for the stored arrays, but the theorem gives no guarantee for them. Even for ideal batches satisfying the assumptions, the probability of drawing an optimal matching can depend on the batch and on $N$ (Appendix~\ref{subsec:normalized-finite-batch-excess}).

\section{Population Metricity of the Sphere and Torus Families}
\label{app:auxiliary-metricity}

This section proves Theorem~\ref{thm:concrete-population-metricity} for every Wasserstein exponent \(1\le p<\infty\).
Let \(W_{p,\mathbb S^1}\) be the \(p\)-Wasserstein distance induced by the circular distance in Section~\ref{introduction}.
Using the slice maps and slice parameter laws \(\sigma\) and \(\rho\) of Section~\ref{subsec:population-metricity}, define
\[
\mathrm{SSW}_{p}^p(\mu,\nu)
=\int_{V_{D,2}}W_{p,\mathbb S^1}^p
 \bigl((s_U)_\#\mu,(s_U)_\#\nu\bigr) d\sigma(U),\quad
\mathrm{TSW}_{p,\rho}^p(\mu,\nu)
=\sum_{\mathbf m\in\mathcal P_D}\rho(\mathbf m)
 W_{p,\mathbb S^1}^p
 \bigl((s_{\mathbf m})_\#\mu,(s_{\mathbf m})_\#\nu\bigr).
\]
For every \(1\le p<\infty\), \(\mathrm{SSW}_p\) is a metric on the Borel probability measures on \(\mathbb S^{D-1}\) when \(D\ge3\).
For \(D\ge1\), \(\mathrm{TSW}_{p,\rho}\) is a metric on the Borel probability measures on \(\mathbb T^D\) if and only if \(\operatorname{supp}(\rho)=\mathcal P_D\).
Here, separation of two distinct measures requires their projected laws to differ on a set of directions of positive probability. Finite-batch realizability in Appendix~\ref{app:idealized-reachability-proof} asks which directions induce a prescribed matching. The case \(p=2\) gives the main-text theorem. Nonnegativity, symmetry, and the triangle inequality follow from circular Wasserstein distance and Minkowski's inequality; it remains to establish nondegeneracy.

For the sphere, a null-fiber argument connects the completed great-circle
slices to the injective mean lifted projection of
\citet{goodey2011spherical}. For the torus, a slice parameter law with full support on \(\mathcal P_D\) detects every integer Fourier frequency, while a
missing slice direction \(\mathbf m\in\mathcal P_D\) yields an explicit pair of
measures that the remaining slices cannot distinguish. Appendix~\ref{app:tsw-statistical-errors} bounds the error of estimating TSW from samples and finitely many slices.

\subsection{Sphere metricity}

The great-circle construction of \citet{bonet2023ssw} gives the spherical
sliced-Wasserstein pseudometric on their absolutely continuous measure class.
We first verify that the completed slice in
Section~\ref{prelim-spherical-sliced-ot} is well defined for arbitrary Borel
probability measures, and then use the spherical projection and lifting theory
of \citet{goodey2011spherical} to prove nondegeneracy. Recall that \(\sigma\) is
the rotation-invariant slice parameter law on \(V_{D,2}\), and write
\(Z_U=\{x\in\mathbb S^{D-1}:U^\top x=0\}\).

\begin{lemma}[Null zero-projection fibers]\label{lem:sphere-zero-sets}
Let \(D\ge3\). For every finite signed Borel measure \(\tau\) on
\(\mathbb S^{D-1}\), \(|\tau|(Z_U)=0\) for \(\sigma\)-almost every
\(U\in V_{D,2}\).
\end{lemma}

\begin{proof}
For fixed \(x\in\mathbb S^{D-1}\), the frames satisfying \(U^\top x=0\)
form \(V_2(x^\perp)\cong V_{D-1,2}\), a codimension-two submanifold of
\(V_{D,2}\). Since \(\sigma\) is the normalized invariant Riemannian volume on
\(V_{D,2}\), this codimension-two submanifold has zero \(\sigma\)-measure.
The incidence set
\(\{(U,x):U^\top x=0\}\) is closed, so \(U\mapsto|\tau|(Z_U)\) is Borel
measurable. Tonelli's theorem gives
\[
 \int_{V_{D,2}}|\tau|(Z_U) d\sigma(U)
 =\int_{\mathbb S^{D-1}}
   \sigma \left(\{U:U^\top x=0\}\right)d|\tau|(x)=0.
\]
The nonnegative integrand therefore vanishes for \(\sigma\)-almost every
frame.
\end{proof}

The completed sphere slice is
\[
s_U(x)=
\begin{cases}
U^\top x/\|U^\top x\|_2, & x\notin Z_U,\\
z_0, & x\in Z_U,
\end{cases}
\]
where \(z_0\in\mathbb S^1\) is fixed. The map \((U,x)\mapsto s_U(x)\) is
Borel. By Lemma~\ref{lem:sphere-zero-sets}, for every finite input measure the
choice on \(Z_U\) affects only a \(\sigma\)-null set of frames. Thus the
integrated cost is independent of \(z_0\) and agrees with the original
great-circle construction wherever that construction is defined.

\begin{proof}[Proof of Theorem~\ref{thm:concrete-population-metricity},
part~(1) and its general-order extension]
Because the completed slice is jointly Borel, for every Borel probability
measure \(\alpha\), \(U\mapsto(s_U)_\#\alpha\) is Borel for the weak topology
on probability measures on the compact circle; this follows by testing against
a countable
determining family in \(C(\mathbb S^1)\). Continuity of
\(W_{p,\mathbb S^1}\) on that space makes the integrand defining
\(\mathrm{SSW}_p\) Borel. Nonnegativity, symmetry, and vanishing on the
diagonal follow slice by slice. The circle triangle inequality followed by
Minkowski's inequality gives, for arbitrary Borel probability measures
\(\mu,\nu,\xi\) on \(\mathbb S^{D-1}\),
\[
 \mathrm{SSW}_p(\mu,\xi)
 \le \mathrm{SSW}_p(\mu,\nu)+\mathrm{SSW}_p(\nu,\xi).
\]
Hence \(\mathrm{SSW}_p\) is a pseudometric on all Borel probability measures.

It remains to prove nondegeneracy. Suppose
\(\mathrm{SSW}_p(\mu,\nu)=0\) and set \(\tau=\mu-\nu\). The nonnegative
integrand vanishes for \(\sigma\)-almost every \(U\), and
Lemma~\ref{lem:sphere-zero-sets} applied to \(\mu+\nu\) gives, on the same
full-measure set,
\((s_U)_\#\mu=(s_U)_\#\nu\) and
\(\mu(Z_U)=\nu(Z_U)=0\).

Let \(E=\operatorname{im}(U)\). In the notation of
\citet[Definition~4.1]{goodey2011spherical}, the unweighted spherical
projection \(\pi_{E,0}\tau\) pushes \(\tau\), restricted away from
\(E^\perp\), through
\(x\mapsto\operatorname{Proj}_Ex/\|\operatorname{Proj}_Ex\|\). The circle
isometry \(z\mapsto Uz\) sends \(s_U(x)\) to this normalized projection for
\(x\notin Z_U=\mathbb S^{D-1}\cap E^\perp\). The preceding statement therefore gives
\(\pi_{\operatorname{im}(U),0}\tau=0\) for \(\sigma\)-almost every \(U\).

This frame-level statement passes to the Grassmannian. A countable uniformly
dense family in \(C(\mathbb S^{D-1})\) determines finite signed measures, and the
integral of each test function against \(\pi_{E,0}\tau\) is Borel in \(E\):
the associated test-function integrand is continuous off the closed incidence
set \(x\in E^\perp\) and may be assigned value zero on that set. Hence the set
of two-dimensional subspaces \(E\) satisfying \(\pi_{E,0}\tau=0\) is Borel.

Write
\(\mathcal L_2^D\) for the Grassmannian of two-dimensional subspaces and
\(\nu_2\) for its invariant probability measure. Since the image of
\(\sigma\) under \(U\mapsto\operatorname{im}(U)\) is \(\nu_2\), we obtain
\(\pi_{E,0}\tau=0\) for \(\nu_2\)-almost every \(E\).

Definition~6.1 of \citet{goodey2011spherical} now gives the mean lifted
projection, where \(\pi_{E,0}^{*}\) is the adjoint lift defined there:
\[
 \pi_{0,0}^{(2)}\tau
 =\int_{\mathcal L_2^D}
   \pi_{E,0}^{*}\pi_{E,0}\tau d\nu_2(E)=0.
\]
Their Corollary~8.2, applied with \(k=2\) and \(j=0\), states that
\(\pi_{0,0}^{(2)}\) is injective on finite signed Borel measures on
\(\mathbb S^{D-1}\). Hence \(\tau=0\), so \(\mu=\nu\), which completes the
sphere proof.
\end{proof}

\subsection{Torus metricity}\label{subsec:torus_metricity}

The set \(\mathcal P_D\subset\mathbb Z^D\setminus\{0\}\) from
Example~\ref{eg:torus} consists of primitive integer sign representatives. Because the codomain is
\(\mathbb S^1=\mathbb R/(2\pi\mathbb Z)\), integer coordinates make
\(s_{\mathbf m}(x)=\mathbf m\cdot x\) well defined on \(\mathbb T^D\).
Replacing \(\mathbf m\) by \(-\mathbf m\) composes the slice with the circle
isometry \(t\mapsto-t\) and preserves the slice cost, while \(\mathcal P_D\)
retains the orientation whose first nonzero entry is positive.

\begin{proof}[Proof of Theorem~\ref{thm:concrete-population-metricity},
part~(2) and its general-order extension]
For any slice parameter law \(\rho\) on \(\mathcal P_D\), all slice distances are
bounded by the diameter of the compact circle. Nonnegativity, symmetry, and
vanishing on the diagonal therefore pass to \(\mathrm{TSW}_{p,\rho}\), and
Minkowski's inequality in the weighted \(\ell^p(\rho)\) space gives
\[
 \mathrm{TSW}_{p,\rho}(\mu,\xi)
 \le \mathrm{TSW}_{p,\rho}(\mu,\nu)
   +\mathrm{TSW}_{p,\rho}(\nu,\xi).
\]
Thus \(\mathrm{TSW}_{p,\rho}\) is a pseudometric for every \(\rho\).

First suppose \(\rho(\mathbf m)>0\) for every
\(\mathbf m\in\mathcal P_D\), and let
\(\mathrm{TSW}_{p,\rho}(\mu,\nu)=0\). Every nonnegative summand then
vanishes, so \((s_{\mathbf m})_\#\mu=(s_{\mathbf m})_\#\nu\) for every
\(\mathbf m\in\mathcal P_D\). With \(\tau=\mu-\nu\), equality of the circular Fourier
coefficients yields
\[
 \widehat\tau(k\mathbf m)
 :=\int_{\mathbb T^D}e^{-ik\mathbf m\cdot x} d\tau(x)
 =\int_{\mathbb S^1}e^{-ikt} d\bigl((s_{\mathbf m})_\#\tau\bigr)(t)=0
\]
for every \(\mathbf m\in\mathcal P_D\) and \(k\in\mathbb Z\). Every nonzero
\(\mathbf n\in\mathbb Z^D\) has a unique representation
\(\mathbf n=k\mathbf m\) with
\(\mathbf m\in\mathcal P_D\) and \(k\ne0\), obtained by dividing by the
greatest common divisor of the absolute values of its components and applying
the sign convention;
the zero-frequency coefficient
also vanishes because \(\tau\) has total mass zero. Hence all Fourier
coefficients of \(\tau\) vanish. Trigonometric polynomials are uniformly dense
in \(C(\mathbb T^D)\), so \(\tau\) integrates every continuous function to
zero. The uniqueness part of the Riesz--Markov theorem gives \(\tau=0\), and
therefore \(\mu=\nu\).

Conversely, suppose \(\mathbf m_0\in\mathcal P_D\) has
\(\rho(\mathbf m_0)=0\). Let \(\lambda\) be Haar probability measure on
\(\mathbb T^D\), fix \(0<\varepsilon<1\), and define
\[
 d\mu(x)=\bigl(1+\varepsilon\cos(\mathbf m_0\cdot x)\bigr)d\lambda(x),
 \qquad
 d\nu(x)=\bigl(1-\varepsilon\cos(\mathbf m_0\cdot x)\bigr)d\lambda(x).
\]
The bound on \(\varepsilon\) makes both densities positive, Haar orthogonality
gives unit mass, and the nonzero cosine mode makes the measures distinct. For
every \(\mathbf m\) with \(\rho(\mathbf m)>0\) and every \(k\in\mathbb Z\),
the difference of the corresponding circular Fourier coefficients is
\[
 \int_{\mathbb S^1}e^{ikt} 
 d\bigl((s_{\mathbf m})_\#\mu-(s_{\mathbf m})_\#\nu\bigr)(t)
 =\varepsilon\mathbf 1_{\{k\mathbf m+\mathbf m_0=0\}}
  +\varepsilon\mathbf 1_{\{k\mathbf m-\mathbf m_0=0\}}
 =0.
\]
Indeed, either indicator can be nonzero only when two primitive directions are
integer multiples; primitivity forces \(|k|=1\), and because both directions
belong to \(\mathcal P_D\), the orientation convention then forces
\(\mathbf m=\mathbf m_0\), contrary to \(\rho(\mathbf m)>0\).
Fourier uniqueness on \(\mathbb S^1\) therefore gives
\((s_{\mathbf m})_\#\mu=(s_{\mathbf m})_\#\nu\) for every positive-mass
slice. Consequently \(\mathrm{TSW}_{p,\rho}(\mu,\nu)=0\) although
\(\mu\ne\nu\), so \(\mathrm{TSW}_{p,\rho}\) is not a metric.

Full support on \(\mathcal P_D\) is therefore both sufficient and necessary
for torus metricity; a missing slice direction leaves its Fourier ray
undetected.
\end{proof}
 
\subsection{Sampling and slice errors of torus sliced Wasserstein}
\label{app:tsw-statistical-errors}
We bound the error in estimating the TSW defined in Section~\ref{subsec:population-metricity} from $N$ samples per distribution and $L$ slices. Sampling error replaces the original distributions by empirical ones; slice error replaces the weighted average over all directions by an average over $L$ sampled directions. We bound them separately and then combine them. The argument transfers SW sampling error to slice averages and bounds the variance of a Monte Carlo average \citep{nadjahi2020statistical}, as in Propositions 9 and 10 for SSW \citep{bonet2023ssw}. Bounded circular distance also gives explicit constants here. The object is an average of projected OT costs, distinct from the original-space cost after candidate selection in Section~\ref{sec:theory-additions}.

Let $D\ge1$, $1\le p<\infty$, and let $\rho$ be a slice parameter law on the primitive integer sign representatives $\mathcal P_D$. The slice is $s_{\mathbf m}(x)=\mathbf m\cdot x\bmod2\pi$. For Borel probability measures $\alpha,\beta$ on $\mathbb T^D$, define
\begin{align}
 H_{\mathbf m}(\alpha,\beta)
 &:=W_{p,\mathbb S^1}^p\bigl((s_{\mathbf m})_\#\alpha,(s_{\mathbf m})_\#\beta\bigr),\notag\\
 T_{p,\rho}(\alpha,\beta)
 &:=\mathrm{TSW}_{p,\rho}^p(\alpha,\beta)
   =\sum_{\mathbf m\in\mathcal P_D}\rho(\mathbf m)H_{\mathbf m}(\alpha,\beta),\notag\\
 \widehat T_{p,L}(\alpha,\beta)
 &:=\frac1L\sum_{\ell=1}^L H_{\mathbf m_\ell}(\alpha,\beta),
 \qquad \mathbf m_1,\ldots,\mathbf m_L\overset{\mathrm{i.i.d.}}{\sim}\rho
 \label{eq:tsw-statistical-definitions}
\end{align}
Here $H_{\mathbf m}$ is the cost in one direction, $T_{p,\rho}$ its weighted average over all directions, and $\widehat T_{p,L}$ the average over $L$ sampled directions. Since circular geodesic distance is at most $\pi$, $0\le H_{\mathbf m}\le\pi^p$.

\begin{proposition}[TSW sampling error and slice-average error]
\label{prop:tsw-statistical-errors}
Let $\mu,\nu$ be arbitrary Borel probability measures on $\mathbb T^D$, and form $\widehat\mu_N,\widehat\nu_N$ from two independent groups of $N$ i.i.d. samples from the respective measures. Draw the slice sequence independently of the samples, using the same two sample groups for all slices. For $N,L\ge1$, the mean absolute error over sample draws satisfies
\begin{equation}
 \mathbb E\left|T_{p,\rho}(\widehat\mu_N,\widehat\nu_N)-T_{p,\rho}(\mu,\nu)\right|
 \le\frac{2p\pi^p}{\sqrt N}
 \label{eq:tsw-sample-error}
\end{equation}
Next fix arbitrary $\alpha,\beta$ to isolate error due to the slice count. The mean squared error over slice draws satisfies
\begin{equation}
 \mathbb E_\rho\left|\widehat T_{p,L}(\alpha,\beta)-T_{p,\rho}(\alpha,\beta)\right|^2
 =\frac{\operatorname{Var}_{\mathbf m\sim\rho}\bigl(H_{\mathbf m}(\alpha,\beta)\bigr)}{L}
 \le\frac{\pi^{2p}}{4L}
 \label{eq:tsw-slice-error}
\end{equation}
Consequently, averaging over both samples and slices gives
\begin{equation}
 \mathbb E\left|\widehat T_{p,L}(\widehat\mu_N,\widehat\nu_N)-T_{p,\rho}(\mu,\nu)\right|
 \le\pi^p\left(\frac{2p}{\sqrt N}+\frac{1}{2\sqrt L}\right)
 \label{eq:tsw-overall-error}
\end{equation}
These bounds are independent of $D$ and $\rho$, with no assumptions of density existence, positivity, or smoothness.
\end{proposition}

\begin{proof}
For any probability measure $a$ on the circle, let $\widehat a_N$ be its empirical measure from $N$ i.i.d. samples. Let $F$, $F_N$ be their distribution functions on $[0,2\pi)$ after cutting the circle at a point.
The circular geodesic distance is at most the line distance after cutting. The one-dimensional $W_1$ distribution-function formula and the variance of $F_N(t)$ give
\begin{equation}
 \mathbb E W_{1,\mathbb S^1}(\widehat a_N,a)
 \le\int_0^{2\pi}\mathbb E|F_N(t)-F(t)| dt
 \le\int_0^{2\pi}\sqrt{\frac{F(t)(1-F(t))}{N}} dt
 \le\frac{\pi}{\sqrt N}
 \label{eq:tsw-circle-empirical-w1}
\end{equation}
This argument also covers atomic distributions. The cost $d_{\mathbb S^1}(u,v)^p$ is $p\pi^{p-1}$-Lipschitz in each variable. For probability measures $a,a',b,b'$ on the circle, glue an optimal plan between $(a',b')$ with $W_1$-optimal plans from $a$ to $a'$ and from $b'$ to $b$ to obtain a plan between $(a,b)$. Bounding its cost increase by this Lipschitz constant and applying the same argument in reverse yields
\begin{equation}
 \left|W_{p,\mathbb S^1}^p(a,b)-W_{p,\mathbb S^1}^p(a',b')\right|
 \le p\pi^{p-1}\bigl(W_{1,\mathbb S^1}(a,a')+W_{1,\mathbb S^1}(b,b')\bigr)
 \label{eq:tsw-circle-cost-stability}
\end{equation}
The projected samples in each direction are i.i.d. from the corresponding pushforward. The two bounds give $\mathbb E|H_{\mathbf m}(\widehat\mu_N,\widehat\nu_N)-H_{\mathbf m}(\mu,\nu)|\le2p\pi^p/\sqrt N$. Averaging under $\rho$, the triangle inequality and Tonelli's theorem prove \eqref{eq:tsw-sample-error}. Sampling errors in different directions need not be independent.

For fixed $\alpha,\beta$, the $H_{\mathbf m_\ell}(\alpha,\beta)$ are i.i.d. with mean $T_{p,\rho}(\alpha,\beta)$, so the mean squared error of their average equals the variance divided by $L$. A variable in $[0,\pi^p]$ has variance at most $\pi^{2p}/4$, proving \eqref{eq:tsw-slice-error}. Since the slices are independent of the samples, their conditional law given the samples is unchanged. Apply the bound conditionally with $\alpha=\widehat\mu_N$, $\beta=\widehat\nu_N$ and use Cauchy--Schwarz:
\[
 \mathbb E_\rho \left[\left|\widehat T_{p,L}(\widehat\mu_N,\widehat\nu_N)-T_{p,\rho}(\widehat\mu_N,\widehat\nu_N)\right| \middle| \widehat\mu_N,\widehat\nu_N\right]
 \le\frac{\pi^p}{2\sqrt L}.
\]
Inserting $T_{p,\rho}(\widehat\mu_N,\widehat\nu_N)$ bounds the total error by this slice error plus the sampling error in \eqref{eq:tsw-sample-error}. Taking expectation over the samples proves \eqref{eq:tsw-overall-error}.
\end{proof}

Equation~\eqref{eq:tsw-overall-error} bounds the $p$th-power cost. In particular, for $p=2$, the mean absolute error of squared TSW is $O(N^{-1/2}+L^{-1/2})$. For the distance itself, $|u^{1/p}-v^{1/p}|\le|u-v|^{1/p}$ for $u,v\ge0$ and Jensen's inequality give
\begin{equation}
 \mathbb E\left|\widehat T_{p,L}(\widehat\mu_N,\widehat\nu_N)^{1/p}-\mathrm{TSW}_{p,\rho}(\mu,\nu)\right|
 \le\pi\left(\frac{2p}{\sqrt N}+\frac{1}{2\sqrt L}\right)^{1/p}
 \label{eq:tsw-root-error}
\end{equation}
For $p=2$, this bound for the distance itself is $O(N^{-1/4}+L^{-1/4})$. These error bounds do not require the full-support condition on $\rho$ used for metricity. They concern exact circular OT costs and do not include error of the implemented approximate solver.

\section{Sampling Error and Dimension Dependence}
\label{app2:rate}\label{app2:setup}\label{app2:dimension}\label{app2:supp-rate}
The expected sampling-error bound in Section~\ref{sec:theory-additions} follows by controlling fixed-slice cost errors simultaneously over the sampled candidates. We derive two bounds for a fixed slice and use them to obtain a dimension-independent coefficient on the sphere and the normalized torus. The comparator is the minimum cost of the conditional-product population candidates over the same slice set.

\subsection{Setup and cost scale}
Let $\mathcal M$ be a compact, connected Riemannian manifold without boundary and with positive diameter. This appendix uses the standard-scale squared geodesic cost $c(x,y)=d_{\mathcal M}(x,y)^2$ and its maximum $M_c=\diam(\mathcal M)^2$. Let $q_0,q_1$ be Borel probability measures. Form empirical measures $\widehat q_{0,N},\widehat q_{1,N}$ from two independent groups of $N$ i.i.d. samples, and let $B$ denote the batch formed by these samples. Let $\pi^\star\in\Pi(q_0,q_1)$ and $\widehat\pi^\star\in\Pi(\widehat q_{0,N},\widehat q_{1,N})$ be optimal couplings. Write $C_\star=C(\pi^\star)=W_{2,\mathcal M}^2(q_0,q_1)$ for the true OT cost and $C^\star(B)=C(\widehat\pi^\star)$ for the empirical OT cost of the same batch. The slice parameter law $\rho$ is $\rho_{\mathcal M}$ from the main text, and candidates use directions $\omega_1,\ldots,\omega_L$ independent of the samples. On the torus, $\omega=\mathbf m\in\mathcal P_D$ and the slice parameter law $\rho$ on this set is arbitrary. Results requiring positive mass on every direction state this condition separately.
Unless stated otherwise, directions are also i.i.d. Each candidate uses exact squared circular OT, with ties resolved using only the phases for that direction and fixed labels. Candidates, minimizers, and tie-breaking rules are fixed measurably; failure-probability parameters lie in $(0,1)$. Subscripts $\mathrm{data}$ on probabilities and expectations denote sampling of data.

For a slice $s_\omega$, we call $s_\omega(x)\in\Sph^1$ the \emph{phase} of $x\in\mathcal M$, and we represent it by its angle in $[0,2\pi)$ after cutting the circle at $0$.
Let $\mu_\omega=(s_\omega)_\#q_0$ and $\nu_\omega=(s_\omega)_\#q_1$ be the phase distributions, and let $q_{j,\omega}^u$ be the conditional distribution of $q_j$ given $s_\omega=u$ \citep[Theorem~9.27]{kallenberg2021foundations}.
Let $\pi_\omega^{\mathbb S^1}$ be the circular OT coupling of $\mu_\omega$ and $\nu_\omega$ defined after \eqref{eq:circular-ot-quantile-shift}, with $\alpha_\omega^\star$ taken as the smallest minimizer.
The population candidate is the conditional-product lift of Step~I in Section~\ref{method},
\[
 \pi_\omega(dx,dy)=\int q_{0,\omega}^u(dx)\,q_{1,\omega}^v(dy)\,\pi_\omega^{\mathbb S^1}(du,dv).
\]
As in the main text, write $\widehat\pi_{B,\omega}$ for the empirical candidate and $\widehat\pi_L$ for the \texttt{GeoSliM} output. Write $\pi_L$ for the population candidate of minimum original-space cost over the same direction sequence. The two minimum costs are
\begin{equation}
 \Cemp{L}=\min_{\ell\le L}\Cost{\widehat\pi_{B,\omega_\ell}},
 \qquad \Clift{L}=\min_{\ell\le L}\Cost{\pi_{\omega_\ell}}.
 \label{eq:finite-population-target}
\end{equation}
They generally select different slices because the minimizations use different costs. Let $\hat\ell$ be the index selected by empirical cost and $\hat\omega=\omega_{\hat\ell}$ its direction. The population candidate $\pi_{\hat\omega}$ for this direction generally differs from $\pi_L$, selected by population cost. Compare $\Clift{L}$ and $\Cemp{L}$ using the same direction sequence. The quantity $\Cbest$ is the essential infimum of the population candidate costs under $\rho$; it depends on both the slice family and the slice parameter law. We do not assume that a candidate attains this infimum.

\subsection{Simultaneous sampling-error bounds for all candidates}

Represent phases in $[0,2\pi)$ using the fixed cut at $0$. Define the conditional mean cost given the phases by
\[
 \bar c_\omega(u,v)=\int c(x,y) q_{0,\omega}^u(dx) q_{1,\omega}^v(dy)
\]
\begin{assumption}[Regularity of phase distributions and conditional mean cost]\label{asm:phase-regularity}
For $\rho$-almost every $\omega$, assume the following two conditions.
\begin{itemize}
\item[(R1)] Both phase distributions $\mu_\omega,\nu_\omega$ have positive continuous densities on the entire circle.
\item[(R2)] There are phase sets $\mathcal T_{0,\omega},\mathcal T_{1,\omega}$ of full measure under the respective marginals such that, on their entire product, $\bar c_\omega$ agrees with a continuous function on $[0,2\pi]^2$. Denoting this function also by $\bar c_\omega$, there is a finite signed measure $\chi_\omega$ such that
\begin{equation}
 \bar c_\omega(u,v)-\bar c_\omega(u,0)-\bar c_\omega(0,v)+\bar c_\omega(0,0)=\chi_\omega((0,u]\times(0,v])
 \label{eq:mixed-variation}
\end{equation}
holds.
\end{itemize}
Define the mixed variation by $V_\omega=|\chi_\omega|((0,2\pi)^2)$ and assume $\operatorname*{ess\,sup}_{\omega\sim\rho}V_\omega<\infty$.
\end{assumption} Condition (R1) requires a positive density on the entire phase circle, so the theorem does not cover discrete phase laws or laws supported on a proper arc.

If $\bar c_\omega$ is twice continuously differentiable, then $V_\omega=\int_0^{2\pi} \int_0^{2\pi}|\partial_u\partial_v\bar c_\omega| du dv$. Adding a function of $u$ alone or $v$ alone to $\bar c_\omega$ does not change $V_\omega$. Thus $V_\omega$ captures only the cost component that varies with the phase coupling, excluding components determined solely by the phase marginals.

Write $\operatorname{osc}(f)=\sup f-\inf f$, and set $a_\omega(u)=\bar c_\omega(u,0)$ and $b_\omega(v)=\bar c_\omega(0,v)$. Since $\bar c_\omega$ takes values in $[0,M_c]$, $\operatorname{osc}(a_\omega),\operatorname{osc}(b_\omega)\le M_c$.

For the mixed-variation bound, define
\(
 K_D=\sqrt3+4\operatorname*{ess\,sup}_{\omega\sim\rho}(V_\omega/M_c)<\infty\).

\begin{theorem}[Convergence to the population cost of the proposed method]\label{thm:population-rate}
Assume (R1) and (R2), and let
\[
 A_\omega=\sqrt{M_c^2+\operatorname{osc}(a_\omega)^2+\operatorname{osc}(b_\omega)^2}+4V_\omega\le\sqrt3M_c+4V_\omega,
 \qquad \bar A=\operatorname*{ess\,sup}_{\omega\sim\rho}A_\omega<\infty
\]
For $N,L\ge1$ and $\delta\in(0,1)$, define
\(
 s_{N,L}(\delta)=\bar A\sqrt{\frac{\log(6L/\delta)}{2N}}
\)
Then, with probability at least $1-\delta$ over the data and directions, simultaneously
\begin{equation}
 \begin{gathered}
 \max_{\ell\le L}\left\lvert\Cost{\widehat\pi_{B,\omega_\ell}}-\Cost{\pi_{\omega_\ell}}\right\rvert\le s_{N,L}(\delta),\quad
 \left\lvert\Cost{\widehat\pi_L}-\Cost{\pi_L}\right\rvert\le s_{N,L}(\delta),\\
 0\le \Cost{\pi_{\hat\omega}}-\Cost{\pi_L}\le2s_{N,L}(\delta)
 \end{gathered}
 \label{eq:population-rate}
\end{equation}
The costs of all candidates may be computed using the same samples.
\end{theorem}
The first inequality in \eqref{eq:population-rate} bounds all candidates simultaneously, so the same error radius applies to the minimum empirical cost. The population cost of the empirically selected slice is within twice this radius of the best population candidate. Since $\bar A\le M_cK_D$, for every $N,L\ge1$ and $\delta\in(0,1)$, with probability at least $1-\delta$ over the data and directions,
\begin{equation}
 \left\lvert\Cemp{L}-\Clift{L}\right\rvert
 \le M_cK_D\sqrt{\frac{\log(6L/\delta)}{2N}}.
 \label{eq:selected-population-rate}
\end{equation}
Consequently, for an absolute-error tolerance $\varepsilon>0$,
\begin{equation}
 N\ge\frac{M_c^2K_D^2}{2\varepsilon^2}\log\frac{6L}{\delta}
 \quad\Longrightarrow\quad
 \Prob \left\{ \left\lvert \Cemp{L}-\Clift{L} \right\rvert\le\varepsilon \right\}\ge1-\delta.
 \label{eq:sample-complexity-main}
\end{equation} On the same event, the population cost of the empirically selected slice also satisfies
\begin{equation}
 0\le\Cost{\pi_{\hat\omega}}-\Clift{L}
 \le2M_cK_D\sqrt{\frac{\log(6L/\delta)}{2N}}
 \label{eq:selected-slice-population-rate-app}.
\end{equation}

\paragraph{Expected sampling error.}
Set $Z=\bigl\lvert\Cemp{L}-\Clift{L}\bigr\rvert$ and $a=M_cK_D/\sqrt{2N}>0$. For $u>\log(6L)$, substitute $\delta=6Le^{-u}$ into \eqref{eq:selected-population-rate} to obtain $\Prob\{Z>a\sqrt u\}\le6Le^{-u}$. Integrating this tail gives
\[
 \E[Z^2]
 =a^2\int_0^\infty\Prob\{Z^2>a^2u\} du
 \le a^2\left(\log(6L)+\int_{\log(6L)}^\infty6Le^{-u} du\right)
 =a^2\{\log(6L)+1\}.
\]
Cauchy--Schwarz gives \(\E[Z]\le a\sqrt{\log(6L)+1}\). Both expectation and probability are over the data and slices, so no additional independence between candidate costs is needed.

\subsection{Proofs of sampling-error bounds}
We separate cost sampling error into fluctuations of points conditional on phases and the discrepancy of the plan formed from empirical phase distributions. Conditional independence gives concentration for the former. For the latter, we control the circular OT mass shift by CDF errors, then transfer these errors to the original-space cost through mixed variation. A union bound over fixed-slice estimates gives the guarantee after candidate selection. Lemmas~\ref{lem:circle-shift-stability}, \ref{lem:rectangle-mass}, and~\ref{lem:population-mixed} are proved in this order and yield Theorem~\ref{thm:population-rate}. Lemma~\ref{lem:population-first-variation} is used in Proposition~\ref{prop:sphere-mixed} on the sphere, and Lemma~\ref{lem:independent-comparator} is used in the one-sided bounds of Appendix~\ref{app2:gap-overview}.

\subsubsection{Mass shifts and CDF stability of circular plans}\label{app:circle-shift}
Fix $\omega$ and omit the direction subscript. For positive continuous phase densities, use the cut at $0$ and the periodic CDFs $F_0,F_1$ of $\mu_\omega,\nu_\omega$ and their quantiles, with $F_j(0)=0$:
\[
 F_j(u+2\pi)=F_j(u)+1,\qquad Q_j=F_j^{-1},\qquad
 Q_j(t+1)=Q_j(t)+2\pi
\]
Here $t$ is a probability rank, not flow-matching time. 
In this notation, the shift objective is
\begin{equation}
 E_\omega(\alpha)=\int_0^1
  \left|F_{\mu_\omega}^{-1}(t)
  -F_{\nu_\omega}^{-1}(t+\alpha)\right|^2 dt=\int_0^1|Q_0(t)-Q_1(t+\alpha)|^2dt,
 \qquad \alpha\in\mathbb R
 \label{eq:population-circle-objective}
\end{equation}
and
$\alpha_\omega^\star$ is its smallest minimizer. 
The law of $(Q_0(t),Q_1(t+\alpha_\omega^\star))\pmod{2\pi}$ for a uniform rank $t\in[0,1]$ is the population circular OT plan $\pi_\omega^{\mathbb S^1}$ \citep{delon2010circle}. 
Write $\widehat F_j$ for the empirical periodic CDFs at the same cut.
For a batch $B$, let $u_i=s_\omega(x_i)$ and $v_j=s_\omega(y_j)$ be the phases of the source and target points. Sort them as $u_{(r)}=u_{i_r}$ and $v_{(r)}=v_{j_r}$ so that $u_{(1)}\le\cdots\le u_{(N)}$ and $v_{(1)}\le\cdots\le v_{(N)}$, breaking ties by the original index, and set $v_{(r+kN)}=v_{(r)}+2\pi k$ for $k\in\mathbb Z$.
Let $q_{B,\omega}^\star$ be the smallest $q\in\mathbb Z$ minimizing $N^{-1}\sum_{r=1}^N|u_{(r)}-v_{(r+q)}|^2$, which is the empirical shift objective at $\alpha=q/N$. Define $P_{B,\omega}(i_r)=j_{1+((r+q_{B,\omega}^\star-1)\bmod N)}$ and
\[
 \widehat\pi_{B,\omega}^{\mathbb S^1}=\frac1N\sum_{i=1}^N\delta_{(s_\omega(x_i),\,s_\omega(y_{P_{B,\omega}(i)}))},\qquad
 \widehat\pi_{B,\omega}=\frac1N\sum_{i=1}^N\delta_{(x_i,\,y_{P_{B,\omega}(i)})}.
\]
Equivalently, $\widehat\pi_{B,\omega}^{\mathbb S^1}$ is the law of $(\widehat Q_0(\tau),\widehat Q_1(\tau+q_{B,\omega}^\star/N))\bmod 2\pi$ for $\tau\sim\mathcal U(0,1)$, where $\widehat Q_j(\tau)=\inf\{u:\widehat F_j(u)\ge\tau\}$. Since the empirical shift objective is convex and affine between points of $N^{-1}\mathbb Z$ (proof of Lemma~\ref{lem:circle-shift-stability}), $q_{B,\omega}^\star/N$ minimizes it over $\mathbb R$.
For equal weights, an exact cyclic permutation can be selected from a minimizer on $N^{-1}\mathbb Z$. The periodic-quantile shift representation of circular OT and convexity of the shift objective are known \citep{delon2010circle,rabin2011circle}. Using this representation, the next lemma gives stability of the shift under CDF error with constants independent of a density lower bound. For circular $W_1$, similar stability is known for the level median in its CDF representation, the smallest minimizer $\alpha$ of $\int_0^{2\pi}|F_0(u)-F_1(u)-\alpha| du$ \citep{hundrieser2022circular}.

\begin{lemma}[Stability of the mass shift]\label{lem:circle-shift-stability}
Under the phase-density condition (R1), $E_\omega$ has a unique minimizer $\alpha_\omega^\star$. Set $\epsilon_j=\|\widehat F_j-F_j\|_\infty$ and $e=\epsilon_0+\epsilon_1$. Every empirical minimizer $\widehat\alpha$ satisfies
\begin{equation}
 |\widehat\alpha-\alpha_\omega^\star|\le e
 \label{eq:population-circle-stability}.
\end{equation}

\end{lemma}
\begin{proof}
Omit the direction subscript. Positive continuous densities make $Q_j$ continuously differentiable. Differentiating \eqref{eq:population-circle-objective}, substituting $v=Q_1(t+\alpha)$, and using periodicity gives
\begin{equation}
 E'(\alpha)=2\int_0^{2\pi}\{v-Q_0(F_1(v)-\alpha)\} dv.
 \label{eq:circlederiv}
\end{equation}
Since $Q_0$ is strictly increasing, so is $E'$. The function $Q_0(t)-2\pi t$ is bounded and periodic, so $E'(\alpha)\to\pm\infty$ as $\alpha\to\pm\infty$. Therefore $E'$ has one zero, the unique minimizer $\alpha_\omega^\star$.

Write $\widehat Q_j^-$ and $\widehat Q_j^+$ for the left- and right-continuous empirical quantiles. They satisfy $\widehat Q_j^-\le\widehat Q_j^+$ and both lie between $Q_j(t-\epsilon_j)$ and $Q_j(t+\epsilon_j)$. The empirical objective is convex and linear between grid points, with one-sided derivatives
\begin{align}
 \widehat E'_-(\alpha)&=2\int_0^{2\pi}\{v-\widehat Q_0^+(\widehat F_1(v)-\alpha)\} dv,\label{eq:discretecircle-left}\\
 \widehat E'_+(\alpha)&=2\int_0^{2\pi}\{v-\widehat Q_0^-(\widehat F_1(v)-\alpha)\} dv.
 \label{eq:discretecircle}
\end{align}
These correspond to the discrete-objective derivative formulas in \citet[Section~6.1]{delon2010circle}. For equal weights, they follow directly. Let $\xi_i,\eta_i$ be the sorted phases and extend $\eta_{i+N}=\eta_i+2\pi$. The slope for $r/N<\alpha<(r+1)/N$ is
\[
 \sum_{i=1}^N\{(\eta_{i+r+1}-\xi_i)^2-(\eta_{i+r}-\xi_i)^2\}
 =2\sum_{i=1}^N\int_{\eta_{i+r}}^{\eta_{i+r+1}}(v-\xi_i)dv.
\]
On this interval, $\widehat Q_0^-$ and $\widehat Q_0^+$ both equal $\xi_i$ at $\widehat F_1(v)-\alpha$ for $v\in(\eta_{i+r},\eta_{i+r+1})$; periodicity then gives the integral formula. At grid points, take one-sided limits. The integrand is nondecreasing in $\alpha$, which also proves convexity.

Combine quantile bracketing with $|\widehat F_1-F_1|\le\epsilon_1$. For example, $\widehat Q_0^+(s)\le Q_0(s+\epsilon_0)$ and monotonicity of $Q_0$ imply $\widehat Q_0^+(\widehat F_1(v)-\alpha)\le Q_0(F_1(v)-(\alpha-e))$. Substituting into \eqref{eq:discretecircle-left} and treating the right derivative similarly gives
\[
 E'(\alpha-e)\le\widehat E'_-(\alpha)
 \le\widehat E'_+(\alpha)\le E'(\alpha+e).
\]
At an empirical minimizer, $\widehat E'_-(\widehat\alpha)\le0\le\widehat E'_+(\widehat\alpha)$, hence $E'(\widehat\alpha-e)\le0\le E'(\widehat\alpha+e)$. Strict monotonicity of $E'$ yields $|\widehat\alpha-\alpha_\omega^\star|\le e$.

The positive density lower bound justifies differentiation, but the final constant is not divided by that lower bound.
\end{proof}

\subsubsection{Sampling-error proof via mixed variation}\label{app:population-rate}
We now transfer CDF discrepancies to original-manifold cost discrepancies. Lemma~\ref{lem:rectangle-mass} controls the mass of phase-plan rectangles, and Lemma~\ref{lem:population-mixed} combines this control with mixed variation.

Fix $\omega$ and omit its subscript.
Set $\epsilon_j=\|\widehat F_j-F_j\|_\infty$ and $e=\epsilon_0+\epsilon_1$.

\paragraph{Concentration inequalities used in the proofs.}
We use three standard facts. (i) Hoeffding's lemma and inequality \citep{hoeffding1963probability}: if $X\in[a,b]$ almost surely, then $\E e^{\lambda(X-\E X)}\le\exp\{\lambda^2(b-a)^2/8\}$ for every $\lambda\in\mathbb R$; if $X_1,\ldots,X_n$ are independent with $X_i\in[a_i,b_i]$ and $\sum_{i=1}^n(b_i-a_i)^2>0$, then for every $r>0$,
\[
 \Prob\Bigl\{\Bigl|\sum_{i=1}^n(X_i-\E X_i)\Bigr|>r\Bigr\}\le2\exp\Bigl\{-\frac{2r^2}{\sum_{i=1}^n(b_i-a_i)^2}\Bigr\}.
\]
(ii) Chernoff's bound: if $\E e^{\lambda Z}\le\exp(\lambda^2\sigma^2/2)$ for some $\sigma>0$ and every $\lambda\in\mathbb R$, then applying Markov's inequality to $e^{\lambda Z}$ and minimizing over $\lambda>0$ gives $\Prob\{Z>r\}\le\exp\{-r^2/(2\sigma^2)\}$ for every $r>0$; applying the same bound to $-Z$ gives $\Prob\{|Z|>r\}\le2\exp\{-r^2/(2\sigma^2)\}$. (iii) The Dvoretzky--Kiefer--Wolfowitz (DKW) inequality \citep{massart1990tight}: if $X_1,\ldots,X_N$ are i.i.d. real random variables with distribution function $F$ and empirical distribution function $\widehat F_N$, then $\Prob\{\sup_u|\widehat F_N(u)-F(u)|>r\}\le2e^{-2Nr^2}$ for every $r>0$.

\begin{lemma}[Mass of upper rectangles]\label{lem:rectangle-mass}
Under (R1), for $R_{s,t}=[s,2\pi)\times[t,2\pi)$ with $s,t\in[0,2\pi)$, it holds that
\(
 \sup_{s,t}|\widehat\pi_{B,\omega}^{\mathbb S^1}(R_{s,t})-\pi_\omega^{\mathbb S^1}(R_{s,t})|\le2e.
\)
\end{lemma}
\begin{proof}
The population plan $\pi_\omega^{\mathbb S^1}$ is the law of $(Q_0(\tau),Q_1(\tau+\alpha_\omega^\star)\bmod2\pi)$ for $\tau\sim\mathcal U(0,1)$. By $Q_1(\tau+1)=Q_1(\tau)+2\pi$, its second component equals $Q_1$ evaluated at the fractional part of $\tau+\alpha_\omega^\star$. Positive continuous phase densities imply that $Q_j$ is strictly increasing and continuous, so $Q_0(\tau)\ge s$ is equivalent to $\tau\ge F_0(s)$. Let $I_0=[F_0(s),1)$ and $I_1=[F_1(t),1)$ be arcs on the mass-coordinate circle $\mathbb R/\mathbb Z$, and let $|\cdot|$ denote arc length (Lebesgue measure) on this circle. Then $\pi_\omega^{\mathbb S^1}(R_{s,t})=|I_0\cap(I_1-\alpha_\omega^\star)|$.

Under (R1), the sampled phases avoid the cut almost surely.
Use the grid shift $\widehat\alpha=q_{B,\omega}^\star/N$ and the corresponding permutation $P=P_{B,\omega}$.
The empirical plan $\widehat\pi_{B,\omega}^{\mathbb S^1}$ uses this empirical minimizer $\widehat\alpha$ on $N^{-1}\mathbb Z$ and replaces $Q_j$ in the same formula by $\widehat Q_j(\tau)=\inf\{u:\widehat F_j(u)\ge\tau\}$. Except on a Lebesgue-null set, $\widehat Q_0(\tau)\ge s$ is equivalent to $\tau>\widehat F_0(s-)$. Continuity of $F_0$ gives $|\widehat F_0(s-)-F_0(s)|\le\epsilon_0$, and similarly for the target.

Moving one endpoint of an arc by $\eta$ changes its intersection length with another arc by at most $|\eta|$. Rotating the whole arc by $\eta$ also changes this length by at most $|\eta|$, because the change is bounded by the length of either one-sided set difference between the original and rotated arcs. Write the empirical arcs as $\widehat I_0=(\widehat F_0(s-),1)$ and $\widehat I_1=(\widehat F_1(t-),1)$. By the equivalence above, $\widehat\pi_{B,\omega}^{\mathbb S^1}(R_{s,t})=|\widehat I_0\cap(\widehat I_1-\widehat\alpha)|$. Compare this with $|I_0\cap(I_1-\alpha_\omega^\star)|$ in three steps. First, replace $\widehat I_0$ by $I_0$: the two arcs share their right endpoint and their left endpoints differ by $|\widehat F_0(s-)-F_0(s)|\le\epsilon_0$, so the intersection length changes by at most $\epsilon_0$. Second, replace $\widehat I_1$ by $I_1$: for the same reason the change is at most $\epsilon_1$. Third, replace the rotation $\widehat\alpha$ by $\alpha_\omega^\star$: this rotates the arc by $\widehat\alpha-\alpha_\omega^\star$, so the change is at most $|\widehat\alpha-\alpha_\omega^\star|$. The triangle inequality gives
\[
 |\widehat\pi_{B,\omega}^{\mathbb S^1}(R_{s,t})-\pi_\omega^{\mathbb S^1}(R_{s,t})|\le\epsilon_0+\epsilon_1+|\widehat\alpha-\alpha_\omega^\star|\le2e.
\]
The final step uses $|\widehat\alpha-\alpha_\omega^\star|\le e$ from Lemma~\ref{lem:circle-shift-stability}.
\end{proof}

\begin{lemma}[Fixed-slice sampling error via mixed variation]\label{lem:population-mixed}
Fix a direction satisfying (R1) and (R2), and let $S=\sqrt{M_c^2+\operatorname{osc}(a)^2+\operatorname{osc}(b)^2}$ and $A=S+4V$. For every $t>0$,
\[
 \Prob_{\mathrm{data}} \left\{\left\lvert\Cost{\widehat\pi_{B,\omega}}-\Cost{\pi_\omega}\right\rvert>At\right\}\le6e^{-2Nt^2}.
\]

\end{lemma}
\begin{proof}
Let $\mathcal G$ be the $\sigma$-algebra generated by all phases. The permutation $P$ depends only on phases and fixed labels, so it is $\mathcal G$-measurable. Conditional on $\mathcal G$, distinct pairs $(x_i,y_{P(i)})$ are independent, with laws $q_0^{u_i}\otimes q_1^{v_{P(i)}}$. Since phases belong to $\mathcal T_0,\mathcal T_1$ almost surely, $\bar m_B:=\E[\Cost{\widehat\pi_{B,\omega}}\mid\mathcal G]=N^{-1}\sum_i\bar c(u_i,v_{P(i)})=\int\bar c d\widehat\pi_{B,\omega}^{\mathbb S^1}$. Decompose the cost error into the fiber term $E_f=\Cost{\widehat\pi_{B,\omega}}-\bar m_B$, the marginal term
\[
 E_m=\frac1N\sum_i\{a(u_i)-\E a(u_i)\}
     +\frac1N\sum_i\{b(v_i)-\E b(v_i)\}
\]
and a remainder $E_r$, so that
\[
 \Cost{\widehat\pi_{B,\omega}}-\Cost{\pi_\omega}=E_f+E_m+E_r.
\]
Here $E_f$ describes point fluctuations conditional on phases, $E_m$ describes sampling error in the two marginals, and $E_r$ describes the cost error from the discrepancy of the phase coupling. This follows by integrating $\bar c(u,v)=a(u)+b(v)-\bar c(0,0)+\chi((0,u]\times(0,v])$ from \eqref{eq:mixed-variation} against $\widehat\pi_{B,\omega}^{\mathbb S^1}-\pi_\omega^{\mathbb S^1}$. Both plans assign full mass to $\mathcal T_0\times\mathcal T_1$, so the continuous version in (R2) applies.

Bound the fiber and marginal terms jointly. Conditional on $\mathcal G$, $E_f$ is a sum of $N$ independent centered terms $\{c(x_i,y_{P(i)})-\bar c(u_i,v_{P(i)})\}/N$, each taking values in an interval of length $M_c/N$. Applying Hoeffding's lemma (i) to each term and multiplying gives, for every $\lambda\in\mathbb R$, $\E[e^{\lambda E_f}\mid\mathcal G]\le\exp\{\lambda^2M_c^2/(8N)\}$. Also, $E_m$ is $\mathcal G$-measurable and is a sum of $2N$ independent centered terms from the two groups, with ranges of length $\operatorname{osc}(a)/N$ and $\operatorname{osc}(b)/N$, so the same lemma gives $\E e^{\lambda E_m}\le\exp\{\lambda^2(\operatorname{osc}(a)^2+\operatorname{osc}(b)^2)/(8N)\}$. By the tower property,
\[
 \E e^{\lambda(E_f+E_m)}
 =\E \left[e^{\lambda E_m}\E[e^{\lambda E_f}\mid\mathcal G]\right]
 \le\exp \left\{\frac{\lambda^2S^2}{8N}\right\}.
\]
No independence between $E_f$ and $E_m$ is used. This is the assumption of Chernoff's bound (ii) with $Z=E_f+E_m$ and $\sigma^2=S^2/(4N)$. Taking $r=St$ gives $r^2/(2\sigma^2)=2Nt^2$, hence $\Prob\{|E_f+E_m|>St\}\le2e^{-2Nt^2}$.

For $R_{s,t'}=\{(u,v):s\le u,\ t'\le v\}$, Fubini's theorem writes the remainder as
\[
 E_r=\int\{\widehat\pi_{B,\omega}^{\mathbb S^1}(R_{s,t'})-\pi_\omega^{\mathbb S^1}(R_{s,t'})\} \chi(ds,dt')
\]
Lemma~\ref{lem:rectangle-mass} gives $|E_r|\le2V(\epsilon_0+\epsilon_1)$. For each group $j$, the phase representatives in $[0,2\pi)$ are $N$ i.i.d. real random variables whose distribution function and empirical distribution function agree with $F_j$ and $\widehat F_j$ on one period, so the DKW inequality (iii) with $r=t$ gives $\Prob\{\epsilon_j>t\}\le2e^{-2Nt^2}$. Hence $\epsilon_0\le t$ and $\epsilon_1\le t$ hold together except with probability at most $4e^{-2Nt^2}$. On the event where $|E_f+E_m|\le St$, $\epsilon_0\le t$, and $\epsilon_1\le t$ all hold, $|E_r|\le4Vt$ and therefore $\bigl\lvert\Cost{\widehat\pi_{B,\omega}}-\Cost{\pi_\omega}\bigr\rvert\le|E_f+E_m|+|E_r|\le(S+4V)t$. This event fails with probability at most $2e^{-2Nt^2}+4e^{-2Nt^2}=6e^{-2Nt^2}$.

\end{proof}

\paragraph{Proof of Theorem~\ref{thm:population-rate}.}
Fix the direction sequence and apply Lemma~\ref{lem:population-mixed} to its $L$ directions using $A_\omega\le\bar A$. Taking $t=\sqrt{\log(6L/\delta)/(2N)}$ bounds the union probability by $6Le^{-2Nt^2}=\delta$. Directions are independent of the data, so integrating over direction sequences preserves the first inequality in \eqref{eq:population-rate} with probability at least $1-\delta$. The difference of the minima of two finite sequences is bounded by their maximum componentwise difference, giving the second inequality. With $s=s_{N,L}(\delta)$ and $\ell_*\in\argmin_\ell\Cost{\pi_{\omega_\ell}}$, we have $\Cost{\pi_{\hat\omega}}\le\Cost{\widehat\pi_{B,\hat\omega}}+s\le\Cost{\widehat\pi_{B,\omega_{\ell_*}}}+s\le\Cost{\pi_L}+2s$, giving the third. Independence between candidate costs is not used.

\subsubsection{Direct bounds via variation in each phase}
For periodic conditional mean costs, integrated variation along each phase directly controls the circular-plan discrepancy. On the sphere, this avoids a product of the fiber variations of the two groups.

\begin{lemma}[Fixed-slice sampling error via phasewise variation]\label{lem:population-first-variation}
Fix a slice satisfying (R1). Suppose $\bar c(u,v)$ is continuous and $2\pi$-periodic in both variables, and there are nonnegative $2\pi$-periodic functions $g_0,g_1$, integrable over a period, such that $\bar c$ is absolutely continuous in each variable and, for every $u\le u'$ and $v\le v'$,
\[
 |\bar c(u',v)-\bar c(u,v)|\le\int_u^{u'}g_0(s) ds,
 \qquad
 |\bar c(u,v')-\bar c(u,v)|\le\int_v^{v'}g_1(s) ds.
\]
Let $V^{\mathrm{ph}}_j=\int_0^{2\pi}g_j(s) ds$ be an upper bound on the total variation over one period in phase $j$,
and set $A^{\mathrm{ph}}=M_c+V^{\mathrm{ph}}_0+V^{\mathrm{ph}}_1+2\min(V^{\mathrm{ph}}_0,V^{\mathrm{ph}}_1)$. For every $t>0$,
\[
 \Prob_{\mathrm{data}} \left\{
 \left\lvert\Cost{\widehat\pi_{B,\omega}}-\Cost{\pi_\omega}\right\rvert
 >A^{\mathrm{ph}}t\right\}\le6e^{-2Nt^2}
\]
Thus, if these assumptions hold for $\rho$-almost every slice $\omega$, with $A^{\mathrm{ph}}_\omega$ the corresponding value of $A^{\mathrm{ph}}$, and $\operatorname*{ess\,sup}_{\omega\sim\rho}A^{\mathrm{ph}}_\omega<\infty$, then $A^{\mathrm{ph}}_\omega$ can replace $A_\omega$ in all-candidate, minimum-cost, and post-selection bounds of Theorem~\ref{thm:population-rate}.
\end{lemma}
\begin{proof}
Let $\epsilon_j=\|\widehat F_j-F_j\|_\infty$. Integrate $g_j$ between the empirical and population quantiles. With representatives in $[0,2\pi)$ at the same cut, Fubini's theorem gives
\[
 \int_0^1 \int_{\min(Q_j(\tau),\widehat Q_j(\tau))}^{\max(Q_j(\tau),\widehat Q_j(\tau))}
 g_j(s) ds d\tau
 =\int_0^{2\pi}g_j(s)|F_j(s)-\widehat F_j(s)| ds
 \le V^{\mathrm{ph}}_j\epsilon_j.
\]
Values at quantile discontinuities do not affect the integral. By periodicity, the same bound holds when both quantile ranks are shifted by the same real number. Hence replacing both quantiles in the empirical plan by their population counterparts while keeping the mass shift $\widehat\alpha$ fixed changes cost by at most $V^{\mathrm{ph}}_0\epsilon_0+V^{\mathrm{ph}}_1\epsilon_1$.

Next change the mass shift in the population-quantile plan from $\widehat\alpha$ to $\alpha_\omega^\star$. For any real $a,b$, quantile monotonicity and periodicity give
\[
 \int_0^1 \int_{\min(Q_j(\tau+a),Q_j(\tau+b))}^{\max(Q_j(\tau+a),Q_j(\tau+b))}
 g_j(s) ds d\tau=|a-b|V^{\mathrm{ph}}_j.
\]
Indeed, a primitive $G_j$ of $g_j$ satisfies $G_j(Q_j(\tau+1))=G_j(Q_j(\tau))+V^{\mathrm{ph}}_j$. The ordering of the two quantiles is the same for all $\tau$, so one may remove the absolute value and apply this periodicity. Assigning the shift difference to the second variable bounds the change by $V^{\mathrm{ph}}_1|\widehat\alpha-\alpha_\omega^\star|$; shifting the rank variable and assigning it to the first gives $V^{\mathrm{ph}}_0|\widehat\alpha-\alpha_\omega^\star|$. Lemma~\ref{lem:circle-shift-stability} yields
\[
 \left|\int\bar c d(\widehat\pi_{B,\omega}^{\mathbb S^1}-\pi_\omega^{\mathbb S^1})\right|
 \le V^{\mathrm{ph}}_0\epsilon_0+V^{\mathrm{ph}}_1\epsilon_1
       +\min(V^{\mathrm{ph}}_0,V^{\mathrm{ph}}_1)(\epsilon_0+\epsilon_1).
\]

Conditional on all phases, the $N$ point pairs matched by the permutation determined from phases and fixed labels are independent. Each pair has cost in $[0,M_c]$ with conditional mean $\bar c$. Hence the fiber term $E_f=\Cost{\widehat\pi_{B,\omega}}-\int\bar c d\widehat\pi_{B,\omega}^{\mathbb S^1}$ is, conditionally on the phases, a sum of $N$ independent centered terms, each taking values in an interval of length $M_c/N$. Hoeffding's inequality (i) in Appendix~\ref{app:population-rate} with $n=N$, $b_i-a_i=M_c/N$, and $r=M_ct$ gives, conditionally and hence unconditionally, $\Prob\{|E_f|>M_ct\}\le2\exp\{-2(M_ct)^2/(N\cdot M_c^2/N^2)\}=2e^{-2Nt^2}$. As in the proof of Lemma~\ref{lem:population-mixed}, the DKW inequality (iii) gives $\epsilon_0\le t$ and $\epsilon_1\le t$ except with probability at most $4e^{-2Nt^2}$. On the event where these three bounds hold, the display above bounds the phase-plan discrepancy by $\{V^{\mathrm{ph}}_0+V^{\mathrm{ph}}_1+2\min(V^{\mathrm{ph}}_0,V^{\mathrm{ph}}_1)\}t$. Since $\Cost{\pi_\omega}=\int\bar c d\pi_\omega^{\mathbb S^1}$,
\[
 \left\lvert\Cost{\widehat\pi_{B,\omega}}-\Cost{\pi_\omega}\right\rvert
 \le|E_f|+\left|\int\bar c d(\widehat\pi_{B,\omega}^{\mathbb S^1}-\pi_\omega^{\mathbb S^1})\right|\le A^{\mathrm{ph}}t.
\]
This event fails with probability at most $6e^{-2Nt^2}$. All-candidate and post-selection bounds use the same union bound and finite-sequence comparison as Theorem~\ref{thm:population-rate}.
\end{proof}

\subsubsection{Selecting a comparator independently of the data}
The union bound over all candidates controls how far the empirical minimum falls below the population minimum. The opposite error can be bounded using one comparator selected solely from the direction sequence.

\begin{lemma}[A comparator selected independently of the data]\label{lem:independent-comparator}
Consider a candidate sequence drawn independently of the data. Suppose that for each fixed candidate a candidate-independent nonnegative number $r_N(\eta)$ satisfies
\[
 \Prob_{\mathrm{data}}\left\{\Cemp{B,\omega}-\Clift{\omega}>r_N(\eta)\right\}\le\eta,
 \qquad 0<\eta<1
\]
Then, without assuming independence between candidates,
\[
 \Prob\left\{\Cemp{L}-\Clift{L}>r_N(\eta)\right\}\le\eta
\]
Furthermore, suppose candidates are i.i.d. and a measurable candidate set $\mathcal A$ has probability $p=\rho(\mathcal A)>0$ under the slice parameter law and satisfies $\Clift{\omega}\le c_{\mathrm{ref}}+t$ for $\omega\in\mathcal A$. Here $c_{\mathrm{ref}}\in\mathbb R$ and $t\ge0$ are fixed before drawing data and candidates. If the fixed-candidate error bound holds uniformly on $\mathcal A$, then
\begin{equation}
 \Prob\left\{\Cemp{L}>c_{\mathrm{ref}}+t+r_N(\eta)\right\}
 \le(1-p)^L+\eta.
 \label{eq:one-comparator-search}
\end{equation}
\end{lemma}
\begin{proof}
Fix the candidate sequence and use fixed labels to choose one candidate of minimum population cost. Its index is independent of the data, and $\Cemp{L}\le\Cemp{B,\omega_{\ell_*}}$, so the conditional fixed-candidate bound proves the first claim. For the second, select the first candidate in $\mathcal A$. The probability of no such candidate is $(1-p)^L$. Otherwise, even conditional on the candidate sequence, the selected candidate's sampling error exceeds $r_N(\eta)$ with probability at most $\eta$. Add the two bounds. This comparator is used only in the proof; the algorithm still minimizes empirical cost.
\end{proof}

Lemma~\ref{lem:population-mixed} supplies the fixed-candidate bound in Lemma~\ref{lem:independent-comparator} with $r_N(\eta)=s_{N,1}(\eta)\le M_cK_D\sqrt{\log(6/\eta)/(2N)}$.

\subsection{Sufficient sample sizes uniform in dimension}
The next corollary gives an explicit coefficient for the normalized torus cost \(d_{\Tor^D}^2/D\).
Theorem~\ref{thm:population-rate} and Proposition~\ref{prop:general-directions} give the bound for every slice direction.
\begin{corollary}[Dimension-independent sample complexity on the torus]\label{cor:dimension-free-main}
This corollary uses the normalized cost $c=d_{\Tor^D}^2/D$ and $M_c=\pi^2$ from the main text. For each dimension $D\ge1$, let $q_j$ have a positive $C^1$ density $p_j$ with respect to the uniform measure on $\Tor^D$. Suppose the same constants $\Lambda_0,\Lambda_1\ge0$, independent of dimension, satisfy
\(
 \max_{1\le c\le D}\ \sup_{x\in\Tor^D}|\partial_{x_c}\log p_j(x)|\le\Lambda_j\) fot \(j=0,1\).
Here $x_c$ is angular coordinate $c$. Let $\rho$ be any slice parameter law on $\mathcal P_D$. No independence between coordinates is assumed.
Set $K_{\mathrm{tor}}=\sqrt3+64+8\pi^2\Lambda_0\Lambda_1$. Then Assumption~\ref{asm:phase-regularity} holds and $K_D\le K_{\mathrm{tor}}$ in every dimension. Consequently, over the sampling of data and slices in Theorem~\ref{thm:rate},
\begin{equation}
 \E \left[ \left\lvert \Cemp{L}-\Clift{L}\right\rvert \right]
 \le\pi^2K_{\mathrm{tor}}\sqrt{\frac{\log(6L)+1}{2N}}.
 \label{eq:torus-dimension-mean}
\end{equation}
For $\varepsilon>0$, $L\ge1$, and $\delta\in(0,1)$, the condition
\(
 N\ge\frac{\pi^4K_{\mathrm{tor}}^2}{2\varepsilon^2}\log\frac{6L}{\delta}
\)
ensures $\bigl\lvert\Cemp{L}-\Clift{L}\bigr\rvert\le\varepsilon$ with probability at least $1-\delta$. This sufficient sample size is independent of $D$.
\end{corollary}
For the LRWG mixtures in Appendix~\ref{app:synthetic-data-generation-constants}, the density condition holds if the independent coordinate noise in each group $j$ has a fixed standard deviation $\sigma_j>0$ across dimensions. Given the mixture component and the low-rank latent variable, the joint density is a product of translates of the one-dimensional wrapped Gaussian density $w_{\sigma_j}$. Averaging these products over the component and latent variable preserves the bound $|\partial_{x_c}\log p_j(x)|\le\|(\log w_{\sigma_j})'\|_\infty$ in every coordinate. The right-hand side is finite because $w_{\sigma_j}$ is smooth and positive on the circle, and it is independent of dimension.

The density condition bounds the absolute rate of change of the log density in each angular coordinate by a common constant. Densities may vary with dimension. The sharper coefficient is
\begin{equation}
 K_D\le\sqrt3+\frac{64}{D}+8\pi^2\Lambda_0\Lambda_1
 \label{eq:torus-dimension-constant}.
\end{equation}
Proposition~\ref{prop:general-directions} gives this bound for any slice parameter law on \(\mathcal P_D\), including the random-walk law used in the experiments.

The constants in this sufficient condition need not give a useful error radius at the experimental sample sizes. For the setting $\sigma_0=\sigma_1=0.08$ in Appendix~\ref{app:synthetic-data-generation-constants}, $\|(\log w_{0.08})'\|_\infty$ is about $4.9\times10^2$, and using this value for $\Lambda_0,\Lambda_1$ gives $K_{\mathrm{tor}}>10^7$. Since $\log(6L/\delta)>1$, the error radius $\pi^2K_{\mathrm{tor}}\sqrt{\log(6L/\delta)/(2N)}$ exceeds the maximum cost $\pi^2$ for $N\le16384$. The same holds with the coefficient in \eqref{eq:torus-dimension-constant}.

\subsection{Variation and sampling error for general integer directions}\label{app2:general-directions}
Corollary~\ref{cor:dimension-free-main} requires regularity bounds valid for dependent coordinates and slices mixing several coordinates. We bound $V_{\mathbf m}$ for every direction $\mathbf m\in\mathcal P_D$. Decomposing cost into coordinatewise terms and bounding each coordinate's conditional distribution as the phase changes avoids any need for coordinate independence. The random-walk slice parameter law assigns positive probability to every primitive direction, so $\bar A$ is a supremum over all such directions. The following uniform bounds apply to any slice parameter law, including the one used in the experiments.

For a direction $\mathbf m$ and coordinate $c$ with $\mathbf m\ne e_c$, the set
\[
 \mathcal V_c(\mathbf m)=\{v\in\mathbb R^D:\ v_c=0,\ \mathbf m^\top v=1\}
\]
is nonempty: $\mathbf m$ has a nonzero entry $m_{c''}$ with $c''\ne c$, so $v=e_{c''}/m_{c''}$ belongs to it. Translation $x\mapsto x+tv$ with $v\in\mathcal V_c(\mathbf m)$ changes the phase by $t$ while keeping coordinate $c$ fixed. For the density $p_j$ of group $j$, define
\[
 \Lambda_{j,c}(\mathbf m)=\inf_{v\in\mathcal V_c(\mathbf m)}\sup_{x\in\Tor^D}|v^\top\nabla\log p_j(x)|,\qquad
 \Lambda_j=\max_{1\le c\le D}\sup_{x\in\Tor^D}|\partial_c\log p_j(x)|
\]
Choosing $v=e_{c''}/m_{c''}$ gives $\Lambda_{j,c}(\mathbf m)\le\Lambda_j$. The constants assumed in Corollary~\ref{cor:dimension-free-main} are upper bounds on these $\Lambda_j$; the bounds below are nondecreasing in $\Lambda_0,\Lambda_1$ and hence remain valid with those constants.

\begin{proposition}[Variation and sampling error for general integer directions]\label{prop:general-directions}
Suppose $q_0,q_1$ on $\Tor^D$ have positive $C^1$ densities $p_0,p_1$, without assuming coordinate independence. For a direction $\mathbf m\in\mathcal P_D$, let $I(\mathbf m)$ be the set of coordinates $c$ such that $x_c$ and $s_{\mathbf m}(x)$ are dependent under both $x\sim q_j$, $j=0,1$, and $\mathbf m\ne e_c$. Then $s_{\mathbf m}$ satisfies (R1) and (R2), and
\[
 V_{\mathbf m}\le16\pi^2 \mathbf 1[\mathbf m\in\{e_1,\ldots,e_D\}]+2\pi^4\sum_{c\in I(\mathbf m)}\Lambda_{0,c}(\mathbf m)\Lambda_{1,c}(\mathbf m)
 \le16\pi^2+2\pi^4\Lambda_0\Lambda_1D
\]
Consequently, for any slice parameter law, it holds that
\(
 \bar A\le M_c\left(\sqrt3+\frac{64}{D}+8\pi^2\Lambda_0\Lambda_1\right)
\).
\end{proposition}
\begin{proof}
Let $f(w)=\dc(w,0)^2$, so $c(x,y)=\sum_{k=1}^D f(x_k-y_k)$. The cost is additive, and the population lift couples the two endpoints independently given their phases. Thus the conditional mean cost decomposes into coordinatewise terms,
\[
 \bar c_{\mathbf m}(u,v)=\sum_{c=1}^Dh_c(u,v),\qquad
 h_c(u,v)=\iint f(x-y) \lambda^0_c(dx\mid u) \lambda^1_c(dy\mid v)
\]
where $\lambda^j_c(\cdot\mid u)$ is the conditional law of coordinate $c$ in group $j$ given $s_{\mathbf m}=u$. This decomposition does not use coordinate independence. If $x_c$ and $s_{\mathbf m}(x)$ are independent under either $q_j$, $h_c$ depends on $u$ alone or $v$ alone and contributes no mixed variation. For coordinate $r$ when $\mathbf m=e_r$, $\lambda^j_r(\cdot\mid u)=\delta_u$ and $h_r(u,v)=f(u-v)$. The periodic distributional second derivative of $f$ is $2 dw-4\pi\delta_\pi$ over one period, so the mixed variation of $f(u-v)$ is $2(2\pi)^2+4\pi(2\pi)=16\pi^2$. For a coordinate direction the phase density is a positive continuous marginal of $p_j$, so (R1) holds.

We now bound the phase derivative of the conditional distribution for any coordinate $c$ with $\mathbf m\ne e_c$. For a noncoordinate direction every $c$ satisfies this condition, including when $I(\mathbf m)=\varnothing$. For continuous $g$, let $\phi[g](x_c,u)$ denote the density of the pushforward of $g(x) dx$ under $F_c(x)=(x_c,s_{\mathbf m}(x))$. Since $\mathbf m\ne e_c$, $F_c:\Tor^D\to\Tor^2$ is a submersion; $\phi[g]$ is continuous and $|\phi[g]|\le\phi[|g|]$. Fix $v\in\mathcal V_c(\mathbf m)$ and set $T_t(x)=x+tv$. This preserves Lebesgue measure and satisfies $F_c(T_tx)=F_c(x)+(0,t)$, giving $\phi[g\circ T_t](x_c,u)=\phi[g](x_c,u+t)$. Differentiating at $t=0$ yields
\[
 \partial_u\phi[p_j]=\phi[v^\top\nabla p_j]
\]
The function $P_j(u)=\int_0^{2\pi}\phi[p_j](x,u) dx$, proportional to the phase density, likewise satisfies $P_j'=\int\phi[v^\top\nabla p_j] dx$ and is continuous with $P_j(u)\ge(2\pi)^{D-1}\min p_j>0$. Thus (R1) holds. Set $\lambda^j_c(x\mid u)=\phi[p_j](x,u)/P_j(u)$ and
$B_j(v)=\sup_x|v^\top\nabla\log p_j(x)|$, 
and $a_j(t,u)=\E_j[v^\top\nabla\log p_j(x)\mid x_c=t,\ s_{\mathbf m}(x)=u]$. The derivative formula becomes
\[
 \partial_u\lambda^j_c(x\mid u)
 =\lambda^j_c(x\mid u)\{a_j(x,u)-\E_j[a_j(x_c,u)\mid s_{\mathbf m}=u]\}
\]
Since $|a_j|\le B_j(v)$, Cauchy--Schwarz gives
\[
 \int_0^{2\pi}|\partial_u\lambda^j_c(x\mid u)| dx
 \le\sqrt{\operatorname{Var}_j(a_j(x_c,u)\mid s_{\mathbf m}=u)}
 \le B_j(v).
\]
Taking the infimum over $v$ replaces the right-hand side by $\Lambda_{j,c}(\mathbf m)$.

Both $\lambda^j_c$ and its phase derivative are continuous and bounded on a compact domain, so successive differentiation under the integral gives the continuous mixed partial derivative
\[
 \partial_u\partial_vh_c(u,v)=\iint f(x-y) \partial_u\lambda^0_c(x\mid u) \partial_v\lambda^1_c(y\mid v) dx dy
\]
Because $\int\partial_u\lambda^0_c(x\mid u) dx=0$, replace $f$ by $f-\pi^2/2$. Then $|f-\pi^2/2|\le\pi^2/2$ gives $|\partial_u\partial_vh_c|\le(\pi^2/2)\Lambda_{0,c}(\mathbf m)\Lambda_{1,c}(\mathbf m)$. Hence the mixed variation of $h_c$ is at most $(2\pi)^2(\pi^2/2)\Lambda_{0,c}(\mathbf m)\Lambda_{1,c}(\mathbf m)=2\pi^4\Lambda_{0,c}(\mathbf m)\Lambda_{1,c}(\mathbf m)$.

The function $\bar c_{\mathbf m}=\sum_ch_c$ is continuous, and the measure in \eqref{eq:mixed-variation} is the sum of the measures for its terms. Thus (R2) holds and mixed variation is bounded by the sum over coordinates. The second inequality follows from $|I(\mathbf m)|\le D$, or $|I(\mathbf m)|\le D-1$ for a coordinate direction. Since $\bar c_{\mathbf m}\in[0,M_c]$, $A_{\mathbf m}\le\sqrt3M_c+4V_{\mathbf m}$; using $M_c=D\pi^2$ gives the bound on $\bar A/M_c$.
\end{proof}
For product distributions, coordinates outside the support of $\mathbf m$ are independent of the phase and do not belong to $I(\mathbf m)$. For nonproduct distributions, such coordinates can contribute through phase dependence, and $V_{\mathbf m}$ can grow proportionally to $D$; division by $M_c=D\pi^2$ removes this dependence from the bound.

\subsection{Phasewise variation of spherical circular slices}\label{app2:sphere-mixed}
On the sphere, controlling changes in cost and conditional distributions along rotations within the frame plane bounds sampling error through phasewise variation. This yields the spherical coefficient in Theorem~\ref{thm:rate} under its log-density gradient bound. On $\Sph^{D-1}$ ($D\ge3$), let $c=d^2$ and $M_c=\pi^2$. Fix an orthonormal two-column frame $U$ and phase $u=\arg(s_U(x))$, excluding the null set $U^\top x=0$. Here and in subsequent proofs using these coordinates, $U$ specifies the slice and $\mathbf{z}$ the fiber coordinate. Write $e(u)=U(\cos u,\sin u)^\top$ and parameterize points by
\[
 \begin{aligned}
 x(\mathbf{z},u)=r e(u)+\sqrt{1-r^2} \xi,&& \mathbf{z}=(r,\xi),&&
 r=\|U^\top x\|\in(0,1],&& \xi\in\Sph^{D-1}\cap U^\perp
 \end{aligned}
\]
with arbitrary $\xi$ on the null set $r=1$. Rotation $R_\theta$ by angle $\theta$ in the plane spanned by $U$, fixing $U^\perp$, is an isometry satisfying $R_\theta x(\mathbf{z},u)=x(\mathbf{z},u+\theta)$. Under uniform probability measure, phase is uniform and independent of $\mathbf{z}$.
Write $\gamma$ for the law of $\mathbf{z}$.

Suppose $q_j$, $j=0,1$, have positive $C^1$ densities $p_j$ relative to uniform measure. The phase density relative to $du/2\pi$ is $Z_j(u)=\int p_j(x(\mathbf{z},u)) \gamma(d\mathbf{z})$, and the conditional fiber-coordinate density given phase $u$, relative to $\gamma$, is
\(
 \varsigma^j_u(\mathbf{z})=\frac{p_j(x(\mathbf{z},u))}{Z_j(u)}.
\)
Define the total-variation length of the conditional fiber law by
\(
 T_j=\int_0^{2\pi}  \int|\partial_u\varsigma^j_u(\mathbf{z})| \gamma(d\mathbf{z}) du.
\)

\begin{proposition}[Variation and sampling error of spherical circular slices]\label{prop:sphere-mixed}
In the above setup, the slice associated with $U$ satisfies (R1), and its conditional mean cost satisfies the continuity and absolute-continuity conditions of Lemma~\ref{lem:population-first-variation}. With $d_j=4+T_j/2$, the coefficient in Lemma~\ref{lem:population-first-variation} satisfies
\(
 A_U^{\mathrm{ph}}\le\pi^2\{1+d_0+d_1+2\min(d_0,d_1)\}.
\)
\end{proposition}
\begin{proof}
The phase densities $Z_j$ are positive and continuous, giving (R1).

By rotational isometry, $d(x(\mathbf{z},u),x(\mathbf{z}',v))=d(x(\mathbf{z},u-v),x(\mathbf{z}',0))$. Setting $\varphi_{\mathbf{z},\mathbf{z}'}(w)=d(x(\mathbf{z},w),x(\mathbf{z}',0))^2$ gives
\[
 \bar c(u,v)=\iint\varphi_{\mathbf{z},\mathbf{z}'}(u-v) \varsigma^0_u(\mathbf{z}) \varsigma^1_v(\mathbf{z}') \gamma(d\mathbf{z}) \gamma(d\mathbf{z}').
\]
Dominated convergence makes $\bar c$ continuous. Since $p_j$ is positive and $C^1$ on the sphere, $p_j(x(\mathbf{z},u))$ and its phase derivative $r\langle\nabla p_j(x(\mathbf{z},u)),e'(u)\rangle$ extend continuously to the compact set $[0,1]\times(\Sph^{D-1}\cap U^\perp)\times\Sph^1$, which includes $r=0$. Hence $Z_j$ is $C^1$ with $Z_j\ge\min p_j>0$, and $\varsigma^j_u$ and its phase derivative are bounded and continuous, with $\int\partial_u\varsigma^j_u d\gamma=0$. The curve $u\mapsto x(\mathbf{z},u)$ has speed $r$. Since distance is 1-Lipschitz and $d\le\pi$, we have $|\partial_u d(x(\mathbf{z},u),y)^2|\le2\pi r$ almost everywhere for every fixed $y$.

For phasewise variation, $\bar c$ is periodic in both phases. Moving the first phase gives a point-motion derivative at most $2\pi\E[r\mid u]\le2\pi$. The conditional density derivative integrates to zero, allowing subtraction of $\pi^2/2$ from the cost in that term. A bound on first-phase variation uniform in the second phase is therefore
\[
 g_0(u)=2\pi+\frac{\pi^2}{2}\int|\partial_u\varsigma^0_u| d\gamma.
\]
Similarly for the second phase, $V^{\mathrm{ph}}_j=\int g_j\le4\pi^2+(\pi^2/2)T_j=\pi^2d_j$ in Lemma~\ref{lem:population-first-variation}. The cost is Lipschitz in each phase and the density is $C^1$, giving the lemma's absolute continuity and integrated bounds.

\end{proof}

\paragraph{Proof of Theorem~\ref{thm:rate}.}
On the torus, Proposition~\ref{prop:general-directions} and Theorem~\ref{thm:population-rate} give the dimension-independent coefficient \(K_{\mathrm{tor}}=\sqrt{3}+64+8\pi^2\Lambda^2\) for the normalized cost \(d_{\Tor^D}^2/D\).

On the sphere, first suppose that \(D\geq3\) and fix a frame \(U\).
Changing the phase by rotation moves each point at speed at most one, so the derivative of \(\log p_j\) along the rotation is bounded in absolute value by \(\Lambda\).
The logarithmic derivative of the fiber normalizing factor \(Z_j(u)\) is a conditional average of the same derivative and satisfies the same bound.
Thus \(\varsigma^j_u=p_j/Z_j(u)\) in fiber coordinates satisfies \(\lvert\partial_u\log\varsigma^j_u\rvert\leq2\Lambda\).
Integrating \(\lvert\partial_u\varsigma^j_u\rvert\leq2\Lambda\varsigma^j_u\) over the fiber and one full period gives \(T_j\leq4\pi\Lambda\), uniformly in \(U\) and \(D\).
Proposition~\ref{prop:sphere-mixed} and Lemma~\ref{lem:population-first-variation} then give \(K_{\mathrm{sph}}=17+8\pi\Lambda\).
For \(D=2\), each slice is a circle isometry, and the conditional mean cost \(\dc(u,v)^2\) is \(2\pi\)-Lipschitz in each phase.
Lemma~\ref{lem:population-first-variation} gives the coefficient \(17\) in this case.

Take \(K=\max\{K_{\mathrm{tor}},K_{\mathrm{sph}}\}\).
With \(M_c=\pi^2\) in both geometries, a union bound over the \(L\) sampled slices and comparison of the two minima give the high-probability bound with radius \(\pi^2K\sqrt{\log(6L/\delta)/(2N)}\).
The tail integration above with \(a=\pi^2K/\sqrt{2N}\) gives \eqref{eq:selected-population-mean}.

\section{Candidate Search and the Gap to OT Cost}
\label{app:energy-metricity-limit}

Under the assumptions of Section~\ref{sec:finite-budget-theory}, a slice can realize an empirical OT optimizer on a finite batch. How close can a search with a limited number of candidates come to its cost? As batches grow, how close can the selected cost come to population OT? Appendix~\ref{subsec:normalized-finite-batch-excess} examines the search budget for a fixed batch, and Appendix~\ref{app2:gap-overview} examines the approximation gap at the population level.

\subsection{Finite-search and candidate-class gaps}
\label{subsec:normalized-finite-batch-excess}
For repeated draws on the same batch, the budget depends on the probability that one draw meets the target cost. We express the required number of candidates in terms of this probability, then use a uniform torus to quantify how rare low-cost draws can be.

For a fixed batch \(B\), the expected cost
\(C^{\mathrm{unif}}(B)=N^{-2}\sum_{i,j}d_{\mathcal M}(x_i,y_j)^2\) of a uniformly random
one-to-one coupling is the average of the permutation-coupling costs, so
\(\Delta_B=C^{\mathrm{unif}}(B)-C^\star(B)\ge0\).
If \(\Delta_B=0\), equality with the minimum makes every permutation coupling,
and hence every feasible coupling by Birkhoff--von Neumann, optimal. We therefore
assume \(\Delta_B>0\) when using the normalized gap and define
\(R_B(\widehat\pi_B):=\bigl(C(\widehat\pi_B)-C^\star(B)\bigr)/\Delta_B\).
Here \(R_B=0\) corresponds to the exact empirical-OT cost and \(R_B=1\) to
the random-pairing expectation; values above one are retained.

Fix a measurable circular OT rule, including its tie rule, that returns a
feasible coupling. Let \(\mathcal Z\) be the rule's auxiliary-randomness space
(a singleton when the rule is deterministic), and set
\(\widetilde\Omega_{\mathcal M}=\Omega_{\mathcal M}\times\mathcal Z\). Let
\(\varrho\) be their joint law on \(\widetilde\Omega_{\mathcal M}\), with
\(\Omega_{\mathcal M}\)-marginal \(\rho_{\mathcal M}\). For
\(\widetilde\omega\sim\varrho\), let
\(\widehat\pi_{B,\widetilde\omega}\) denote the resulting candidate. Independent
draws from \(\varrho\) make the candidates conditionally i.i.d. given \(B\).
Let $\varepsilon_R\ge0$ be a normalized cost-gap tolerance and, suppressing solver dependence, define
\[
 p_{B,\varrho}(\varepsilon_R)=\mathbb P_\varrho
 \{R_B(\widehat\pi_{B,\widetilde\omega})\le\varepsilon_R\mid B\},
 \qquad
 C^{\infty}(B,\varrho)
 =\operatorname*{ess inf}_{\widetilde\omega\sim\varrho}
 C(\widehat\pi_{B,\widetilde\omega}).
\]
For fixed \(B\), couple all budgets through one infinite sequence of i.i.d. draws from \(\varrho\), and let \(\widehat\pi_{B,\min,L}\) minimize \(C\) over its first \(L\)
candidates; any measurable outer tie rule gives the same selected cost. Under the \texttt{GeoSliM} rule, with deterministic exact circular OT and the first minimizer in sampled order, \(\widehat\pi_{B,\min,L}\) is the output \(\widehat\pi_L\) of Section~\ref{transport-plan-construction}.

\begin{proposition}[Finite-search convergence and calibration]
\label{prop:best-of-l-law}
As \(L\to\infty\),
\[
 C(\widehat\pi_{B,\min,L})\downarrow C^{\infty}(B,\varrho)\quad\text{a.s.},
 \qquad
 \mathbb E[C(\widehat\pi_{B,\min,L})\mid B]
 \downarrow C^{\infty}(B,\varrho).
\]
For finite \(L\ge1\) and \(\varepsilon_R\ge0\), the exact calibration identity is
\(\mathbb P\{R_B(\widehat\pi_{B,\min,L})\le\varepsilon_R\mid B\}
=1-\{1-p_{B,\varrho}(\varepsilon_R)\}^{L}\).
\end{proposition}

\begin{proof}
For every \(\epsilon>0\), the definition of the essential infimum gives
positive probability to a cost at most
\(C^{\infty}(B,\varrho)+\epsilon\), so independence makes the probability that
all first \(L\) costs exceed this level decay geometrically. The prefix minimum
is nonincreasing and lies above the essential infimum almost surely; rational
\(\epsilon>0\) therefore give the almost-sure limit. Feasible-coupling costs
are bounded by \(\max_{i,j}d_{\mathcal M}(x_i,y_j)^2\), so bounded convergence
gives the conditional-mean limit. Taking the complement of the event that all
\(L\) candidates have \(R_B>\varepsilon_R\) gives the calibration identity.
\end{proof}

Both terms in the following decomposition are nonnegative almost surely:
\[
 C(\widehat\pi_{B,\min,L})-C^\star(B)
 =\underbrace{C(\widehat\pi_{B,\min,L})-C^{\infty}(B,\varrho)}
 _{\text{finite-search gap}}
 +\underbrace{C^{\infty}(B,\varrho)-C^\star(B)}
 _{\text{candidate-class gap}}.
\]
The first vanishes almost surely and in conditional mean as \(L\to\infty\);
the second is the gap that remains under the fixed slice parameter law and solver even with infinitely many candidates.

\paragraph{Complexity and required candidate probability.}\label{complexity}
A dense sphere or torus cost matrix takes $O(N^2D)$ time; including exact assignment gives $O(N^2D+N^3)$, and including $T$ Sinkhorn iterations gives $O(N^2(D+T))$ \citep{chewi2019matching,cuturi2013sinkhorn}. Exact circular OT for $N$ equal-weight points takes $O(N\log N)$ \citep{delon2010circle}. The fixed-parameter approximate solver in Appendix~\ref{app:coarse-refine-circle-ot} has the same order, so one candidate, including projection and original-cost scoring, takes $O(N(D+\log N))$.
On a fixed batch class, assume $p_{B,\varrho}(\varepsilon_R)\ge\underline p_{\varepsilon_R}>0$ and a uniform per-candidate complexity constant. Since $(1-\underline p_{\varepsilon_R})^L\le e^{-L\underline p_{\varepsilon_R}}$, Proposition~\ref{prop:best-of-l-law} gives, for $0<\eta<1$,
\[
 L=\left\lceil\frac{\log(1/\eta)}{\underline p_{\varepsilon_R}}\right\rceil,
 \qquad
 \Prob\{R_B(\widehat\pi_{B,\min,L})\le\varepsilon_R\mid B\}\ge1-\eta
\]
with total time $O \left(N(D+\log N)\{1+\log(1/\eta)/\underline p_{\varepsilon_R}\}\right)$. A sufficient condition for asymptotically smaller cost than matrix construction is $(D+\log N)\{1+\log(1/\eta)/\underline p_{\varepsilon_R}\}=o(ND)$; in particular, in fixed dimension, $L=o(N/\log N)$ suffices. A probability lower bound uniform over the batch class is an additional assumption, not a consequence of finite-batch realizability alone.

As the batch grows, how many candidates can it take to find one with low cost? The following example sets a threshold on the unnormalized cost $c(x,y)=\sum_{k=1}^D\dc(x_k,y_k)^2$ and takes the success probability over both batches and directions.
\begin{proposition}[Probability of low-cost candidates on the uniform torus]\label{sp:prop-torus-uniform}
Draw two independent batches of $N$ i.i.d.\ uniform points on $\Tor^D$, $D\ge2$, and choose directions from $\mathcal P_D$ independently of the data. If each candidate permutation depends only on its direction's phases and fixed labels, then for every $N,L\ge1$,
\[
 \Prob\left\{\Cemp{L}\le(D-1)\pi^2/6\right\}\le L\exp\{-N(D-1)/18\}.
\]
Consequently, success probability at least a fixed $p\in(0,1)$ requires $L\ge p\exp\{N(D-1)/18\}$.
\end{proposition}
\begin{proof}
Fix $\mathbf m$ and all phases in both groups, and choose $c_0$ with $m_{c_0}\ne0$. The conditional law of each point is uniform on a coset of $\ker s_{\mathbf m}$. Projection away from $c_0$ maps this kernel homomorphically onto $\Tor^{D-1}$, so the remaining coordinates are conditionally independent and uniform. The permutation $P$ is phase-determined, so $T_{ic}=\dc(x_{i,c},y_{P(i),c})$ for $c\ne c_0$ are conditionally independent $U[0,\pi]$ variables. Candidate cost is at least $N^{-1}\sum_{i,c\ne c_0}T_{ic}^2$, with $\E T_{ic}^2=\pi^2/3$ and $0\le T_{ic}^2\le\pi^2$. Hoeffding bounds the probability that this average is at most $(D-1)\pi^2/6$ by $e^{-N(D-1)/18}$. Integrate over directions and phases and take a union bound over $L$ candidates.
\end{proof}

\subsection{Candidate search and the gap to true OT cost}\label{app2:gap-overview}\label{subsec:theory-candidates}
Section~\ref{sec:theory-additions} controls the discrepancy between the selected empirical cost and the minimum population cost over the same directions. To compare with true OT, we separate the search error that decreases with more candidates from the approximation gap that can remain even for the best population candidate. The output-cost gap decomposes as
\begin{equation}
 \begin{aligned}
 \Cemp{L}-C_\star
 &=\underbrace{\left(\Cemp{L}-\Clift{L}\right)}_{\text{sampling error}}\\
 &\quad+\underbrace{\left(\Clift{L}-\Cbest\right)}_{\text{slice-candidate error}}
       +\underbrace{\left(\Cbest-C_\star\right)}_{\text{approximation gap}}.
 \end{aligned}
 \label{eq:sample-population-gap}
\end{equation}
The first term can be negative; Theorem~\ref{thm:rate} bounds its expected absolute value. The second is finite-candidate search error, and the third is an approximation gap that can persist when the slice family and slice parameter law are fixed. For population-candidate costs, these two terms correspond to the finite-search gap and the candidate-class gap for a fixed batch in Appendix~\ref{subsec:normalized-finite-batch-excess}. In the finite-batch realizability result of Section~\ref{sec:finite-budget-theory}, the probability of drawing a suitable slice may depend on the batch and on $N$, consistently with a persistent population approximation gap.
Write $G_\infty=\Cbest-C_\star\ge0$ for the approximation gap. Let $p_\varepsilon=\rho\{\omega:\Clift{\omega}-C_\star\le\varepsilon\}$ be the probability that one population candidate has OT-cost gap at most $\varepsilon\ge0$. Independence gives
\begin{equation}
 \Prob\left\{\Clift{L}-C_\star>\varepsilon\right\}=(1-p_\varepsilon)^L
 \label{eq:population-ot-gap-main}
\end{equation}
Unlike the fixed-batch probability $p_{B,\varrho}$, this concerns exact population candidates. If $G_\infty>\varepsilon$, then $p_\varepsilon=0$; increasing the candidate count cannot reach a population candidate with the prescribed OT-cost gap.

\paragraph{Finite-sample output cost.}
Under Theorem~\ref{thm:rate}, set $r_N(\delta)=M_cK\sqrt{\log(6/\delta)/(2N)}$. For $\delta\in(0,1)$,
\begin{equation}
 \Prob\left\{\Cemp{L}-C_\star>\varepsilon+r_N(\delta)\right\}
 \le(1-p_\varepsilon)^L+\delta
 \label{eq:empirical-ot-gap-main}
\end{equation}
For $p_\varepsilon>0$, apply Lemma~\ref{lem:independent-comparator} with $\mathcal A=\{\omega:\Clift{\omega}-C_\star\le\varepsilon\}$, $c_{\mathrm{ref}}=C_\star$, and $t=\varepsilon$. For $p_\varepsilon=0$, the right-hand side is at least $1$. When a good population candidate is drawn, one may choose it as a comparator without observing the data. Thus a single-candidate sampling error suffices for the upper bound, and $r_N$ does not involve $L$.

\paragraph{Expected cost.}
Let $\bar\pi_{N,L}:=\E[\widehat\pi_L]\in\Pi(q_0,q_1)$ average empirical outputs over batches and slices. Outside the event in \eqref{eq:empirical-ot-gap-main}, the cost gap is at most $\varepsilon+r_N(\delta)$; for every realization, $\Cemp{L}-C_\star\le M_c$. Taking expectation over data and slices gives
\begin{equation}
 \begin{aligned}
 \Cost{\bar\pi_{N,L}}-C_\star
 &=\E\left[\Cemp{L}\right]-C_\star\le\varepsilon+r_N(\delta)+M_c\{(1-p_\varepsilon)^L+\delta\}
 \end{aligned}
 \label{eq:expected-ot-gap-app}
\end{equation}
For the normalized torus cost in the main text, divide the cost gap by $D$.

\begin{proposition}[Slice-candidate error]\label{prop:search-rate}
Let $F(t)=\rho\{\omega:\Cost{\pi_\omega}-\Cbest\le t\}$. For every $t\ge0$,
\[
 \Prob\left\{\Clift{L}-\Cbest>t\right\}=(1-F(t))^L.
\]
Under Theorem~\ref{thm:population-rate}, for a fixed distribution pair and a fixed slice parameter law, $L_N\to\infty$ and $\log L_N=o(N)$ imply $\Cemp{L_N}\to\Cbest$ in probability.
\end{proposition}
\begin{proof}
The search-probability formula is the independent-draw identity with single-candidate success probability $F(t)$. The essential-infimum definition gives $F(t)>0$ for every $t>0$, so $\Clift{L_N}\to\Cbest$ in probability. Set $\delta_N=e^{-\sqrt N}$ in Theorem~\ref{thm:population-rate}. Since $\log L_N=o(N)$, $s_{N,L_N}(\delta_N)\to0$, proving the claim.
\end{proof}
Combining \eqref{eq:sample-population-gap} and Theorem~\ref{thm:population-rate}, with $s=s_{N,L}(\delta)$, gives, with probability at least $1-\delta-(1-F(t))^L$,
\begin{equation}
 G_\infty-s\le\Cemp{L}-C_\star\le G_\infty+s+t
 \label{eq:gap-total}
\end{equation}
The lower bound alone holds with probability at least $1-\delta$. For the upper bound alone, when $F(t)>0$, apply Lemma~\ref{lem:independent-comparator} to $\mathcal A=\{\omega:\Clift{\omega}-\Cbest\le t\}$, giving a candidate-count-independent sampling error. If $F(t)=0$, the following bound is trivial because its right-hand side is at least one:
\[
 \Prob\left\{\Cemp{L}-C_\star>G_\infty+t+s_{N,1}(\delta)\right\}
 \le(1-F(t))^L+\delta
\]
For example, the additional condition $F(t)\ge c t^\alpha$ for $0<t\le t_0$, with $c,\alpha,t_0>0$, makes $L\ge(c t^\alpha)^{-1}\log(1/\eta)$ sufficient for search failure at most $\eta$. This is extra information about the distribution pair and the slice parameter law, not a consequence of dimension-uniform sampling error alone.

\paragraph{A uniform-torus example.}
Can the approximation gap in \eqref{eq:sample-population-gap} be strictly positive? Take identical uniform laws, so that true OT costs zero. The two orders of limits show how a positive population gap is compatible with finite-batch realizability in Section~\ref{sec:finite-budget-theory}.
\begin{proposition}[Population cost and order of limits on the uniform torus]\label{prop:unif-torus-source}\label{prop:uniform-source-gain}
Let $D\ge2$, let $q_0$ be uniform on $\Tor^D$, and let $q_1$ be any Borel probability measure. With the unnormalized cost, a conditional-product population candidate can improve on the independent cost $D\pi^2/3$ by at most one coordinate's contribution, $\pi^2/3$.

Now take $q_1=q_0$. Draw two independent batches of $N$ i.i.d.\ points each and, independently of the data, draw i.i.d.\ primitive directions from a fixed full-support law. With exact circular OT, the selected empirical cost $C_{N,L}=\Cemp{L}$ satisfies
\[
 \lim_{N\to\infty}\lim_{L\to\infty}\E C_{N,L}=0,\qquad
 \lim_{L\to\infty}\lim_{N\to\infty}\E C_{N,L}=(D-1)\pi^2/3 .
\]
\end{proposition}
\begin{proof}
For a noncoordinate direction, the conditional source law at a given phase is Haar probability on a coset of $\ker s_{\mathbf m}$. The kernel projects onto every coordinate circle because another coordinate with a nonzero coefficient can be adjusted to preserve the phase. Each conditional coordinate marginal is therefore uniform, giving expected cost $\pi^2/3$ per coordinate under the conditional-product lift. For $e_r$, only coordinate $r$ changes to the circular OT cost $W_{2,\Sph^1}^2(U_\circ,q_{1,r})$, where $U_\circ$ is uniform on the circle and $q_{1,r}$ is the target marginal. If every coordinate direction has positive mass, the one minimizing this circular cost attains the best population cost.

With both laws uniform and $N$ fixed, the rational-independence condition of Theorem~\ref{thm:idealized-reachability} holds almost surely because each of the countably many nontrivial integer relations has probability zero. Thus as $L\to\infty$ the search almost surely attains empirical OT, whose cost tends to zero as $N\to\infty$ by $W_2$ convergence of both empirical laws. Conversely, at fixed $L$, Theorem~\ref{thm:rate} gives $L^1$ convergence to the minimum population cost over those directions. As $L$ grows, a coordinate direction is eventually drawn almost surely and attains the minimum $(D-1)\pi^2/3$. All costs are bounded by $D\pi^2$, so expectations pass through the limits.
\end{proof}

\section{Additional Experimental Results}\label{app:additional-experimental-results}
The following subsections give experiment-specific conditions and results for Section~\ref{experiment}. Shared settings, metrics, and data construction are in Appendix~\ref{sec:implementation-approximations-used-in-experiments}.

\subsection{Real-data protocols and fixed-training-budget results}
\label{app:real-data-details}

This subsection evaluates whether the learned-flow comparison extends to two
real-data geometries. All methods use batch size \(1024\), a
\(500{,}000\)-step training ceiling, and validation \(W_2\) for checkpoint
selection; \texttt{GeoSliM-RCFM} uses \(L=512\). All 20
method--seed runs in Table~\ref{tab:realdata-torus-results} reached the step ceiling and completed final evaluation; none triggered early stopping.
Elapsed time is treated as an outcome rather than a matched resource.
Data splits and preprocessing are in Appendix~\ref{app:real-data-preprocessing}, definitions of coord-sNLL and empirical $W_2$ in Appendix~\ref{app:evaluation-metrics}, and Sinkhorn settings in Appendix~\ref{exact-reference-coupling-diagnostics}.

\begin{table}[!htb]
\centering
\small
\setlength{\tabcolsep}{3.5pt}
\renewcommand{\arraystretch}{0.9}
\caption{Real-data learned-flow results.
All Sinkhorn rows use \(\varepsilon=0.05\) and \(T=200\). Both tasks use five
paired seeds; values are means \(\pm\) sample standard deviations.
Validation/test \(W_2\) use 901/923 samples on
SidechainNet and 2048/1900 samples on AG News/BGE; SidechainNet test coord-sNLL uses a
762-sample evaluation, selected as described in Appendix~\ref{app:evaluation-metrics}. Logged time
includes compilation, training, and periodic evaluation through the
minimum-validation-\(W_2\) checkpoint.
For AG News/BGE,
N/A marks its sample-based \(W_2\)-only evaluation. Lower is better; bold marks
the smallest observed mean within each dataset and metric.}
\label{tab:realdata-torus-results}
\resizebox{\linewidth}{!}{\begin{tabular}{llcccccc}
\toprule
Dataset & Method & \(D\) & seeds & Setting & test coord-sNLL & test \(W_2\) & logged time to selected checkpoint (h) \\
\midrule
SidechainNet torsion windows & Hardened Sinkhorn RCFM & \(512\) &
\(5\) & \(\varepsilon=0.05\) &
\(753.64\pm5.68\) & \(34.33\pm0.08\) & \(1.764\pm0.021\) \\
SidechainNet torsion windows & \texttt{GeoSliM-RCFM} & \(512\) &
\(5\) & \(L=512\) &
\(\mathbf{734.76\pm7.55}\) & \(\mathbf{34.09\pm0.13}\) & \(\mathbf{1.213\pm0.008}\) \\
\midrule
AG News/BGE business\(\to\)sports & Hardened Sinkhorn RCFM &
\(1024\) & \(5\) & \(\varepsilon=0.05\) &
N/A & \(0.85533\pm0.00097\) & \(0.706\pm0.007\) \\
AG News/BGE business\(\to\)sports & \texttt{GeoSliM-RCFM} &
\(1024\) & \(5\) & \(L=512\) &
N/A & \(\mathbf{0.85194\pm0.00076}\) & \(\mathbf{0.377\pm0.009}\) \\
\bottomrule
\end{tabular}}
\end{table}

\begin{figure}[!htb]
\centering
\includegraphics[width=0.60\linewidth]{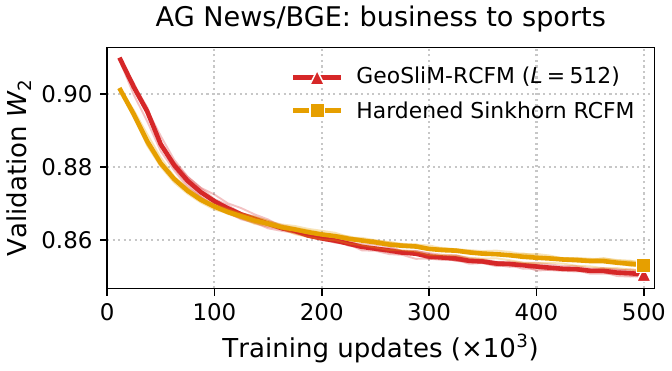}
\caption{AG News/BGE validation $W_2$ against training updates. Thin curves show individual seeds, and thick curves show the five-seed mean at common logged updates. These are the same five seeds as in Figure~\ref{fig:main-agnews-w2}, with update count on the horizontal axis. The mean is lower for hardened Sinkhorn RCFM early in training; at 500,000 updates, it is 0.8507 for \texttt{GeoSliM-RCFM} and 0.8532 for hardened Sinkhorn RCFM.}
\label{fig:app-agnews-w2-updates}
\end{figure}

Figures~\ref{fig:main-sidechainnet-w2} and~\ref{fig:main-agnews-w2} use cumulative training-loop time, with means computed by linear interpolation over the time range shared by all five seeds. Figure~\ref{fig:app-agnews-w2-updates} plots the same runs against update count. The times in Table~\ref{tab:realdata-torus-results} differ from these: they also include compilation and periodic evaluation.

On SidechainNet, \texttt{GeoSliM-RCFM} has lower test coord-sNLL and lower test \(W_2\) than
hardened Sinkhorn RCFM in all five paired seeds. On AG News/BGE, its
test \(W_2\) is also lower in all five seeds;
the paired difference (\texttt{GeoSliM} minus hardened Sinkhorn) is
\(-0.00340\pm0.00126\) (mean \(\pm\) sample SD; seed-level results in Table~\ref{tab:agnews-five-seeds}).
On both tasks, \texttt{GeoSliM-RCFM} reached the selected checkpoint in less logged time than hardened Sinkhorn RCFM for every one of the five paired seeds. These are descriptive, task-specific comparisons under the
shared training-step ceiling. SidechainNet uses a uniform source on $\Tor^{512}$, so a population candidate can reduce endpoint cost by at most $1/512$ of the independent-coupling cost (Proposition~\ref{prop:unif-torus-source}).

\begin{table}[!htb]
\centering
\setlength{\tabcolsep}{4pt}
\begin{tabular}{rrrrrr}
\toprule
Seed & G test \(W_2\) & H test \(W_2\) & \(\Delta\) & Selected updates G / H & Logged hours G / H \\
\midrule
42 & 0.852254 & 0.854870 & -0.002616 &
487,512 / 500,000 & 0.362 / 0.709 \\
43 & 0.852740 & 0.854434 & -0.001694 &
500,000 / 500,000 & 0.377 / 0.703 \\
44 & 0.852288 & 0.856178 & -0.003890 &
500,000 / 500,000 & 0.376 / 0.706 \\
45 & 0.851613 & 0.856561 & -0.004948 &
500,000 / 487,512 & 0.385 / 0.695 \\
46 & 0.850784 & 0.854632 & -0.003848 &
500,000 / 500,000 & 0.383 / 0.715 \\
\bottomrule
\end{tabular}
\caption{AG News/BGE seed-level results. G and H denote \texttt{GeoSliM-RCFM} and
hardened Sinkhorn RCFM; \(\Delta=W_2(\mathrm G)-W_2(\mathrm H)\).
Times cover the same range as in Table~\ref{tab:realdata-torus-results}.\label{tab:agnews-five-seeds}}
\end{table}

\subsection{A100 measurements and batch-size extension}\label{app:a100-coupling-remeasurement}
Figure~\ref{fig:main-coupling-cost} compares six batches per distribution at $D=1024,N=8192$ on the same VM with an NVIDIA A100-SXM4 40 GB GPU and a 2.20 GHz Intel Xeon CPU. \texttt{GeoSliM} uses $L=256$, and hardened Sinkhorn uses $\varepsilon=0.05,T=200$. The regularization parameter $\varepsilon$ is absolute for squared geodesic costs on the sphere and relative to the batch mean cost on the torus. The approximate methods run on the A100. Sphere slices are Haar frames and torus directions follow the random-walk slice parameter law (Appendix~\ref{app:torus-proposal-details}).
SciPy and POT solve on the CPU, using one thread per solver and numerical
library. Exact methods use float64 cost matrices. The environment uses JAX~0.4.30,
SciPy~1.15.3, POT~0.9.7 and OTT-JAX~0.5.0. POT uses an iteration cap of
\(10^{12}\).

\paragraph{Timing and validation.}
Timing starts with float32 endpoint arrays resident on the GPU and ends
with a synchronized GPU permutation. It includes cost construction,
precision conversion, and CPU transfers, assignment and extraction when
required. Data loading, JIT compilation, validation and result I/O are
excluded. For the three approximate methods, we record a first call,
perform another untimed warm-up, and take the median of three timed calls.
For each exact solver, the cost builder is compiled and warmed before one
timed call per batch.
Figure~\ref{fig:main-coupling-cost} reports means and sample standard
deviations across endpoint batches, rather than across technical repeats.
Every reported output passes a permutation check and float64 original-cost
validation. POT additionally passes convergence, marginal, dual
feasibility and primal--dual-gap checks.

At $N=8192$, total construction times were $55.65\pm4.98$ s on the sphere and $58.17\pm4.92$ s on the torus for POT, and $197.56\pm58.66$ s and $237.48\pm46.03$ s for SciPy, respectively. We therefore use POT as the main-text exact reference.
At \(N=8192\), the POT solve alone on the precomputed cost matrices took
\(55.27\pm4.98\) s on the sphere and \(56.64\pm4.92\) s on the torus
(mean \(\pm\) sample SD across six batches), using one CPU thread and
excluding cost construction and device transfers.
Torus \texttt{GeoSliM} gives $R_B=15.07\pm5.82\%$ and $24.66\pm0.28$ ms.

\paragraph{Size extension.}
For larger batches, we generate the 100,000-point pool of each family with the same seed and data-generation procedure as in the \(N=8192\) comparison.
The first 8192 endpoints of each batch are those of the corresponding \(N=8192\) batch; additional
endpoints are drawn without replacement from this pool, excluding
those already selected. Source and target indices are sampled independently.
The larger batches are nested prefixes. This transport-only comparison
combines the original training, validation and test portions of the pool;
it makes no learned-model generalization claim.
The settings \(D,L,\varepsilon,T\) and the slice parameter laws remain fixed.

\begin{figure}[!htb]
\centering
\includegraphics[width=0.86\linewidth]{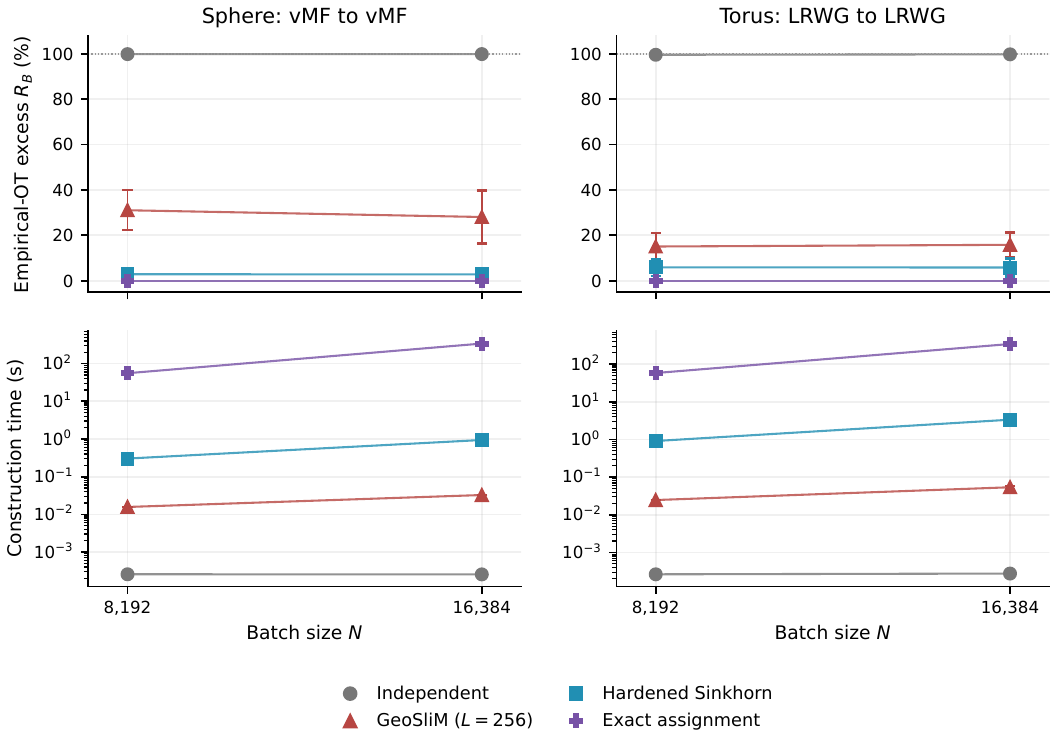}
\caption{Batch-size extension on the same VM with an A100 GPU, with \(D=1024\)
and fixed method settings, including the random-walk slice parameter law
at both sizes. Markers show mean \(\pm\) SD across six batches
per law and size. Top: normalized empirical-OT excess \(R_B\) in percent.
Bottom: coupling-construction time under the same timing boundary as
Figure~\ref{fig:main-coupling-cost}. Lines connect the two measured sizes.
The \(N=16384\) batches contain the
endpoints of the corresponding \(N=8192\) batches as their prefixes.}
\label{fig:a100-coupling-size-extension}
\end{figure}

Sizes were selected by a resource check using preliminary runtime and validation, not endpoint quality. At $N=16384$, six batches per distribution were run; POT took $341.12\pm32.29$ s on the sphere and $343.04\pm42.90$ s on the torus. Torus \texttt{GeoSliM} gave $R_B=15.82\pm5.42\%$ and $53.85\pm5.57$ ms. Figure~\ref{fig:a100-coupling-size-extension} shows the results at both sizes.

\subsection{Coupling objects and feasibility conventions}
\label{exact-reference-coupling-diagnostics}

Coupling-level results use the exact same-batch assignment cost \(C^\star(B)\) as the reference and evaluate \(R_B(\widehat\pi_B)\) on the one-to-one coupling returned by each method. The \texttt{GeoSliM} and same-batch independent baselines return one-to-one couplings.
Hardened Sinkhorn first computes a numerical Sinkhorn plan and then converts it
to a one-to-one coupling by processing rows in decreasing order of their
maximum plan mass and assigning each row to its largest-mass unused target.
Ties between row maxima are resolved by the smaller source index, and ties
between unused target masses by the smaller target index. For a fixed plan,
this conversion is therefore deterministic.
Endpoint cost concerns the feasible returned coupling.

\paragraph{Sinkhorn baselines.}
The Sinkhorn baselines solve entropically regularized OT on the full matrix of
pairwise squared geodesic costs with OTT-JAX \citep{cuturi2022ott}, uniform
marginals, a 200-iteration budget, and \(\varepsilon=0.05\). On the sphere,
\(\varepsilon\) is applied to the unscaled squared geodesic cost matrix; on the
flat torus, OTT-JAX's \texttt{relative\_epsilon} mode sets the regularization
scale relative to the batch mean cost.

For pre-sampled equal-size batches, the independent baseline pairs independently obtained source and target samples at the same batch index.

\subsection{Construction of low-dimensional SidechainNet controls}
\label{app:natural-protein-setup}

\paragraph{Data and batches.}
We use the SidechainNet CASP12 data at 30\% sequence-identity thinning
\citep{king2021sidechainnet} and the chain split described in
Appendix~\ref{app:real-data-preprocessing}.
From the union of validation and test chains, we exclude every Protein Data Bank (PDB) accession
appearing in the training split. This leaves \(3879\) of \(5008\)
chains. PDB accessions are assigned to source or target by the parity of
their lowercase identifier's CRC32 value: even for General and odd for
Pre-Pro. Thus the endpoint pools share no PDB accession; this is not a
separate homology split.

Eligible residues are internal, are neither glycine nor proline, have finite
\((\phi,\psi)\), and have observed central and adjacent residues. A General
residue is not followed by proline, whereas a Pre-Pro residue is. We choose
one eligible residue per chain with a fixed chain-specific seed, giving
\(1925\) General and \(1783\) Pre-Pro angle pairs. Angles are reduced
modulo \(2\pi\). Within each central amino-acid class, the available matched
count is the smaller of the two pool counts; these counts sum to \(1714\).
For each \(N\), we allocate counts proportionally to these capacities,
rounding by largest remainders, and sample without replacement within each
class, independently between endpoints. Hence each batch pair has identical
central amino-acid counts. The five seeds quantify subsampling variability
from fixed pools; the two batch sizes are not independent dataset replications.

\paragraph{Sampling slice directions and constructing controls.}
Each slice direction is drawn independently from the random-walk slice parameter law in
Appendix~\ref{app:torus-proposal-details}, in dimension \(D=2\).
The ideal slice parameter law has full support. Appendix~\ref{app:idealized-reachability-proof} distinguishes the theorem's rational-independence assumption from the finite-precision torsions used here.

All four primary methods draw \(L=128\) candidates and select
the first minimum of the original torus endpoint cost. The control projections are given in Section~\ref{experiment}. The two Gaussian
controls obtain their directions by normalizing independent standard Gaussian vectors in dimensions four
and two, respectively. The
same-slice-direction control uses exactly \texttt{GeoSliM}'s list of slice directions, in the same order, and
rank-matches \(\mathbf m^\top z\) without modulo reduction. Repeated slice
directions remain in the draw list; identical candidates reuse computation
without changing this selection rule. Circular OT evaluates every cyclic
shift exactly.

\section{Experimental Implementation Details}\label{sec:implementation-approximations-used-in-experiments}
This appendix records shared experimental settings, metrics, data construction, and the slice parameter sampler and solver used in the experiments.

\subsection{Reproducibility summary}
\label{app:reproducibility-summary}

The torus \texttt{GeoSliM} runs and the AG News runs use AdamW (learning rate \(10^{-4}\), zero weight decay, gradient-norm cap
10, and no learning-rate schedule). Both training and generation run on an
A100-SXM4 40 GB GPU, with JAX 0.4.30, Flax 0.8.5, Optax 0.2.4, and
Diffrax 0.5.1. All methods on SidechainNet and AG News use five seeds and a common A100 execution environment.
For each spherical slice, we generate a Haar-distributed two-frame by applying Gram--Schmidt orthonormalization to two independent standard Gaussian vectors in \(\mathbb{R}^D\).
Torus \texttt{GeoSliM} training and endpoint cost comparisons use the random-walk slice parameter law (Appendix~\ref{app:torus-proposal-details}). Table~\ref{tab:reproducibility-summary} summarizes the evaluation settings.

\begin{table}[!htb]
\centering
\footnotesize
\setlength{\tabcolsep}{3.5pt}
\renewcommand{\arraystretch}{1.08}
\caption{Protocol and task-scoped evaluation settings for the reported
high-dimensional learned-flow comparisons.}
\label{tab:reproducibility-summary}
\begin{tabularx}{\linewidth}{>{\raggedright\arraybackslash}p{0.15\linewidth}>{\raggedright\arraybackslash}p{0.17\linewidth}>{\raggedright\arraybackslash}X}
\toprule
Scope & Item & Setting \\
\midrule
High-dimensional flow comparisons & Model / computation & MLP vector field with
\(d_{\mathrm{model}}=512\), 6 layers, and fixed learning rate \(10^{-4}\);
training uses bfloat16 mixed precision and gradient checkpointing \\
 & EMA & Exponential moving average of model parameters; target decay \(0.999\). The supplied
implementation applies update-count warm-up and uses EMA parameters for
validation \\
 & Training / early stop & At most \(5\times10^5\) optimizer
updates; beginning with the first validation at a step strictly greater than
\(100{,}000\), stop after five consecutive monitored evaluations fail to
improve the best validation \(W_2\) observed so far \\
 & Checkpoint selection & Independently of the early-stop
counter, select the checkpoint with the lowest recorded validation \(W_2\),
then evaluate held-out metrics at that checkpoint \\
Torus \texttt{GeoSliM} and AG News & Validation trigger & Check only after a completed data pass, at the first pass reaching or crossing each successive \(12{,}500\)-update boundary. Actual starting points are given in the text of this subsection \\
Task-specific & Batch size and seeds & Same-batch torus, SidechainNet, and AG News/BGE use batch size \(1024\) and seeds \(42\)--\(46\) \\
Sphere / torus metrics & ODE integration & Adaptive DOPRI5 with initial step-size hint
\(\lvert dt_0\rvert=1/300\); the number of accepted steps is not fixed. Sphere uses
\(\mathrm{rtol}=\mathrm{atol}=10^{-7}\), and torus uses \(10^{-5}\) \\
Runs reporting coord-sNLL & Score evaluation & Training-time coord-sNLL evaluation is disabled; final reported scores use the full coordinate-Jacobian trace
(\texttt{exact} mode). AG News/BGE reports \(W_2\) only \\
Metric-specific & Held-out sets & LRWG(\(D=1024\)) coord-sNLL uses the
same first 190 held-out targets per seed and method. Canonical same-batch torus
\(W_2\) uses the full \(2000\)-point test split; other \(W_2\) counts are
task-specific and stated with their result \\
\bottomrule
\end{tabularx}
\end{table}

The aggregate retains every scheduled run that either triggers the common
early-stop rule or reaches the \(500{,}000\)-step cap and completes final
evaluation. Among the \texttt{GeoSliM} runs, four of five LRWG runs
and 0 of five SidechainNet runs triggered early stopping; the
remaining runs reached the update cap. The same-batch LRWG independent and hardened Sinkhorn ($\varepsilon=0.05$) runs each stopped early in all five runs. Both terminal states are included.
An early-stop trigger is an operational stopping condition, not a proof of
numerical or statistical convergence.

\paragraph{Validation and checkpoint selection.}
Validation is checked at the end of each data pass. The best checkpoint is selected from the full validation history; only the early-stop counter is restricted to updates beyond 100,000. Thus, 100,000 updates is neither the start of validation nor a lower bound on selectable checkpoints. In the histories of the five torus \texttt{GeoSliM} runs for each task and five runs per method on AG News, a data pass takes 16, 8, and 27 updates for LRWG, SidechainNet, and AG News, respectively. The first validation occurs at 12,512, 12,504, and 12,501 updates, and the first early-stop check at 112,512, 112,504, and 100,008 updates. Training shuffles each pass and fills the final incomplete batch from the start, keeping all training batches at $N=1024$.

\subsection{Evaluation metrics}\label{app:evaluation-metrics}
\paragraph{Empirical $W_2$.}
For $n$ generated samples $(\widetilde x_i)_{i=1}^n$ and equally many held-out samples $(y_i)_{i=1}^n$, we solve the linear assignment problem with squared geodesic costs and compute
\[
\widehat W_2=\left(\frac1n\min_{\sigma\in\mathfrak S_n}
\sum_{i=1}^n d_{\mathcal M}(\widetilde x_i,y_{\sigma(i)})^2\right)^{1/2}.
\]
Here $\mathfrak S_n$ is the set of permutations of $\{1,\ldots,n\}$. Evaluation sample counts are given with the results.

\paragraph{LRWG coord-sNLL.}
For the low-rank wrapped-Gaussian (LRWG) torus task, we call the reported
negative-log quantity a coordinate surrogate negative-log score
(coord-sNLL). It combines a Gaussian-mixture log-density expression evaluated
at the principal coordinate representative with the integrated trace of the
vector field's Jacobian in coordinates. Because the source term omits the full
wrapped-density lattice sum and the coordinate MLP is not constrained to match
across identified coordinate boundaries, coord-sNLL is a within-protocol surrogate rather than a likelihood
with respect to Riemannian volume. All methods use the same first 190 held-out
targets within each seed for coord-sNLL; empirical test \(W_2\) uses the full
2000-point held-out split.

\paragraph{SidechainNet coord-sNLL.}
We report coord-sNLL, computed from the uniform source density
\((2\pi)^{-512}\) and the integrated trace of the vector field's coordinate
Jacobian. The implementation reduces the MLP input modulo \(2\pi\), but does
not enforce matching values across identified coordinate boundaries. Thus,
as for the LRWG score, we interpret this quantity as a coordinate surrogate,
not as a likelihood with respect to torus volume.

Both methods are evaluated on the same first $762$ points of the $923$-point test split without resampling evaluation points by seed. This count follows the Jacobian memory cap $\lfloor800{,}000{,}000/(4D^2)\rfloor$ at $D=512$.

\subsection{Real-data splits and preprocessing}\label{app:real-data-preprocessing}
The following datasets are used for high-dimensional learned-flow comparisons. The low-dimensional torsion controls construct different endpoint pools from the same chain split (Appendix~\ref{app:natural-protein-setup}).

\paragraph{SidechainNet.}
We use the CASP12 thinning-30 release of SidechainNet
\citep{king2021sidechainnet}. We form an 80/10/10 chain-level split with seed
42 and retain 256-residue windows whose backbone \(\phi/\psi\) angles are
finite. We use stride 64, sample at most eight windows per chain, and reduce
angles modulo \(2\pi\). The resulting targets comprise 7302 training, 901
validation, and 923 test windows on \(\mathbb T^{512}\); source samples are
drawn uniformly from \(\mathbb T^{512}\).
\paragraph{AG News/BGE.}
We use the \texttt{fancyzhx/ag\_news} dataset repository for the AG News
benchmark \citep{zhang2015charcnn}, with Business as source and Sports as
target. We encode the \texttt{text} field without an instruction prefix using
\texttt{BAAI/bge-large-en-v1.5}
\citep{xiao2024cpack,baai2023bgelargeenv15} through the
\texttt{sentence-transformers} implementation and normalize each embedding to
unit norm. The shared cache contains 27,000 training,
3000 validation, and 1900 test samples per class on \(\mathbb S^{1023}\). Validation \(W_2\) uses 2048 validation samples from each of the source and target distributions.
Because the source distribution is available only through samples, the sphere
experiment reports empirical \(W_2\). Computing negative log-likelihood (NLL)
would require a tractable source log density.

\subsection{Synthetic data generation constants}
\label{app:synthetic-data-generation-constants}

\paragraph{Sphere vMF2vMF.}
On \(\mathbb S^{1023}\) (embedding dimension \(D=1024\)), the source and
target laws are four-component von Mises--Fisher mixtures with uniform
component probabilities. Separate source and target keys come from a
three-way split of the experiment JAX key, so their center sets are sampled
independently and uniformly on \(\mathbb S^{1023}\). Both laws use the
concentration \(\kappa\approx2.9156\times10^{4}\), chosen to match the
mean resultant length of about \(0.9826\) of the \(D=8,\kappa=200\)
reference. This match concerns only that scalar concentration statistic.

\paragraph{Torus LRWG2LRWG.}
On \(\mathbb T^{1024}\), the source and target laws are independently
generated four-component low-rank wrapped-Gaussian mixtures with uniform
component probabilities. 
For each component on
each side, a center is sampled uniformly in \([0,2\pi)^{1024}\), a reduced QR factorization is computed for a Gaussian
\(1024\times4\) matrix, and the four orthonormal
columns are each scaled to norm \(0.45\). Each sample maps a four-dimensional
standard Gaussian latent through this loading, adds i.i.d. Gaussian coordinate
noise with per-coordinate standard deviation \(0.08\), and reduces every
coordinate modulo \(2\pi\). Before wrapping, each component's conditional
covariance is low-rank-plus-isotropic and full rank.

\paragraph{Splits.}
In the reported runs, for every seed, the loaders generate \(20{,}000\)
source and \(20{,}000\) target samples and, without reshuffling, split each
array into \(16{,}000/2000/2000\) train/validation/test samples.

\subsection{Sphere and torus geodesic branch conventions}
\label{app:geodesic-branch-conventions}

Section~\ref{flow-matching-on-manifolds} fixes the geodesic RCFM path and
conditional velocity in the notation of \citet{chen2024fmogg}. Here we specify
the single-valued logarithms used by the sphere and flat-torus
implementations.

On \(\mathbb S^{D-1}\) with \(D\ge2\), let
\(0<\alpha=\arccos\langle x,y\rangle<\pi\). At \(y=-x\), let \(k\) be the
smallest index among those minimizing \(|\langle e_k,x\rangle|\) over the
standard basis. For \(v\in T_x\mathbb S^{D-1}\), we use
\[
\begin{aligned}
\operatorname{Exp}_x(v)
=\cos \|v\| x+\sin \|v\| \frac{v}{\|v\|},&&
\operatorname{Log}_x(y)
=\frac{\alpha}{\sin\alpha}\bigl(y-\cos\alpha x\bigr),&&
\operatorname{Log}_x(-x)
=\pi\frac{e_k-\langle e_k,x\rangle x}
{\|e_k-\langle e_k,x\rangle x\|}.
\end{aligned}
\]
We set \(\operatorname{Exp}_x(0)=x\) and \(\operatorname{Log}_x(x)=0\). The
selected coordinate satisfies \(|\langle e_k,x\rangle|\le1/\sqrt D<1\), so
the projected basis vector in the antipodal formula is nonzero.

On the flat torus \(\mathbb T^D\), let
\(\delta_k=(y_k-x_k)\bmod 2\pi\in[0,2\pi)\). Componentwise, we use
\[
\begin{aligned}
\operatorname{Exp}_x(v)=x+v \pmod{2\pi},&&
\bigl[\operatorname{Log}_x(y)\bigr]_k
=\begin{cases}
\delta_k, & 0\le\delta_k\le\pi,\\
\delta_k-2\pi, & \pi<\delta_k<2\pi.
\end{cases}
\end{aligned}
\]
Thus each selected difference lies in \((-\pi,\pi]\), with an exact half-cycle
assigned \(+\pi\). 

\subsection{Torus slice parameter laws}\label{app:torus-proposal-details}
The main-text torus \texttt{GeoSliM} experiments, same-batch LRWG and SidechainNet training, and A100 torus endpoint cost comparison use the following random-walk slice parameter law.
Draw a positive step count \(k\) with
\(\Pr(k=n)=2^{-n}\), \(n\ge1\), and take \(k\) independent steps, each
uniform on \(\{\pm e_1,\ldots,\pm e_D\}\), where \(e_j\) is the
\(j\)-th coordinate unit vector. If the endpoint is zero, redraw the entire
walk. Otherwise, divide its integer coordinates by their greatest common
divisor and make the first nonzero entry positive, obtaining an element of \(\mathcal P_D\).

For any $\mathbf m\in\mathcal P_D$, put $h=\lVert\mathbf m\rVert_1$. The event $k=h$ with the walk following a prescribed sequence to $\mathbf m$ has probability $(4D)^{-h}>0$, so the resulting slice parameter law has full support on $\mathcal P_D$. An odd number of steps cannot return to zero, giving acceptance probability at least $2/3$ per draw and expected total step count, including retries, at most $\mathbb E[k]/(2/3)=3$. This bounds coordinate updates with sparse storage, not total coupling time.

These support and expectation claims concern the ideal slice parameter law. The implementation uses unbounded Python integers, without fixed caps on step counts or coefficients. The fixed float32 coarse/refine circle solver and original-space minimum selection remain unchanged. A100 endpoint cost timing includes sampling, array preparation, and GPU transfer. Repeated slice directions are retained in their original order.
The random-walk slice parameter law has full
support ideally, but this alone does not verify the batch realizability
assumptions or remove finite-precision solver error.

\subsection{Deployed coarse-to-fine circle solver}
\label{app:coarse-refine-circle-ot}

Here we describe how our JAX solver approximates circular optimal transport on each slice to construct a candidate coupling.
Each slice gives \(N\) source angles and \(N\) target angles, with weight \(1/N\) per point.
We represent the angles in \([0,2\pi)\) radians and sort each sample in ascending order, preserving input order among equal angles.
Let \(u_r\) and \(v_r\) denote the source and target angles at rank \(r\), respectively, for \(r=0,\ldots,N-1\).
For squared circular distance, at least one cyclic shift of the sorted target angles yields an optimal matching.
A shift \(q\in\{0,\ldots,N-1\}\) pairs source rank \(r\) with target rank \((r+q)\bmod N\) and has mean cost
\(
C_{\mathrm{cyc}}(q)
=\frac{1}{N}\sum_{r=0}^{N-1}
d_{\mathbb S^1}\!\left(u_r,v_{(r+q)\bmod N}\right)^2,
\)
where \(d_{\mathbb S^1}(u,v)=\min\{|u-v|,\,2\pi-|u-v|\}\).

Evaluating all \(N\) shifts directly takes \(O(N^2)\) time after sorting.
We use this exhaustive search for the low-dimensional SidechainNet comparison at both batch sizes, \(N=256\) and \(N=512\) (Appendix~\ref{app:natural-protein-setup}), and as an exact reference in Appendix~\ref{app:circle-ot-approximation-diagnostic}.
The \(O(N\log N)\) bound for exact circular OT in Appendix~\ref{subsec:normalized-finite-batch-excess} follows from the binary-search algorithm of \citet{delon2010circle} for sample weights of \(1/N\).

In the timing and flow-training experiments (\(N>256\)), our JAX solver screens shifts on a coarse grid and then searches the neighborhoods of the most promising shifts.
Both stages compute circular costs in \texttt{float32}.
The coarse stage tests 256 shifts \(q_a=\lfloor aN/256\rfloor\) for \(a=0,\ldots,255\).
For each shift \(q_a\), it estimates the cost by averaging the squared circular distance between \(u_r\) and \(v_{(r+q_a)\bmod N}\) over the even source ranks \(0\le r<N\).
For \(N\le256\), the current implementation tests all \(N\) shifts \(q_a=a\) using all source ranks.
The solver orders the shifts by increasing coarse cost, breaking ties by smaller grid index \(a\), and retains the first \(\min(4,N)\).

For refinement, the solver takes each retained shift \(q\) in this order and lists the 33 shifts \((q+j)\bmod N\) with offsets \(j=-16,\ldots,16\) in ascending order.
It evaluates \(C_{\mathrm{cyc}}\) for each entry using all \(N\) source ranks and selects the first entry with the lowest cost.
It returns this cost and, for each source point in input order, the original index of its matched target.

With these settings, the search takes \(O(N)\) time after sorting, giving a total running time of \(O(N\log N)\) per slice.
In exact arithmetic, the current implementation attains the minimum circular cost for \(N\le256\) because the coarse stage retains a globally optimal shift and the refinement tests it again at \(j=0\).
For \(N>256\), the solver attains the minimum whenever a refinement neighborhood contains a globally optimal shift.

\paragraph{Connection to the bounds in Section~\ref{sec:theory-additions}.}
Theorem~\ref{thm:rate} assumes exact circular OT. To account for an approximate solver, we compare the endpoint costs of its candidates with those of the exact candidates on the same batch and the same \(L\) slices.
We evaluate endpoint costs using the pointwise cost \(c\) of Section~\ref{sec:theory-additions}. On the torus, \(c=d_{\Tor^D}^2/D\), so \(\mathbb E_{(x,y)\sim\pi}[c(x,y)]=C(\pi)/D\) for the functional \(C\) defined in \eqref{def:cost}.
Let \(\tilde\pi_{B,\omega_\ell}\) and \(\widehat\pi_{B,\omega_\ell}\) denote the approximate and exact candidates for slice \(\omega_\ell\), respectively, and set
\[
 \eta_B=\max_{\ell\le L}
 \left\lvert\Cost{\tilde\pi_{B,\omega_\ell}}
       -\Cost{\widehat\pi_{B,\omega_\ell}}\right\rvert.
\]
If \(\tilde\pi_L\) minimizes the endpoint cost among the approximate candidates, then \(|\min_\ell a_\ell-\min_\ell b_\ell|\le\max_\ell|a_\ell-b_\ell|\) gives
$\bigl|\Cost{\tilde\pi_L}-\Cemp{L}\bigr|\le\eta_B$.
Combining this inequality with the high-probability bound in the proof of Theorem~\ref{thm:rate} gives, with the same constant \(K\) and probability at least \(1-\delta\),
\[
 \left\lvert\Cost{\tilde\pi_L}-\Clift{L}\right\rvert
 \le \pi^2K\sqrt{\frac{\log(6L/\delta)}{2N}}+\eta_B.
\]
To apply the two-sided bound \eqref{eq:gap-total} to the approximate output \(\tilde\pi_L\), evaluate its endpoint cost on the scale used in Appendix~\ref{app2:gap-overview}.
On the sphere, the resulting radius is \(s_{N,L}(\delta)+\eta_B\). On the torus, it is \(s_{N,L}(\delta)+D\eta_B\) because that appendix uses the unnormalized cost \(d_{\Tor^D}^2\).
Under the assumptions of \eqref{eq:gap-total}, the bound holds with probability at least \(1-\delta-(1-F(t))^L\), where \(F(t)\) is the probability that one population candidate has cost at most \(\Cbest+t\) on the same scale.

The approximate solver also uses only phases, so its permutation is determined by phases and fixed labels. However, its cyclic shift need not be optimal, and the stability of phase plans used in the proof cannot be applied directly; the comparison above instead uses $\eta_B$. On batches where the selected candidate and final output agree with exact circular OT, the approximate output is the same object bounded by the theorem.

\subsection{Circle solver validation}\label{app:circle-ot-approximation-diagnostic}
We compare the coarse-to-fine solver in Appendix~\ref{app:coarse-refine-circle-ot} with exhaustive cyclic-shift enumeration (Table~\ref{tab:cpu-circle-ot-ablation}). The random condition draws both angle samples uniformly. The shifted condition adds a 0.35-radian shift and 0.02-scale Gaussian noise to the source angles. The clustered condition uses a common random center, source and target scales 0.25 and 0.35, and a target shift of 0.45 radians. Discrepancy maxima use the common grid $N\in\{128,256,512,1024\}$, $L\in\{16,64\}$, and seeds 0--2. The random-condition results also contain $N=2048$ and $L\in\{1,128\}$, which are not pooled into these maxima.

For the principal batch sizes, we applied the same torus slice to the source and target batches drawn from LRWG mixtures. Each slice mapped every point \(x\) to the angle \(s_{\mathbf m}(x)=\mathbf m\cdot x\bmod 2\pi\) using a sparse slice direction \(\mathbf m\), and the two resulting angle samples were the inputs to the circular OT solver.

\begin{table}[htbp]
\centering\small
\caption{Scope and results of coarse-to-fine validation. Synthetic and principal-batch-size audits use CPU float32. Maxima of cell means and maxima over all directions are distinguished. Disagreement with SciPy is the fraction of points assigned to a different target; cost differences use circular cost.}
\label{tab:cpu-circle-ot-ablation}\label{tab:cpu-projected-angle-circle-ot}\label{tab:principal-batch-circle-ot-audit}
\begin{tabularx}{\linewidth}{@{}p{.18\linewidth}p{.36\linewidth}X@{}}
\toprule
Input and comparator & Scope & Results and qualifications \\
\midrule
Synthetic angles / exhaustive & Common grid above, three seeds & Zero matching disagreement. Largest cell-mean absolute realized-cost discrepancy: uniform $3.10\times10^{-9}$, shifted $9.12\times10^{-10}$, clustered $1.74\times10^{-8}$.\\
\addlinespace
Manifold-projected angles / exhaustive and SciPy & $D=1024$, $N\in\{128,256,512\}$, $L=128$, seeds 200--204. Exhaustive: 3840 directions. SciPy: first eight per seed, 240 total & Matching and cost agree with exhaustive enumeration on all 3840 directions. Cell-mean disagreement with SciPy: sphere 0.117--3.018\%, torus 0.195--1.919\%. Largest cell-mean relative-cost discrepancy: $2.79\times10^{-8}$. The exhaustive reference has the same differences.\\
\addlinespace
Principal batch sizes / exhaustive & $N\in\{1024,8192\}$, seeds 0--2. Per $N$: 576 synthetic directions, 96 each for sphere and torus projections; 1536 total & Matching and circular cost agree on all directions. Final outputs also agree on all 12 projected-input seed blocks.\\
\addlinespace
Large batches ($N=8192$) / exhaustive & $N=8192$: six sphere batches ($L=512$), six torus batches ($L=128$) & Tied matchings differ for 2 of 3840 candidates (0.0521\%). Circular costs agree; selected slices and final couplings are unchanged on all 12 batches.\\
\bottomrule
\end{tabularx}
\end{table}

\FloatBarrier

\end{document}